\documentclass{article}
\usepackage{ijcai27}

\usepackage{times}
\usepackage{soul}
\usepackage{url}
\usepackage[hidelinks]{hyperref}
\usepackage[utf8]{inputenc}
\usepackage[small]{caption}
\usepackage{graphicx}
\usepackage{amsmath}
\usepackage{amsthm}
\usepackage{booktabs}
\usepackage{algorithm}
\usepackage{algorithmic}
\usepackage[switch]{lineno}

\usepackage{amsfonts,amssymb,dsfont,bbm,mathrsfs}
\usepackage{mathtools}
\allowdisplaybreaks %
\usepackage{xcolor}
\usepackage{enumitem}
\usepackage{nicefrac}
\usepackage{microtype}
\usepackage{subcaption}
\usepackage{tikz}
\usetikzlibrary{positioning,calc,decorations.pathreplacing}

\newcommand{\citep}[1]{\cite{#1}}
\newcommand{\citet}[1]{\citeauthor{#1}~\shortcite{#1}}

\newcommand{\del}[1]{{\color{gray}#1}}
\ifdefined\cleanrender
  
  \renewcommand{\del}[1]{}
\fi

\newcommand{\R}{\mathbb{R}}
\newcommand{\B}{\mathcal{B}}
\newcommand{\Bbar}{\bar{\mathcal{B}}}
\newcommand{\Sspace}{\mathcal{S}}   
\newcommand{\Aspace}{\mathcal{A}}   
\newcommand{\Z}{\mathcal{Z}}
\newcommand{\dist}{\Delta}
\newcommand{\E}[1]{\underset{#1}{\mathbb{E}}}

\newcommand{\PT}[1]{P_{T_{#1}}}
\newcommand{\PZ}[1]{P_{Z_{#1}}}
\newcommand{\PB}[1]{P_{\B_{#1}}}
\newcommand{\PBbar}[1]{P_{\bar{\B}_{#1}}}

\newcommand{\PsetT}[1]{\mathbf{\mathcal{P}}_{T_{#1}}}
\newcommand{\PsetZ}[1]{\mathbf{\mathcal{P}}_{Z_{#1}}}
\newcommand{\PsetB}[1]{\mathbf{\mathcal{P}}_{\B_{#1}}}
\newcommand{\PsetBtilde}[1]{\tilde{\mathbf{\mathcal{P}}}_{\B_{#1}}}

\newcommand{\PsetBbartilde}[1]{\tilde{\mathbf{\mathcal{P}}}_{\bar{\B}_{#1}}}

\newcommand{\TV}[2]{\mathcal{TV}\left(#1 \| #2 \right)}
\newcommand{\W}[2]{\mathcal{W}_1^{\mathcal{TV}}\left(#1 \| #2 \right)}

\newcommand{\TVbar}[2]{\overline{\mathcal{TV}}\left(#1 \| #2 \right)}

\newcommand{\Vrob}[2]{V^{#1}_{#2}} 
\newcommand{\Qrob}[2]{Q^{#1}_{#2}}
\newcommand{\Qrobhat}[2]{\hat{Q}^{#1}_{#2}}
\newcommand{\Vrobhat}[2]{\hat{V}^{#1}_{#2}}

\newcommand{\bbar}{\bar{b}}
\newcommand{\bm}{b^{-}}
\newcommand{\bom}{b^{o-}}
\newcommand{\bam}{b^{'-}}
\newcommand{\bbarm}{\bar{b}^{-}}
\newcommand{\bbaram}{\bar{b}^{'-}}

\newcommand{\Alg}{\mathcal{A}}

\newtheorem{theorem}{Theorem}
\newtheorem{lemma}{Lemma}
\newtheorem{corollary}{Corollary}

\newtheorem{definition}{Definition}
\newtheorem{assumption}{Assumption}

\newtheorem*{restatedtheorem}{Theorem}

\newtheorem{restatedlemmanum}{Lemma}
\newenvironment{restatedlemmaref}[1]{\renewcommand{\therestatedlemmanum}{\ref*{#1}}\restatedlemmanum}{\endrestatedlemmanum}
\newtheorem{restatedtheoremnum}{Theorem}
\newenvironment{restatedtheoremref}[1]{\renewcommand{\therestatedtheoremnum}{\ref*{#1}}\restatedtheoremnum}{\endrestatedtheoremnum}

\title{Online Planning for Continuous Robust POMDPs with Formal Guarantees}

\author{
Elad Caduri Kalif$^1$\and
Vadim Indelman$^{2,1}$\\
\affiliations
$^1$Faculty of Data and Decision Sciences, Technion - Israel Institute of Technology, Haifa 32000, Israel\\
$^2$Stephen B. Klein Faculty of Aerospace Engineering, Technion - Israel Institute of Technology, Haifa 32000, Israel\\
\emails
elad.kalif@campus.technion.ac.il, vadim.indelman@technion.ac.il
}

\ifdefined\noappendix\makeatletter\InputIfFileExists{main_ijcai_labels.aux}{}{}\makeatother\fi
\newcommand{\paperacknowledgments}{%
\section*{Acknowledgments}
This work was supported by the Israel Ministry of Innovation, Science and Technology.\par}

\begin{document}

\maketitle

\begin{abstract}
 Partially Observable Markov Decision Processes (POMDPs) traditionally assume perfectly known transition and observation models, an assumption frequently violated in real-world applications. While Robust POMDPs mitigate this by optimizing against worst-case models, current solvers are strictly limited to offline, finite, and discrete domains. In this work, we present the first practical online planner for continuous-space Robust POMDPs with theoretical guarantees. Our framework systematically reduces the intractable continuous Robust POMDP into a computationally solvable problem through three bounded transitions. First, we formalize the Robust Belief MDP to establish equivalence with the original Robust POMDP. Second, we replace intractable belief transition uncertainties with a dual-optimizable, ball-based uncertainty set. Third, we introduce the Robust Particle-Belief MDP, utilizing a nominal particle belief transition model to bypass the theoretical Bayesian update. We provide rigorous suboptimality bounds at every stage of this reduction.
 By combining these theoretical bounds with an online Robust MDP algorithm we develop, we deliver the first online Robust POMDP planner for continuous state and observation spaces with formal guarantees.

\end{abstract}

\section{Introduction}

The Partially Observable Markov Decision Process (POMDP) has been studied extensively as a model of sequential decision-making under a stochastic and partially observable environment \citep{Kaelbling98ai}. While computing exact solutions to POMDPs is famously intractable, recent years have seen tremendous success in scaling approximate solvers through online tree-search algorithms. By alternating planning and execution, online solvers focus computational effort strictly on the current belief state and reachable future scenarios, effectively dodging the computationally prohibitive task of evaluating the entire continuous belief space \citep{Silver10nips,Somani13nips,Sunberg18icaps}. These online solvers have shown to be highly practical tools for complex, real-world autonomous systems.

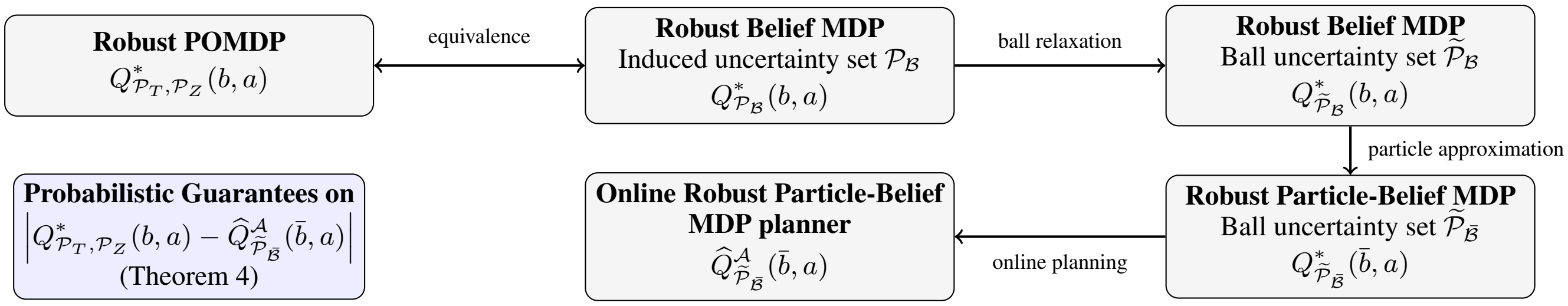
\begin{figure*}[t]
	\centering
	\resizebox{\textwidth}{!}{
		\begin{tikzpicture}[
			node distance=1.8cm,
			block/.style={
				draw, rounded corners, align=center,
				minimum width=4.2cm, minimum height=1.15cm,
				font=\small, fill=gray!8
			},
			arrow/.style={->, thick},
			bound/.style={
				draw, rounded corners, align=center, fill=blue!7,
				inner sep=3pt, font=\small
			}
			]

			\node[block] (pomdp) {
				\textbf{Robust POMDP}\\[0.2em]
				$\displaystyle \Qrob{*}{\PsetT{},\PsetZ{}}(b,a)$
			};

			\node[block, right=of pomdp, xshift=0.6cm] (beliefinduced) {
				\textbf{Robust Belief MDP}\\
				Induced uncertainty set $\mathcal{P}_{\B}$\\[0.2em]
				$\displaystyle Q^{*}_{\mathcal{P}_{\B}}(b,a)$
			};

			\node[block, right=of beliefinduced, xshift=0.6cm] (beliefball) {
				\textbf{Robust Belief MDP}\\
				Ball uncertainty set $\widetilde{\mathcal{P}}_{\B}$\\[0.2em]
				$\displaystyle Q^{*}_{\widetilde{\mathcal{P}}_{\B}}(b,a)$
			};

			\node[block, below=0.55cm of beliefball] (particleball) {
				\textbf{Robust Particle-Belief MDP}\\
				Ball uncertainty set $\widetilde{\mathcal{P}}_{\Bbar}$\\[0.2em]
				$\displaystyle Q^{*}_{\widetilde{\mathcal{P}}_{\Bbar}}(\bar b,a)$
			};

			\node[block, left=of particleball, xshift=-0.6cm] (estimated) {
				\textbf{Online Robust Particle-Belief}\\
				\textbf{MDP planner}\\[0.2em]
				$\displaystyle \widehat Q^{\mathcal A}_{\widetilde{\mathcal{P}}_{\Bbar}}(\bar b,a)$
			};

			\node[bound] (mainbound) at (pomdp |- estimated) {
				\textbf{Probabilistic Guarantees on}\\[0.25em]
				$\displaystyle
				\left|
				Q^{*}_{\mathcal{P}_{T},\mathcal{P}_{Z}}(b,a)
				-
				\widehat Q^{\mathcal A}_{\widetilde{\mathcal{P}}_{\Bbar}}(\bar b,a)
				\right|
				$
				\\
				(Theorem \ref{theorem:overall_performance_guarantee})
			};

			\draw[<->, thick] (pomdp) -- node[above, font=\scriptsize, yshift=2pt] {equivalence} (beliefinduced);
			\draw[arrow] (beliefinduced) -- node[above, font=\scriptsize, yshift=2pt] {ball relaxation} (beliefball);
			\draw[arrow] (beliefball) -- node[right, font=\scriptsize, xshift=2pt] {particle approximation} (particleball);
			\draw[arrow] (particleball) -- node[below, font=\scriptsize, yshift=-2pt] {online planning} (estimated);

		\end{tikzpicture}
	}
	\caption{Conceptual reduction from the robust POMDP optimal $Q$-function to an online robust particle-belief MDP planner with probabilistic guarantees.}
	\label{fig:conceptual_q_reduction}
\end{figure*}

However, standard POMDPs inherently assume that the underlying transition and observation models are perfectly known; this assumption is easily violated by approximation errors and unmodeled dynamics. To address this sensitivity to model misspecification, Robust Markov Decision Processes (RMDPs) optimize policies against the worst-case model within a predefined uncertainty set. While RMDPs have been extensively investigated in offline settings \citep{Iyengar05or,Nilim05or}, online robust solvers are currently very scarce, with only a single recent breakthrough achieving practical online Robust MDP planning \citep{Shazman26aaai}. Naturally, extending this robustness paradigm to partially observable environments yields the Robust POMDP. While prior works have explored Robust POMDPs \citep{Osogami15icml,Kim16or,Li26iise,Ahmadi18allerton,Bovy24ijcai,Cubuktepe21aaai,Itoh07aij,Nakao21siam}, these approaches are restricted to offline planning within strictly finite, discrete environments, as they require reasoning across the entire state, action, and observation spaces and consider exact belief updates.
Crucially, online solvers for the Robust POMDP setting remain absent from the literature, and developing a solver capable of handling continuous spaces presents a significantly greater challenge.

We introduce a tractable framework that yields the first practical, provably robust online POMDP planner for continuous spaces (Figure~\ref{fig:conceptual_q_reduction}). We first define the \textit{Robust Belief MDP}, which is equivalent to the Robust POMDP and collects the two transition and observation model uncertainties in a single, but intractable, uncertainty set over belief transitions. We replace this set by a Wasserstein ball around the nominal belief transition model, which has a tractable dual, and bound the resulting error.

As sampling exact beliefs is impractical, the \textit{Robust Particle-Belief MDP} centres the ball at the nominal particle belief transition model, and we bound the resulting error using bounds for non-robust particle belief MDPs \citep{Lim23jair}, so robust planning needs no more particles than nominal planning, and no extra hyper-parameter tuning is needed for it.

Our \textbf{main result} bounds the gap between the Robust POMDP and any certified robust particle-belief MDP planner for Wasserstein balls. We contribute such a planner, W-RSS, by adapting an online robust MDP solver \citep{Shazman26aaai}, which yields the first practical online robust POMDP planner for continuous spaces with performance guarantees. We also show that the robust values of history-dependent policies are Lipschitz in the belief, even without rectangularity.

\section{Preliminaries}\label{sec:preliminaries}

We define non-stationary MDPs, POMDPs and their (particle) belief counterparts, and then extend them to the robust setting.

\textbf{Notation, beliefs and policies.} We write $\triangleq$ for definitions, $\delta_x$ for the point mass (dirac function) at $x$, $\TV{P}{Q} \triangleq \sup_{A}|P(A)-Q(A)|$ for the total variation distance, and, for a ground metric $c$, $\mathcal{W}_1^{c}(P\|Q) \triangleq \sup_{f}\bigl(\mathbb{E}_{P}[f]-\mathbb{E}_{Q}[f]\bigr)$ over functions $f$ that are $1$-Lipschitz in $c$ (Kantorovich--Rubinstein); $\W{\cdot}{\cdot}$ uses $c=\mathcal{TV}$. A history $h_t=(a_0,z_1,\dots,a_{t-1},z_t)$ and the initial belief $b_0$ determine the belief $b_t\in\B\triangleq\dist(\Sspace)$ by Bayes' rule (Section~\ref{subsec:belief_mdp}). A policy $\pi=(\pi_t)_{t\ge0}$ chooses $a_t\sim\pi_t(\cdot\mid h_t)$ and may use the whole history. $V^{\pi}(b_t)$ is the expected discounted return from $b_t$ under $\pi$, $Q^{\pi}(b_t,a_t)$ fixes the first action, $V^*\triangleq\sup_\pi V^\pi$ and $Q^*\triangleq\sup_\pi Q^\pi$; subscripts name the models, and MDPs over (particle) beliefs use the (particle) belief as their state. The models may change with $t$; we omit the time index, and the appendix states the indexed versions. Finally, $V_{\max}\triangleq R_{\max}/(1-\gamma)$ bounds every value.

\subsection{Standard Sequential Decision-Making Models}

\begin{definition}[Markov Decision Process]
An MDP is the tuple $\langle \Sspace, \Aspace, \PT{0:\infty}, R_{0:\infty}, \gamma \rangle$ with state space $\Sspace$, action space $\Aspace$, transition model $\PT{t}(\cdot\mid s,a)$ and reward $R_t:\Sspace \times \Aspace \to \R$ at time $t$, and discount factor $\gamma\in (0,1)$.
\end{definition}

\begin{definition}[Partially Observable MDP]
A POMDP is the tuple $\langle \Sspace, \Aspace, \Z, \PT{0:\infty}, \PZ{0:\infty}, R_{0:\infty}, \gamma, b_0 \rangle$, which adds the observation space $\Z$, the observation model $\PZ{t}(\cdot\mid s)$ at time $t$ and the initial belief $b_0\in \dist(\Sspace)$; its reward $R_t:\B \times \Aspace \to \R$ is defined on beliefs.
\end{definition}

We assume that (i) $\Sspace$ and $\Z$ are Polish spaces (complete, separable metric spaces, including finite and countable ones) and $\Aspace$ is a compact Polish space, and (ii) the reward is bounded, non-negative, upper semi-continuous and state-dependent, $R(b,a) = \mathbb{E}_{s\sim b}[R(s,a)]$.

\subsection{Belief MDPs}\label{subsec:belief_mdp}
\begin{definition}[Belief MDP]
A belief MDP (BMDP) is the MDP $\langle \B, \Aspace, \PB{}, R, \gamma \rangle$ over the belief space $\B$ of a POMDP, where $\PB{}(b'\mid b, a) \triangleq \Phi_{TH}(\PT{}, \PZ{})(b'\mid b, a)$ is the transition model over beliefs.
\end{definition}
Here, $\Phi_{TH}$ emphasizes that the belief transition model depends on the chosen transition and observation models. For a belief $b$ and an action $a$, the propagated belief, the observation distribution and the posterior after observing $z$ (Bayes' rule) are
\begin{align*}
\bam(s') &\triangleq \E{s\sim b}\bigl[\PT{}(s'\mid s,a)\bigr],\\
P(z\mid\bam) &\triangleq \E{s'\sim\bam}\bigl[\PZ{}(z\mid s')\bigr],\\
\psi(\bam, z)(s') &\triangleq \frac{\PZ{}(z\mid s')\,\bam(s')}{P(z\mid\bam)},
\end{align*}
and the next belief is this posterior for a random observation:
\begin{align*}
\PB{}(\cdot\mid b, a) &\triangleq \Phi_{TH}(\PT{}, \PZ{})(\cdot\mid b, a)\\
&= \E{z\sim P(\cdot\mid\bam)}\bigl[\delta_{\psi(\bam, z)}\bigr].
\end{align*}

\subsection{Particle Belief MDPs}

Theoretical belief updates are generally intractable in continuous spaces. A practical alternative is to track beliefs empirically. A particle belief $\bbar \in \Bbar$ tracks a finite set of $C$ weighted particles:
\begin{equation}
	\bbar = \{(s^{(i)}, w^{(i)})\}_{i=1}^C, \qquad \bbar(s) = \frac{\sum_{i=1}^{C} w^{(i)}\delta(s - s^{(i)})}{\sum_{i=1}^{C} w^{(i)}}.
	\label{eq:particle_belief}
\end{equation}

\begin{definition}[Particle Belief MDP]
    \label{def:PB_MDP}
	A particle belief MDP (PBMDP) is the MDP $\langle \Bbar, \Aspace, \PBbar{}, R, \gamma \rangle$ over the particle belief space $\Bbar$ with $C$ particles, where $\PBbar{}(\bbar'\mid \bbar, a) = \Phi_{PB}(\PT{}, \PZ{})(\bbar'\mid \bbar, a)$ is the transition model over particle beliefs.
\end{definition}

Here, $\Phi_{PB}$ emphasizes the same dependence for particle beliefs. For $\bbar = \{(s^{(i)}, w^{(i)})\}_{i=1}^C$ and an action $a$, every particle is propagated independently, $s'^{(i)} \sim \PT{}(\cdot\mid s^{(i)}, a)$, which gives the propagated particle belief $\bbaram = \{(s'^{(i)}, w^{(i)})\}_{i=1}^C$ with probability
\begin{equation*}
P(\bbaram\mid\bbar, a) \triangleq \prod_{i=1}^C \PT{}(s'^{(i)}\mid s^{(i)}, a).
\end{equation*}
An observation $z$ is then drawn from the propagated particles, from particle $i$ with probability proportional to $w^{(i)}$, and the weights are updated with its likelihood, as in the bootstrap particle filter \citep{Crisan02tsp}:
\begin{align*}
P(z\mid\bbaram) &\triangleq \frac{\sum_{i=1}^C w^{(i)}\PZ{}(z\mid s'^{(i)})}{\sum_{i=1}^C w^{(i)}},\\
w'^{(i)} &= w^{(i)}\,\PZ{}(z\mid s'^{(i)}).
\end{align*}
The transition model $\PBbar{}(\cdot\mid\bbar, a)$ is the distribution of the resulting particle belief ${\bbar' = \{(s'^{(i)}, w'^{(i)})\}_{i=1}^C}$.
As in \citet{Lim23jair}, the particles are not resampled: resampling mainly counters weight degeneracy over long sequences of updates, as in inference (Section~\ref{sec:nominal_inference}), and our planning guarantees do not require it.

\subsection{Robust POMDP}\label{subsec:robust_pomdp}

We now consider environments characterized by uncertainty in both the transition and observation models. Crucially, at this stage of the formulation, we impose no structural assumptions - such as rectangularity - on the uncertainty sets, treating them broadly as general spaces of valid models. Specific, computationally tractable uncertainty structures (e.g., metric-based balls) will be introduced in subsequent sections.

\begin{definition}[Robust POMDP]
A Robust POMDP extends a POMDP with transition and observation uncertainty sets $\PsetT{}$ and $\PsetZ{}$, where each $(\PT{}, \PZ{}) \in \PsetT{}\times \PsetZ{}$ is a valid pair of transition and observation model sequences.
\end{definition}

The robust values of a policy $\pi$ are taken under the worst model pair from time $t+1$ on:
\begin{align}
    \Vrob{\pi}{\PsetT{}, \PsetZ{}}(b_t) &\triangleq \inf_{(\PT{}, \PZ{}) \in \PsetT{} \times \PsetZ{}} \Vrob{\pi}{\PT{}, \PZ{}}(b_t). \label{eq:VROBPOMDPDef} \\
    \Qrob{\pi}{\PsetT{}, \PsetZ{}}(b_t, a_t) &\triangleq \inf_{(\PT{}, \PZ{}) \in \PsetT{} \times \PsetZ{}} \Qrob{\pi}{\PT{}, \PZ{}}(b_t, a_t). \label{eq:QROBPOMDPDef}
\end{align}
\subsection{Tractable Robust Expectations via Duality}
Evaluating the worst-case expectation $\inf_{P\in\mathcal{P}} \mathbb{E}_{x\sim P}[f(x)]$ is generally intractable for an arbitrary uncertainty set $\mathcal{P}$. However, when $\mathcal{P}$ is explicitly defined as a Wasserstein ($\mathcal{W}_1$) ball of radius $\rho$ centered around a nominal distribution $P^o$, this robust optimization problem admits a highly tractable dual formulation over a single scalar $\eta\ge0$ \citep{Blanchet17arxiv} (Lemma~\ref{lemma:dual_Q_value}). Similar dual forms for $\mathcal{TV}$ balls give tractable robust Bellman updates for MDPs \citep{Panaganti22nips,Shazman26aaai}.

\section{Robust Belief MDP}\label{sec:robust_bmdp}
To enable tractable robust planning in POMDPs, we aim to utilize efficient duality techniques demonstrated in robust MDPs (such as in \citep{Shazman26aaai}). However, we cannot apply this directly to a Robust POMDP because in it, the optimization is done with respect to \textit{two} uncertainty sets simultaneously ($\PsetT{}$ and $\PsetZ{}$). To do so, we need to cast the Robust POMDP as a Robust BMDP.

\begin{definition}[Robust Belief MDP]
A Robust Belief MDP is the tuple $\langle \B, \Aspace, \PsetB{}, R, \gamma, b_0 \rangle$, where the induced belief transition uncertainty set $\PsetB{}$ is the image of $\PsetT{}$ and $\PsetZ{}$ under the Bayesian mapping $\Phi_{\text{TH}}$:
\begin{equation}
\begin{split}
	\PsetB{} &\triangleq \Phi_{\text{TH}}(\PsetT{}, \PsetZ{}) \\
	&= \left\{ \Phi_{\text{TH}}(\PT{}, \PZ{}) \mid (\PT{}, \PZ{}) \in \PsetT{} \times \PsetZ{} \right\}.
\end{split}
	\label{eq:InducedUncSet}
\end{equation}
Its robust values are
\begin{equation}
\begin{split}
    \Vrob{\pi}{\PsetB{}}(b_t) &\triangleq \inf_{\PB{} \in \PsetB{}} \Vrob{\pi}{\PB{}}(b_t), \\
    \Qrob{\pi}{\PsetB{}}(b_t, a_t) &\triangleq \inf_{\PB{} \in \PsetB{}} \Qrob{\pi}{\PB{}}(b_t, a_t).
\end{split}
\label{eq:QrobBdef}
\end{equation}
\end{definition}

\begin{theorem}[Equivalence Principle]
\label{thm:equivalence}
A Robust Belief MDP and a Robust POMDP have the same robust values: for any belief-action pair $(b,a)$ and policy $\pi$,
\begin{align}
    \Qrob{\pi}{\PsetB{}}(b, a) = \Qrob{\pi}{\PsetT{}, \PsetZ{}}(b, a).
\end{align}

\end{theorem}
The proof is in Appendix~\ref{proof:Thm1}.
\section{Switching to a Ball-Based Belief Uncertainty Set}\label{sec:ball_belief}
Optimizing directly over the exact induced belief transition uncertainty set $\PsetB{}$ is computationally intractable. To step toward a computable formulation, we begin by assuming the uncertainty sets over the transition and observation models are rectangular and ball-based around nominal models, a choice that is common in robust optimization \citep{Panaganti22nips,Shazman26aaai,Li26iise} and allows for tractable formulations.
\begin{assumption}[Rectangular Ball Uncertainty Sets]
\label{assumption:ball_uncertainty}

$\PsetT{}$ and $\PsetZ{}$ are rectangular $\mathcal{TV}$ balls of radii $\rho_T$ and $\rho_Z$ around nominal models $\PT{}^{o}$ and $\PZ{}^{o}$:
\begin{align}
    \PsetT{}(s, a) = \bigl\{ &\PT{}(\cdot\mid s, a) \mid \notag\\
    &\TV{\PT{}(\cdot\mid s, a)}{\PT{}^{o}(\cdot\mid s,a)} \le \rho_T \bigr\},\\
    \PsetZ{}(s) = \bigl\{&\PZ{}(\cdot\mid s) \mid \notag\\
    &\TV{\PZ{}(\cdot\mid s)}{\PZ{}^{o}(\cdot\mid s)} \le \rho_Z \bigr\}.
\end{align}
We further assume $0 \le \rho_T + \rho_Z \le \frac{2}{3}$, so that the radius chosen in Corollary~\ref{corollary:rho_b_optimal} is at most one.

\end{assumption}
Rectangularity lets the models be selected separately for every state, action and time step; as for rectangular robust MDPs \citep{Iyengar05or}, this selection may depend on the history.

Notice that even under Assumption \ref{assumption:ball_uncertainty}, the exact induced belief transition uncertainty set, $\PsetB{}$ defined in \eqref{eq:InducedUncSet}, remains computationally intractable to optimize over - it does not inherit the convenient ball shape of the underlying transition and observation sets. To overcome this intractability, we introduce a ball-shaped uncertainty set, $\PsetBtilde{}(b, a)$, formulated directly over the belief transitions.

\begin{definition}[Tractable Ball Belief Uncertainty Set]\label{def:ball_belief}
Let $\PB{}^o \triangleq \Phi_{TH}(\PT{}^o, \PZ{}^o)$ be the nominal belief transition model. The ball belief uncertainty set is
\begin{equation}
\begin{split}
\PsetBtilde{}(b, a) = \bigl\{ &\PB{}(\cdot\mid b, a) \mid \\
&\W{\PB{}(\cdot\mid b, a)}{\PB{}^{o}(\cdot\mid b,a)} \le \rho_{\B} \bigr\},
\end{split}
\end{equation}
with radius $\rho_{\B}$ and the $\mathcal{TV}$ distance between beliefs as ground metric.
\end{definition}
The ball is a modelling choice; the assumption on the unknown models remains Assumption~\ref{assumption:ball_uncertainty}, and Theorem~\ref{theorem:approximation_bound} bounds the error of the ball.

\begin{theorem}[Tractable Uncertainty Set Approximation Bound]
\label{theorem:approximation_bound}
Under Assumption~\ref{assumption:ball_uncertainty}, for any belief and action $(b, a)$,
\begin{align}
    &\left|\Qrob{*}{\PsetB{}}(b, a) - \Qrob{*}{\PsetBtilde{}}(b, a)\right| \notag\\*
    &\quad\le \frac{\gamma V_{\max}}{1-\gamma}\max\left\{3\left[\rho_T +\rho_Z\right] - \rho_{\B}, \; \rho_{\B} \right\}.
\end{align}
\end{theorem}
\begin{proof}[Proof Sketch (full proof in Appendix~\ref{proof:Thm2})]
The key step is the Lipschitz continuity of the robust values, which extends the non-robust case \citep{Lee07nips,Kara19arxiv}, holds without Assumption~\ref{assumption:ball_uncertainty}, and is of independent interest.
\begin{lemma}[Lipschitz Continuity of Robust Value and Q-Value Functions]
\label{lemma:lipshitz_robust_value}
For every history-dependent policy $\pi$, the robust value function is $V_{\max}$-Lipschitz in the belief:
\begin{align}
	&\forall b, b' \in \mathcal{B}, \quad |\Vrob{\pi}{\PsetT{}, \PsetZ{}}(b) - \Vrob{\pi}{\PsetT{}, \PsetZ{}}(b')| \nonumber\\
	&\quad\le V_{\max} \TV{b}{b'},
\end{align}
and so are $\Qrob{\pi}{\PsetT{}, \PsetZ{}}(\cdot, a)$, $\Vrob{*}{\PsetT{}, \PsetZ{}}$ and $\Qrob{*}{\PsetT{}, \PsetZ{}}(\cdot, a)$ for every action $a$.
\end{lemma}

By rectangularity, the robust Bellman equations \citep{Iyengar05or} reduce the gap to $\gamma$ times the difference between the worst-case expected next values. We split it into (1) the difference between the worst cases over $\PsetB{}$ and over $\PsetBtilde{}$ of the same function $\Vrob{*}{\PsetB{}}$, and (2) the difference between $\Vrob{*}{\PsetB{}}$ and $\Vrob{*}{\PsetBtilde{}}$ under $\PsetBtilde{}$. By Lemma~\ref{lemma:lipshitz_robust_value} and Kantorovich--Rubinstein, (1) is at most $V_{\max}$ times the Hausdorff distance between the two sets, which is at most $\max\{3(\rho_T+\rho_Z)-\rho_{\B},\,\rho_{\B}\}$ under Assumption~\ref{assumption:ball_uncertainty}; (2) is at most the largest gap over all beliefs, and unrolling the recursion gives the bound.
\end{proof}

Theorem~\ref{theorem:approximation_bound} is the price of tractability: the induced set has no tractable form, so we replace it by a ball, which adds some models and removes others. Let $\epsilon$ be the distance between the real and the nominal belief transition models. Such a model error changes a single backup by up to $\gamma\epsilon V_{\max}$, and these changes accumulate over an effective horizon of $1/(1-\gamma)$ steps, hence the factor $\gamma\epsilon V_{\max}/(1-\gamma)$, of order $(1-\gamma)^{-2}$. This order is inherent to model error, not to robustness \citep{Asadi18icml,LevYehudi24aaai}, also for POMDPs with misspecified transition kernels \citep{Kara20arxiv}. For POMDPs, \citet{Demirci25arxiv} bound the gap between the optimal values of two models by $\frac{\gamma}{1-\gamma}$ times the Lipschitz constant of the value function and the $\mathcal{W}_1$ distance between their filter kernels (their Theorem~4.3); without further assumptions this constant is $V_{\max}$ (Lemma~\ref{lemma:lipshitz_robust_value}), which gives the same factor, as does the Lipschitz constant of \citet{Harder24cdc} for MDPs. Robustness tightens the bound by changing how much of the model error is paid: planning with the nominal model alone ($\rho_{\B} = 0$) pays the whole distance $\epsilon$, while a ball of radius $\rho_{\B}$ pays only $\max\{\epsilon - \rho_{\B}, \rho_{\B}\}$ (Theorem~\ref{theorem:approximation_bound}), which $\rho_{\B} = \epsilon/2$ halves, so robust formulations tighten the bounds that model error makes loose. Under Assumption~\ref{assumption:ball_uncertainty}, Lemma~\ref{lemma:bound_max_distance} bounds $\epsilon$ by $3(\rho_T+\rho_Z)$ in $\mathcal{W}_1^{\mathcal{TV}}$, a constant competitive with the $2 + D/2$ of \citet{Demirci25arxiv} for filter kernels, which needs a compact state space of diameter $D$, while ours holds on any Polish space. Halving this bound gives the radius that yields the tightest bound in Theorem~\ref{theorem:approximation_bound}:
\begin{corollary}[Optimal Belief Transition Model Uncertainty Radius]
	\label{corollary:rho_b_optimal}
	Choosing $\rho_{\B} = \rho_{\B}^o \triangleq{} \frac{3}{2}(\rho_T + \rho_Z) \le 1$ minimizes the approximation error bound in Theorem \ref{theorem:approximation_bound}, yielding the tightest bound:
	\begin{align}
		\left|\Qrob{*}{\PsetB{}}(b, a) - \Qrob{*}{\PsetBtilde{}}(b, a)\right| &\le \frac{3\gamma V_{\max}}{2(1-\gamma)} \left(\rho_T + \rho_Z\right) \nonumber\\
		&= \frac{\gamma V_{\max}\rho_{\B}^o}{1-\gamma}.
	\end{align}
\end{corollary}
From here on, $\rho_{\B} = \rho_{\B}^o \triangleq{} \frac{3}{2}(\rho_T + \rho_Z) \le 1$.

\section{Switching to a Ball-Based Particle Belief Uncertainty Set}
\label{sec:transitioning_to_pb_mdp}

Sampling from $\PB{}^o$ is impractical, so we sample from the nominal particle belief transition model $\PBbar{}^o$ (Definition~\ref{def:PB_MDP}) and define a ball over particle belief transitions. Its ground metric cannot be the $\mathcal{TV}$ distance between the represented distributions \eqref{eq:particle_belief}, which can vanish between different particle beliefs, e.g., $\{(s,\frac13),(s,\frac13),(s',\frac13)\}$ and $\{(s,\frac23),(s',\frac16),(s',\frac16)\}$ (Appendix~\ref{app:particle_metric}). We therefore compare the particles themselves.
\begin{definition}[Matched $\mathcal{TV}$ Distance]
\label{def:matched_tv}
For particle beliefs $\bbar = \{(s^{(i)}, w^{(i)})\}_{i=1}^C$ and $\bbar' = \{(s'^{(i)}, w'^{(i)})\}_{i=1}^C$ with weights normalised to sum to one,
\[
\TVbar{\bbar}{\bbar'} \triangleq \min\, \frac12\sum_{i=1}^{C}
\begin{cases}
\lvert w^{(i)} - w'^{(i)}\rvert, & s^{(i)} = s'^{(i)},\\
w^{(i)} + w'^{(i)}, & s^{(i)} \ne s'^{(i)},
\end{cases}
\]
where the minimum is over all possible index orderings of the particles of $\bbar'$ ($C!$ such orderings).
\end{definition}
It equals the $\mathcal{TV}$ distance between the represented distributions when neither particle belief has two particles at the same state. The ball is \[
\begin{split}
    \PsetBbartilde{}(\bbar, a) = \bigl\{ &\PBbar{}(\cdot \mid \bbar, a) \mid \\
    &\mathcal{W}_1^{\overline{\mathcal{TV}}}\left(\PBbar{}(\cdot \mid \bbar, a)\,\|\,\PBbar{}^{o}(\cdot \mid \bbar,a)\right) \le \rho_{\B} \bigr\},
\end{split}
\] with optimal robust values $\Qrob{*}{\PsetBbartilde{}}$ and $\Vrob{*}{\PsetBbartilde{}}$. To bound the gap between $\Qrob{*}{\PsetBtilde{}}$ and $\Qrob{*}{\PsetBbartilde{}}$, we only require a probabilistic bound between the Q-values of the nominal models $\PB{}^o$ and $\PBbar{}^o$, as shown under various assumptions in the literature \citep{Lim23jair}.

\begin{definition}[PAC Nominal Particle Belief MDP Approximation]
\label{def:pac_particle_approximation}
The nominal PBMDP with $C$ particles is an $(\epsilon_{PB}, \delta_{PB})$-PAC approximation of the nominal BMDP if, for every belief-action pair $(b, a)$ in a given set and particle belief $\bbar$ drawn from $b$ by a sampling method, the optimal Q-values of the nominal (non-robust) BMDP and PBMDP satisfy, with probability at least $1-\delta_{PB}$,
\begin{equation}
    \left| \Qrob{*}{\PB{}^o}(b, a) - \Qrob{*}{\PBbar{}^o}(\bbar, a) \right| \le \epsilon_{PB}.
\end{equation}
\end{definition}
For example, \citet{Lim23jair} establish this property for beliefs reachable from $b_0$ and particle beliefs of $C$ i.i.d.\ samples from $b$ with uniform weights when the action space is finite, the horizon finite, the rewards bounded, and the likelihood ratios of the particle update bounded (a finite infinite-order R\'enyi divergence); $C$ grows with this bound and with the horizon (their Theorem~3). Theorems~\ref{theorem:transitioning_to_particle} and~\ref{theorem:overall_performance_guarantee} hold for the pairs $(b,a)$ of this set.
\begin{theorem}[Robust Particle Belief MDP Approximation Bound]
\label{theorem:transitioning_to_particle}
If the nominal PBMDP is $(\epsilon_{PB}, \delta_{PB})$-PAC (Definition~\ref{def:pac_particle_approximation}), then for any pair $(b, a)$ in its set and $\bbar$ drawn from $b$ by that sampling method, with probability at least $1-\delta_{PB}$,
\begin{align}
    &\left|\Qrob{*}{\PsetBtilde{}}(b, a) - \Qrob{*}{\PsetBbartilde{}}(\bbar, a)\right| \notag\\
    &\quad\le \epsilon_{PB} + \frac{\gamma V_{\max}\rho_{\B}}{1-\gamma}.
\end{align}
\end{theorem}

\begin{proof}[Proof Sketch (full proof in Appendix~\ref{proof:Thm3})]
Both balls are centred at nominal models, $\PB{}^o$ and $\PBbar{}^o$, whose optimal values are $V_{\max}$-Lipschitz with respect to $\mathcal{TV}$ (Lemma~\ref{lemma:lipshitz_robust_value}) and $\overline{\mathcal{TV}}$ (Lemma~\ref{lemma:mimic}). Each ball contains its centre, so each robust value is at most the value of its centre. Every model in a ball is within $\rho_{\B}$ of the centre in $\mathcal{W}_1$, so a robust backup of a $V_{\max}$-Lipschitz value loses at most $\gamma\rho_{\B}V_{\max}$ against the backup of the centre, and each robust value lies at most $\gamma V_{\max}\rho_{\B}/(1-\gamma)$ below the value of its centre (Lemma~\ref{lemma:ball_value}). Both robust values thus lie in the same one-sided band below the values of their centres, which differ by at most $\epsilon_{PB}$ (Definition~\ref{def:pac_particle_approximation}), which gives the bound.
\end{proof}

\section{Computable Planning}
\label{sec:computable_planning}

In practice, $\Qrob{*}{\PsetBbartilde{}}(\bbar, a)$ is not computable and so we must rely on an online Robust MDP solver that outputs an empirical estimate of this value. Rather than restricting our framework to a single Robust MDP planner, we require only that the chosen planner accommodates our Wasserstein-based uncertainty set $\PsetBbartilde{}$, operates in continuous domains, and provides its own finite-time performance guarantees.

We formalize this requirement as follows:
\begin{definition}[PAC Robust Planner]
\label{def:pac_robust_planner}
A robust planning algorithm $\Alg$ is an $(\epsilon_{\Alg}, \delta_{\Alg})$-PAC Robust Planner for $\PsetBbartilde{}$ if its action-value estimate $\Qrobhat{\Alg}{\PsetBbartilde{}}(\bbar, a)$ satisfies, with probability at least $1-\delta_{\Alg}$,

\begin{align}
    \left| \Qrobhat{\Alg}{\PsetBbartilde{}}(\bbar, a) - \Qrob{*}{\PsetBbartilde{}}(\bbar, a) \right| \le \epsilon_{\Alg}.
\end{align}

\end{definition}

Bringing together the bounded transitions derived in previous sections, we now state the \textbf{central theoretical result} of our paper, bounding the performance gap between the original intractable Robust POMDP problem and any certified Robust Particle-Belief MDP planner.

\begin{theorem}[Overall Performance Guarantee]
    \label{theorem:overall_performance_guarantee}
    Under Assumption~\ref{assumption:ball_uncertainty}, with $\rho_{\B} = \rho_{\B}^o$, an $(\epsilon_{PB}, \delta_{PB})$-PAC nominal PBMDP (Definition~\ref{def:pac_particle_approximation}) and an $(\epsilon_{\Alg}, \delta_{\Alg})$-PAC robust planner (Definition~\ref{def:pac_robust_planner}), for any $(b, a)$ and $\bbar$ drawn from $b$ by the sampling method of Definition~\ref{def:pac_particle_approximation}, with probability at least $1 - (\delta_{PB} + \delta_{\Alg})$,\begin{align}&\left|\Qrob{*}{\PsetB{}}(b, a) - \Qrobhat{\Alg}{\PsetBbartilde{}}(\bbar, a)\right| \le \epsilon_{PB} + \epsilon_{\Alg} + \frac{2\gamma V_{\max}\rho_{\B}^o}{1-\gamma}.
\end{align}
\end{theorem}
\begin{proof}
    The triangle inequality with Theorems~\ref{theorem:approximation_bound} and~\ref{theorem:transitioning_to_particle} and Definition~\ref{def:pac_robust_planner}, and a union bound.
\end{proof}

\section{Online Particle Belief Wasserstein Robust Sparse Sampling (W-RSS)}
\label{sec:online_wasserstein_rss}

Theorem~\ref{theorem:overall_performance_guarantee} holds for any PAC robust planner; we now give one. The RSS algorithm of \citet{Shazman26aaai}, designed for robust MDPs, applies to our robust particle belief MDP, but only for $\mathcal{TV}$ balls, while $\PsetBbartilde{}$ is a Wasserstein ball. We therefore introduce \textbf{Online Particle Belief Wasserstein-RSS} (W-RSS), which keeps the structure and proof of RSS but performs its robust Bellman updates over Wasserstein balls (Algorithm~\ref{alg:wrss}), and prove that it is a PAC robust planner for particle beliefs over continuous or discrete state spaces. W-RSS is not tied to POMDPs: run on states instead of particle beliefs, it is an online planner for any robust MDP with Wasserstein uncertainty sets, and may be of independent interest.

\subsection{Dual Formulation for Wasserstein Uncertainty}
\label{subsec:wasserstein_dual}
\begin{lemma}[Dual Formulation for Wasserstein Uncertainty]
\label{lemma:dual_Q_value}
By the duality of \citet{Blanchet17arxiv}, for every particle belief $\bbar$ and action $a$,
\begin{equation}
\begin{aligned}
&\Qrob{*}{\PsetBbartilde{}}(\bbar, a) = R(\bbar, a) + \gamma \sup_{\eta\in[0, V_{\max}/\rho_{\B}]} \Bigl[-\eta\rho_{\B}\\
&\;+ \E{\bbar' \sim \PBbar{}^o(\cdot\mid \bbar, a)}\inf_{\bbar''}\bigl(\Vrob{*}{\PsetBbartilde{}}(\bbar'') + \eta\TVbar{\bbar''}{\bbar'}\bigr)\Bigr].
\end{aligned}
\label{eq:particle_dual}
\end{equation}
\end{lemma}

This dual form presents three distinct sources of computational intractability for recursive Bellman updates: The inner infimum over all possible particle beliefs $\bbar''$, the continuous expectation over the next particle belief $\bbar'$ and the evaluation of the exact true value function $\Vrob{*}{\PsetBbartilde{}}$. To resolve these in a similar way to the original sparse sampling approach, we introduce the following W-RSS Estimator.

\begin{definition}[W-RSS Tree Approximator]
    \label{def:wrss_approximator}
Given a horizon $H$, a sampling width $K$ and a radius $\rho_{\B} > 0$, the W-RSS estimate at depth $d \in \{1, \dots, H\}$ uses $K$ i.i.d.\ samples $\bbar'_i \sim \PBbar{}^o(\cdot\mid \bbar, a)$ for each particle belief and action:
\begin{align}
    &\Qrobhat{d}{\PsetBbartilde{}}(\bbar, a) = R(\bbar, a) \notag\\
    &\quad + \gamma \max_{\eta\in[0, V_{\max}/\rho_{\B}]}\biggl[ -\eta\rho_{\B} \notag\\
    &\qquad + \frac{1}{K}\sum_{i=1}^K \min_{j \in \{1,\dots,K\}}\Bigl(\Vrobhat{d-1}{\PsetBbartilde{}}(\bbar'_j) + \eta\,\overline{\mathcal{TV}}\left(\bbar'_j \| \bbar'_i\right)\Bigr)\biggr] \label{eq:wpb_rss_tv}\\
    &\Vrobhat{d-1}{\PsetBbartilde{}}(\bbar) = \max_{a' \in \mathcal{A}} \Qrobhat{d-1}{\PsetBbartilde{}}(\bbar, a')\\
    &\Vrobhat{0}{\PsetBbartilde{}}(\bbar) = 0, \;\; \forall \bbar \in \Bbar \;\; \left(\text{terminal node value}\right)
\end{align}

where $\TVbar{\bbar'_j}{\bbar'_i}$ is the matched $\mathcal{TV}$ distance (Definition~\ref{def:matched_tv}).
\end{definition}

The objective in \eqref{eq:wpb_rss_tv} is concave and piecewise linear in $\eta$, so its maximum is attained at an endpoint or at one of its breakpoints, and can be computed exactly.

\label{subsec:wrss_algorithm}

\begin{algorithm}
\caption{Online Particle Belief Wasserstein-RSS (W-RSS)}
\label{alg:wrss}
\textbf{Input}: Current particle belief $\bbar$, current depth $d$ \\
\textbf{Parameter}: Sample width $K$, planning horizon $H$, uncertainty radius $\rho_{\B}$\\
\textbf{Output}: \parbox[t]{.85\linewidth}{Estimated optimal action and its value}
\begin{algorithmic}[1]
\IF{$d = 0$}
    \STATE \textbf{return} $(\varnothing,0)$
\ENDIF
\FORALL{$a \in \mathcal{A}$}
    \STATE $V_{\text{list}} \gets [\,]$
    \FOR{$i = 1$ to $K$}
        \STATE Sample $\bbar'_i \sim \PBbar{}^o(\cdot \mid \bbar, a)$ (Def.~\ref{def:PB_MDP})
        \STATE $(\_, \ \hat{V}_{d-1}(\bbar'_i)) \gets$ \textsc{W-RSS}$(\bbar'_i, d-1)$
        \STATE Append $\hat{V}_{d-1}(\bbar'_i)$ to $V_{\text{list}}$
    \ENDFOR

    \STATE $TV_{ij} \gets \overline{\mathcal{TV}}\left(\bbar'_i \| \bbar'_j\right)$ for $i, j \in \{1, \dots, K\}$
    \STATE $G(\eta) \gets -\eta\rho_{\B} + \frac{1}{K}\sum_{i=1}^{K}\min_{j}\bigl(\hat{V}_{d-1}(\bbar'_j) + \eta TV_{ij}\bigr)$
    \STATE $\hat{Q}_d(\bbar, a) \gets R(\bbar, a) + \gamma \max_{\eta\in[0, V_{\max}/\rho_{\B}]} G(\eta)$
\ENDFOR
\STATE \textbf{return} $\arg\max_{a \in \mathcal{A}} \hat{Q}_d (\bbar,a), \max_{a \in \mathcal{A}} \hat{Q}_d (\bbar,a)$
\end{algorithmic}
\end{algorithm}

\subsection{Finite-Time Guarantees}
\label{subsec:wrss_guarantees}

\begin{theorem}[W-RSS is a PAC Robust Online Planner]
\label{theorem:wpb_wrss_pac_planner}
Given sampling amount $K$, radius $\rho=\rho_{\B}>0$, depth $H$ and desired error $\lambda$, with probability at least $1-\delta_{\Alg}$, where
\begin{align*}
\delta_{\Alg} &= (\lvert \mathcal{A} \rvert K)^H \Bigl(\frac{4\gamma(1+\rho)V_{\max}}{\lambda\rho} + 3\Bigr)\cdot e^{-\frac{K\lambda^2}{8\gamma^2 V_{\max}^2}},
\end{align*}
we have the following bounds:
\begin{align}
&\Qrobhat{\text{\normalfont\scshape W-RSS}}{\PsetBbartilde{}}(\bbar, a) - \Qrob{*}{\PsetBbartilde{}}(\bbar, a) \le \frac{1-\gamma^H}{1-\gamma}\lambda + \frac{\gamma V_{\max}\rho}{1-\gamma}, \label{eq:wrss_upper}\\
&\Qrob{*}{\PsetBbartilde{}}(\bbar, a) - \Qrobhat{\text{\normalfont\scshape W-RSS}}{\PsetBbartilde{}}(\bbar, a) \le \frac{1-\gamma^H}{1-\gamma}\lambda + \gamma^H V_{\max}. \label{eq:wrss_lower}
\end{align}
Hence W-RSS is an $(\epsilon_{\Alg}, \delta_{\Alg})$-PAC robust planner (Definition~\ref{def:pac_robust_planner}) with $\epsilon_{\Alg} = \frac{1-\gamma^H}{1-\gamma}\lambda + \max\{\gamma^H V_{\max}, \frac{\gamma V_{\max}\rho}{1-\gamma}\}$.

\end{theorem}
The proof (Appendix~\ref{Proof:Thm5}) follows that of \citet{Shazman26aaai}, adapted to Wasserstein balls. Only the upper bound \eqref{eq:wrss_upper} has a term in $\rho$. It comes from the inner optimization: W-RSS replaces the infimum over all particle beliefs in \eqref{eq:particle_dual} by a minimum over the $K$ sampled siblings in \eqref{eq:wpb_rss_tv}, which can only raise it. This keeps each backup cheap, a minimum over the $K$ children whose maximum over $\eta$ is found exactly at its breakpoints, and parallels RSS: with continuous transitions, siblings share no particle almost surely, all their distances equal one, and \eqref{eq:wpb_rss_tv} reduces to the $\mathcal{TV}$-ball estimator of RSS \citep{Shazman26aaai}.

\section{Inference with Nominal Models}
\label{sec:nominal_inference}
Our guarantees hold at the current belief, which during execution is inferred with the nominal models, as the true models are unknown. Like \citet{Lim23jair}, we focus on planning; here we only bound the error of nominal-model inference and show why it calls for further research.

Let the environment be generated by true models $\PT{}^{\text{true}} \in \PsetT{}$ and $\PZ{}^{\text{true}} \in \PsetZ{}$, and let the initial belief $b_0$ be known. Given actions $a_{0:t-1}$ and observations $z_{1:t}$, \emph{true-model inference} and \emph{nominal-model inference} give the beliefs
\begin{align}
b_k(s') &\propto \PZ{}^{\text{true}}(z_k \mid s')\,\E{s \sim b_{k-1}}\left[\PT{}^{\text{true}}(s' \mid s, a_{k-1})\right], \notag\\
b^o_k(s') &\propto \PZ{}^{o}(z_k \mid s')\,\E{s \sim b^o_{k-1}}\left[\PT{}^{o}(s' \mid s, a_{k-1})\right],
\end{align}
respectively, for $k = 1, \dots, t$, with $b^o_0 = b_0$. For a transition and observation model pair $(\PT{}, \PZ{})$, the probability of the observations is
\begin{align}
&P_{\tau}(z_{1:t} \mid a_{0:t-1}, b_0) \notag\\
&= \E{s_0 \sim b_0}\left[\int \prod_{k=1}^{t} \PT{}(s_k \mid s_{k-1}, a_{k-1})\,\PZ{}(z_k \mid s_k)\, ds_{1:t}\right].
\end{align}
We denote it by $P^{\text{true}}_{\tau}$ and $P^{o}_{\tau}$ for the true and nominal models, and by $P^{\min}_{\tau}$ for the (unnormalized) pointwise minima $\PT{}^{\min} = \min\{\PT{}^{\text{true}}, \PT{}^{o}\}$ and $\PZ{}^{\min} = \min\{\PZ{}^{\text{true}}, \PZ{}^{o}\}$.

\begin{theorem}[Nominal-Model Inference Bound]
\label{theorem:nominal_inference}
For any action $a$, past actions $a_{0:t-1}$ and observations $z_{1:t}$,
\begin{align}
&\left|\Qrob{*}{\PsetT{}, \PsetZ{}}(b_t, a) - \Qrob{*}{\PsetT{}, \PsetZ{}}(b^o_t, a)\right| \notag\\
&\quad\le V_{\max}\left(1 - \frac{P^{\min}_{\tau}}{\max\left\{P^{\text{true}}_{\tau}, P^{o}_{\tau}\right\}}\right),
\label{eq:nominal_inference_bound}
\end{align}
where all probabilities are of $z_{1:t}$ given $a_{0:t-1}$ and $b_0$. If, in addition, Assumption~\ref{assumption:ball_uncertainty} holds, the robust Bellman equations hold \citep{Iyengar05or}, so optimal policies $\pi = (\pi_k)_{k\ge0}$ can be taken to act on the current belief, $a_k \sim \pi_k(\cdot\mid b_k)$. If, from timestep zero, the agent follows such a policy in the true environment with the nominal beliefs, $a_k \sim \pi_k(\cdot \mid b^o_k)$, the expected difference is at most $2V_{\max}\left(1 - (1-\rho_T)^t(1-\rho_Z)^t\right)$.
\end{theorem}

\begin{proof}[Proof Sketch (full proof in Appendix~\ref{proof:nominal_inference})]
Running the belief updates without normalization gives measures with total masses $P^{\text{true}}_{\tau}$ and $P^{o}_{\tau}$. Running them with the pointwise minima gives a measure with total mass $P^{\min}_{\tau}$ that lies below both. Hence $b_t$ and $b^o_t$ share a common part with mass at least $P^{\min}_{\tau}/\max\{P^{\text{true}}_{\tau}, P^{o}_{\tau}\}$, and their $\mathcal{TV}$ distance is at most one minus this mass. As the optimal robust Q-value is $V_{\max}$-Lipschitz in the belief (Lemma~\ref{lemma:lipshitz_robust_value}), this gives \eqref{eq:nominal_inference_bound}. For the expected bound, Assumption~\ref{assumption:ball_uncertainty} implies that each minimum keeps at least a $1-\rho_T$ or $1-\rho_Z$ fraction of the probability, which bounds the expected $\mathcal{TV}$ distance by $2\left(1 - (1-\rho_T)^t(1-\rho_Z)^t\right)$.
\end{proof}
The bound is small when the observations are well explained where the true and nominal models agree. In expectation it is governed by $1 - (1-\rho_T)^t(1-\rho_Z)^t$, a bound on the probability that some transition or observation within $t$ steps leaves this common part; it becomes trivial within eight steps at mild mismatch in all our experiments, and cannot be improved by more than a factor of two (Appendix~\ref{proof:nominal_inference}). Our planner nevertheless remains practical: at stress mismatch, W-RSS outperforms Nominal Sparse Sampling under both inference settings in five of the six environments (Section~\ref{sec:experiments}). Still, this bound calls for \emph{robust inference}, which accounts for the uncertainty sets during inference. \citet{Osogami15icml} infers with the worst-case models of its offline robust value iteration, and robust inference exists for linear Gaussian models \citep{Levy13tac} and finite-state hidden Markov models \citep{Cohen20pqqr}, but, to our knowledge, not for the continuous nonlinear models of particle-belief planners. Inference errors are forgotten exponentially fast when the true transition model is \emph{mixing}, i.e., its density is bounded above and below by multiples of a fixed distribution \citep{LeGland04aap,Chigansky07aap,Kara22jmlr}, but mixing usually cannot be verified when little is known about the true models. This makes robust inference a key open problem for robust POMDPs.

\begin{figure}[t]
    \centering
    \includegraphics[width=\columnwidth]{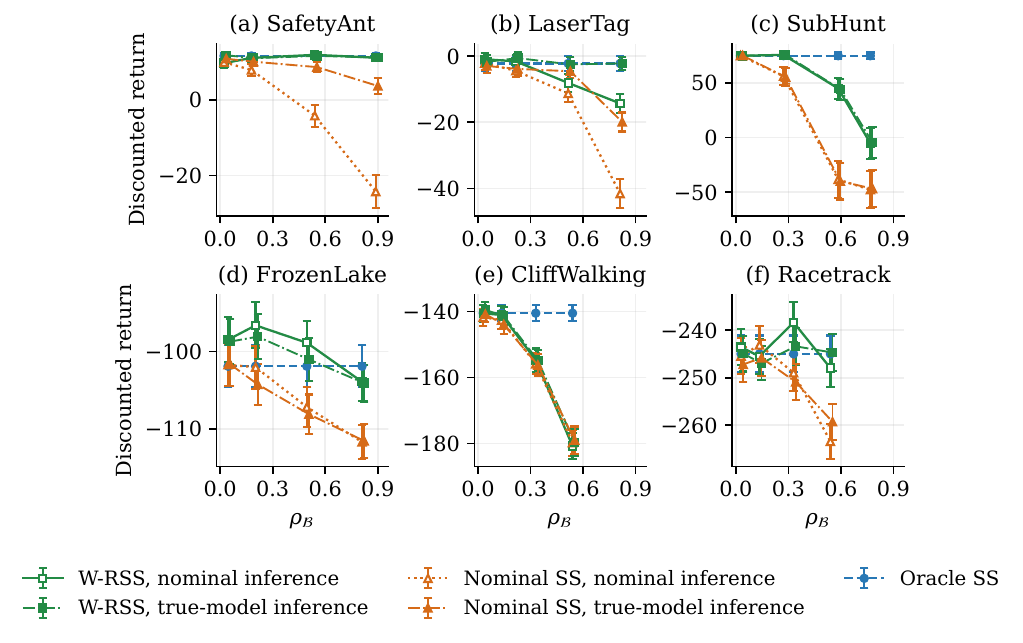}
    \caption{Mean discounted return $\sum_{t=0}^{T-1}\gamma^t R(s_t,a_t)$ in the true environment as the mismatch grows, in the original reward units, over $N=1000$ episodes, with 95\% Student-$t$ intervals. Hollow markers: nominal-model inference; filled, offset to the right: true-model inference. The Oracle does not depend on the mismatch. All planners use $C=128$, $H=3$ and $K=10$ (Table~\ref{tab:experiment-parameters}).}
    \label{fig:experiments}
    \label{fig:experiments_a}\label{fig:experiments_b}\label{fig:experiments_c}
\end{figure}

\section{Experiments}
\label{sec:experiments}
We compare three particle belief-MDP planners in six POMDP environments: \textbf{Oracle Sparse Sampling} \citep{Kearns02jml}, which infers and plans with the true models; \textbf{Nominal Sparse Sampling}, which infers and plans with the nominal models; and \textbf{W-RSS}, which infers with the nominal models and plans robustly. To separate planning from inference (Section~\ref{sec:nominal_inference}), we also run the last two with inference using the true models, while both still plan with the nominal models. All planners use \texttt{POMDPPlanners} \citep{Pariente26arxiv3}, the same $C=128$ particles, horizon and branching factor, and $1{,}000$ episodes per planner and level (Appendix~\ref{Proof:ExperimentDetails}). By Theorem~\ref{theorem:overall_performance_guarantee}, the particles enter our guarantees only through the nominal approximation of Definition~\ref{def:pac_particle_approximation}, so W-RSS needs no more particles than nominal planning. The particle counts that guarantee this approximation in theory are conservative: the experiments of \citet{Lim23jair}, which include LaserTag and SubHunt, converge with far fewer particles, as did our preliminary runs.

\textbf{Environments and mismatch.} We use SafetyAnt and LaserTag as described by \citet{Lim23jair}, SubHunt as described by \citet{Sunberg18icaps}, a partially observable $8\times8$ FrozenLake with slippery moves as described by \citet{Shazman26aaai}, and the CliffWalking and Racetrack of \citet{Sutton18book} observed through a noisy cell sensor; together they cover discrete and continuous states and observations, with discrete actions. In each environment the true model is fixed, and the nominal model misestimates transition or sensor errors to an increasing degree over four levels: very slight, mild, strong and stress. The $\mathcal{TV}$ distances between the models give $\rho_T$ and $\rho_Z$ (Assumption~\ref{assumption:ball_uncertainty}), and we set $\rho_{\B}=\rho_{\B}^o$ (Corollary~\ref{corollary:rho_b_optimal}) at every level, with no manual tuning (Appendix~\ref{app:Experiments}).

\textbf{Results.} With nominal-model inference, W-RSS achieves higher return than Nominal Sparse Sampling at strong and stress mismatch in SafetyAnt, LaserTag, SubHunt, FrozenLake and Racetrack (Figure~\ref{fig:experiments}), with paired 95\% intervals over the shared episode seeds that exclude zero (Table~\ref{tab:experiment-paired}). In CliffWalking it gains only at mild mismatch, and both planners fall well below the Oracle at strong and stress. W-RSS matches or exceeds the Oracle at every level in Racetrack, and matches it from mild mismatch on in SafetyAnt, while Nominal Sparse Sampling falls below it at stress. With true-model inference, Nominal Sparse Sampling degrades much less in SafetyAnt and LaserTag, so a large part of its loss there comes from inference error, which motivates robust inference; W-RSS still exceeds it at stress in all five environments above. In SubHunt, FrozenLake, CliffWalking and Racetrack the inference setting changes the returns little, so the loss of Nominal Sparse Sampling there comes from planning with the nominal models. Appendix~\ref{app:detailed_results} gives the values and per-benchmark details.

\section{Conclusion}

We presented a tractable framework for online planning in continuous robust POMDPs with formal guarantees.
Much like MDP planners extend to POMDPs through particle belief MDPs, any certified robust MDP planner for Wasserstein balls extends to robust POMDPs through the \textit{Robust Particle-Belief MDP}, with guarantees relative to the Robust POMDP; W-RSS is, to our knowledge, the first online robust particle-belief POMDP planner with formal guarantees. Robustness needs no extra tuning of the particle count $C$, as our bounds depend on $C$ only through the nominal particle belief MDP. We hope our results provide a foundation for research on online robust POMDPs.

\paragraph*{Limitations}
Our framework relies on the assumption of deterministic $\mathcal{TV}$ bounds between the nominal and true models to construct rectangular uncertainty sets. While rectangularity guarantees tractability and is standard in the literature, it rarely captures coupled real-world dynamics \citep{Iyengar05or}; extending the belief ball uncertainty sets to non-rectangular cases is a prime target for future work. Additionally, this work focuses on robust planning and addresses inference only by bounding the error of nominal-model inference (Section~\ref{sec:nominal_inference}). Because exact belief inference without the true models is fundamentally intractable during execution, developing robust inference mechanisms to accompany our planner remains an important open challenge for the community.

\ifdefined\ijcaisplit
\paperacknowledgments
\bibliographystyle{named}
\bibliography{refs}
\ifdefined\noappendix\else
\clearpage
\fi
\fi
\ifdefined\noappendix\expandafter\endinput\fi
\appendix
\twocolumn[{%
\begin{center}
{\LARGE\bfseries Technical Appendix}\\[4pt]
{\large Online Planning for Continuous Robust POMDPs with Formal Guarantees}%
\ifdefined\ijcaisplit\\[6pt]{\normalsize Section, theorem and equation numbers continue those of the paper, and citations refer to its reference list.}\fi
\end{center}
\vspace{1.5ex}}]

\paragraph{Conventions.} As promised in Section~\ref{sec:preliminaries}, the appendix writes the time index on every object. At time $t$ the belief is $b_t$, the action $a_t$ and the models are $\PT{t}(\cdot\mid s, a)$ and $\PZ{t+1}(\cdot\mid s')$, so the belief transition is $\PB{t}(\cdot\mid b_t, a_t) = \Phi_{TH}(\PT{t}, \PZ{t+1})(\cdot\mid b_t, a_t)$; particle beliefs and their transitions are indexed in the same way. With time indices, the Bayes update of Section~\ref{subsec:belief_mdp} reads
\begin{align*}
\bm_{t+1}(s') &\triangleq \E{s\sim b_t}\bigl[\PT{t}(s'\mid s, a_t)\bigr],\\
P(s', z\mid\bm_{t+1}) &\triangleq \bm_{t+1}(s')\,\PZ{t+1}(z\mid s'),\\
P(z\mid\bm_{t+1}) &\triangleq \textstyle\int P(s', z\mid\bm_{t+1})\,ds',\\
\psi(\bm_{t+1}, z)(s') &\triangleq P(s', z\mid\bm_{t+1})/P(z\mid\bm_{t+1}),\\
\PB{t}(\cdot\mid b_t, a_t) &= \E{z\sim P(\cdot\mid\bm_{t+1})}\bigl[\delta_{\psi(\bm_{t+1}, z)}\bigr],
\end{align*}
where $P(s', z\mid\bm_{t+1})$ is the joint distribution of the next state and the observation, and $\psi(\bm_{t+1}, z)$ is any fixed belief where $P(z\mid\bm_{t+1}) = 0$, a superscript $o$ marks the same objects under the nominal models. Distributions are always denoted by $P$ and value functions by $V$ and $Q$, with sub- and superscripts naming the models or uncertainty sets, as in the paper. For densities, the $\mathcal{TV}$ distance and its dual form are
\begin{align}
\TV{P}{P'} &= \tfrac12\textstyle\int\lvert P(x) - P'(x)\rvert\,dx \notag\\
&= \sup_{0\le h\le 1}\bigl(\E{P}[h] - \E{P'}[h]\bigr), \label{eq:tv_dual}
\end{align}
where the supremum is over functions $h$ with values in $[0,1]$ and is attained by $h(x) = 1$ where $P(x) > P'(x)$ and $h(x) = 0$ elsewhere. We use $\mathcal{W}_1^{c}$ only through its definition in Section~\ref{sec:preliminaries}: $\E{P}[f] - \E{P'}[f] \le L\,\mathcal{W}_1^{c}(P\|P')$ for every function $f$ that is $L$-Lipschitz in the ground metric $c$.

\section{Proof of Theorem \ref{thm:equivalence}}\label{proof:Thm1}
\begin{restatedtheorem}[Equivalence Principle]
A Robust Belief MDP and a Robust POMDP are equivalent in their robust value function values for any time-step $t$, belief-action pair $(b_t,a_t)$ and policy sequence $\pi$.
\begin{equation*}
    \Qrob{\pi}{\PsetB{}}(b_t, a_t) = \Qrob{\pi}{\PsetT{}, \PsetZ{}}(b_t, a_t).
\end{equation*}

\end{restatedtheorem}

\begin{proof} 
In standard (non-robust) POMDPs, it is a well-known result that for any time-step $t$, belief-action pair $(b,a)$ and policy sequence $\pi$. Belief MDPs and POMDPs are equivalent in their value function values:
\begin{equation}
    \Qrob{\pi}{\PT{}, \PZ{}}(b_t, a_t) = \Qrob{\pi}{\Phi_{\text{TH}}(\PT{}, \PZ{})}(b_t, a_t). \label{eq:nonrobust_equiv}
\end{equation}
Extending this to the robust setting, for any time-step $t$, belief-action pair $(b,a)$ and policy sequence $\pi$.
\begin{align*}
    \Qrob{\pi}{\PsetB{}}(b_t, a_t)
    &= \inf_{\PB{} \in \PsetB{}} \Qrob{\pi}{\PB{}}(b_t, a_t)\\
    &= \inf_{(\PT{}, \PZ{}) \in \PsetT{} \times \PsetZ{}} \Qrob{\pi}{\Phi_{\text{TH}}(\PT{}, \PZ{})}(b_t, a_t)\\
    &= \inf_{(\PT{}, \PZ{}) \in \PsetT{} \times \PsetZ{}} \Qrob{\pi}{\PT{}, \PZ{}}(b_t, a_t)\\
    &= \Qrob{\pi}{\PsetT{}, \PsetZ{}}(b_t, a_t),
\end{align*}
where the equalities follow from \eqref{eq:QrobBdef}, \eqref{eq:InducedUncSet}, \eqref{eq:nonrobust_equiv} and \eqref{eq:QROBPOMDPDef}, respectively.
\end{proof}

\section{Proof of Theorem \ref{theorem:approximation_bound}}\label{proof:Thm2}
To prove this theorem, we will first need to prove the following two lemmas, which will be used to bound the error between the robust action-value functions under the induced belief uncertainty set $\PsetB{}$ and the ball-based belief uncertainty set $\PsetBtilde{}$:
\subsection{Proof of Lemma \ref{lemma:lipshitz_robust_value}}
\begin{restatedlemmaref}{lemma:lipshitz_robust_value}[Lipschitz Continuity of Robust Value and Q-Value Functions]
For any time-step $t$, history-dependent policy $\pi$ and beliefs $b_t, b'_t$,
\[
 |\Vrob{\pi}{\PsetT{},\PsetZ{}}(b_t)-\Vrob{\pi}{\PsetT{},\PsetZ{}}(b'_t)|
 \le V_{\max}\TV{b_t}{b'_t},
\]
and the same holds for $\Qrob{\pi}{\PsetT{},\PsetZ{}}(\cdot, a_t)$, $\Vrob{*}{\PsetT{},\PsetZ{}}$ and $\Qrob{*}{\PsetT{},\PsetZ{}}(\cdot, a_t)$ for every action $a_t$.
\end{restatedlemmaref}
The lemma holds for any uncertainty sets $\PsetT{}$ and $\PsetZ{}$, rectangular or not, and is of independent interest.

\begin{proof}
For a single model pair, this Lipschitz property is known \citep{Kara19arxiv}; we give a short proof and then extend it to the robust value.

\emph{Single model pair.} Fix a model pair $(\PT{}, \PZ{})$ and a policy $\pi$. As the reward is state-dependent, the value is the expected discounted sum of the state rewards, $\Vrob{\pi}{\PT{},\PZ{}}(b_t) = \mathbb{E}\bigl[\sum_{k\ge t}\gamma^{k-t}R(s_k,a_k)\bigr]$, where $s_t\sim b_t$ and, for $k\ge t$, $a_k\sim\pi_k(\cdot\mid h_k)$, $s_{k+1}\sim\PT{k}(\cdot\mid s_k,a_k)$ and $z_{k+1}\sim\PZ{k+1}(\cdot\mid s_{k+1})$. As in the proof of \citet{Kara19arxiv} (their Theorem~2.13), we compare $b_t$ and $b'_t$ under the same policy $\pi$ and the same history $h_t$; only the belief changes. The belief $b_t$ enters only through $s_t\sim b_t$, so conditioning on $s_t$ gives
\begin{align*}
\Vrob{\pi}{\PT{},\PZ{}}(b_t) &= \E{s_t\sim b_t}\bigl[W(s_t)\bigr],\\
W(s_t) &\triangleq \mathbb{E}\Bigl[\sum_{k\ge t}\gamma^{k-t}R(s_k,a_k)\Bigm| s_t\Bigr],
\end{align*}
where $W$ does not depend on $b_t$ and $0\le W\le V_{\max}$. By \eqref{eq:tv_dual}, $\E{P}[f]-\E{P'}[f]\le\TV{P}{P'}$ for every $f$ with values in $[0,1]$, so, with $f = W/V_{\max}$,
\begin{equation}\label{eq:lip_fixed_policy}
\Vrob{\pi}{\PT{},\PZ{}}(b_t)-\Vrob{\pi}{\PT{},\PZ{}}(b'_t) \le V_{\max}\TV{b_t}{b'_t}.
\end{equation}
Exchanging $b_t$ and $b'_t$ in \eqref{eq:lip_fixed_policy} proves the claim for a single model pair.

\emph{Robust value.} For any two bounded functions $f, g$ on the same set, $\inf f-\inf g\le\sup(f-g)$. Hence, by \eqref{eq:VROBPOMDPDef} and \eqref{eq:lip_fixed_policy} for every pair, the robust value of a fixed policy satisfies \eqref{eq:lip_fixed_policy} too:
\begin{align*}
&\Vrob{\pi}{\PsetT{},\PsetZ{}}(b_t)-\Vrob{\pi}{\PsetT{},\PsetZ{}}(b'_t)\\
&\quad\le \sup_{(\PT{},\PZ{})\in\PsetT{}\times\PsetZ{}}\bigl(\Vrob{\pi}{\PT{},\PZ{}}(b_t)-\Vrob{\pi}{\PT{},\PZ{}}(b'_t)\bigr)\\
&\quad\le V_{\max}\TV{b_t}{b'_t}.
\end{align*}
Exchanging $b_t$ and $b'_t$ proves the claim for $\Vrob{\pi}{\PsetT{},\PsetZ{}}$. For $\Qrob{\pi}{\PsetT{},\PsetZ{}}(\cdot, a_t)$, the same proof applies with $a_t$ fixed instead of drawn from $\pi_t$. Finally, as $\Vrob{*}{\PsetT{},\PsetZ{}} = \sup_\pi\Vrob{\pi}{\PsetT{},\PsetZ{}}$ and $\Qrob{*}{\PsetT{},\PsetZ{}} = \sup_\pi\Qrob{\pi}{\PsetT{},\PsetZ{}}$ (Section~\ref{sec:preliminaries}), and $\sup f-\sup g\le\sup(f-g)$, the claim holds for the optimal values too.
\end{proof}

\subsection{Proof of Lemma \ref{lemma:bound_max_distance}}

\begin{lemma}
\label{lemma:bound_max_distance}
Under Assumption~\ref{assumption:ball_uncertainty}, for any time-step $t$ and belief-action pair $(b_t, a_t)$,
\begin{align*}
&D_{\max}(b_t, a_t)\\
&\quad\triangleq \sup_{\PB{t}\in\PsetB{t}}\W{\PB{t}(\cdot\mid b_t, a_t)}{\PB{t}^{o}(\cdot\mid b_t, a_t)}\\
&\quad\le 3(\rho_T + \rho_Z),
\end{align*}
where $\PB{t}^o \triangleq \Phi_{TH}(\PT{t}^o, \PZ{t+1}^o)$ is the nominal belief transition model.
\end{lemma}

\begin{proof}
Fix $t$, $(b_t, a_t)$ and models $\PT{t}$, $\PZ{t+1}$ in the uncertainty sets of Assumption~\ref{assumption:ball_uncertainty}, and let $\PB{t} = \Phi_{TH}(\PT{t}, \PZ{t+1})$. Every function $h$ below takes values in $[0,1]$.

\emph{Step 1: the propagated beliefs.} For every $h$,
\begin{align*}
&\E{s'\sim\bm_{t+1}}\bigl[h(s')\bigr] - \E{s'\sim\bom_{t+1}}\bigl[h(s')\bigr]\\
&\quad\overset{(i)}{=} \E{s\sim b_t}\Bigl[\E{s'\sim\PT{t}(\cdot\mid s,a_t)}\bigl[h(s')\bigr] - \E{s'\sim\PT{t}^o(\cdot\mid s,a_t)}\bigl[h(s')\bigr]\Bigr]\\
&\quad\overset{(ii)}{\le} \E{s\sim b_t}\Bigl[\TV{\PT{t}(\cdot\mid s,a_t)}{\PT{t}^o(\cdot\mid s,a_t)}\Bigr]\\
&\quad\overset{(iii)}{\le} \rho_T,
\end{align*}
by (i) the definition of $\bm_{t+1}$, (ii) \eqref{eq:tv_dual} and (iii) Assumption~\ref{assumption:ball_uncertainty}. As the bound holds for every $h$, it holds for their supremum, which is the $\mathcal{TV}$ distance by \eqref{eq:tv_dual}:
\begin{align*}
\TV{\bm_{t+1}}{\bom_{t+1}} &= \sup_{0\le h\le 1}\Bigl(\E{s'\sim\bm_{t+1}}\bigl[h(s')\bigr] - \E{s'\sim\bom_{t+1}}\bigl[h(s')\bigr]\Bigr)\\
&\le \rho_T.
\end{align*}

\emph{Step 2: the joint distributions of $(s', z)$.} For every $h$,
\begin{align}
&\E{(s',z)\sim P(\cdot\mid\bm_{t+1})}\bigl[h(s',z)\bigr] - \E{(s',z)\sim P^o(\cdot\mid\bom_{t+1})}\bigl[h(s',z)\bigr] \notag\\
&\quad\overset{(i)}{=} \E{s'\sim\bm_{t+1}}\E{z\sim\PZ{t+1}(\cdot\mid s')}\bigl[h(s',z)\bigr] \notag\\
&\qquad - \E{s'\sim\bom_{t+1}}\E{z\sim\PZ{t+1}(\cdot\mid s')}\bigl[h(s',z)\bigr] \notag\\
&\qquad + \E{s'\sim\bom_{t+1}}\E{z\sim\PZ{t+1}(\cdot\mid s')}\bigl[h(s',z)\bigr] \notag\\
&\qquad - \E{s'\sim\bom_{t+1}}\E{z\sim\PZ{t+1}^o(\cdot\mid s')}\bigl[h(s',z)\bigr] \notag\\
&\quad\overset{(ii)}{\le} \TV{\bm_{t+1}}{\bom_{t+1}} \notag\\
&\qquad + \E{s'\sim\bom_{t+1}}\Bigl[\TV{\PZ{t+1}(\cdot\mid s')}{\PZ{t+1}^o(\cdot\mid s')}\Bigr] \notag\\
&\quad\overset{(iii)}{\le} \rho_T + \rho_Z, \label{eq:lemma3_joint}
\end{align}
by (i) the definition of $P(s', z\mid\bm_{t+1})$, and adding and subtracting the middle two lines; (ii) \eqref{eq:tv_dual}, applied to the inner expectation as a function of $s'$ for the first two lines, and to $h(s',\cdot)$ for every $s'$ for the last two; and (iii) Step~1 and Assumption~\ref{assumption:ball_uncertainty}. For the observation distributions,
\begin{align}
&\TV{P(\cdot\mid\bm_{t+1})}{P^o(\cdot\mid\bom_{t+1})} \notag\\
&\overset{(i)}{=} \sup_{0\le h\le 1}\Bigl(\E{z\sim P(\cdot\mid\bm_{t+1})}\bigl[h(z)\bigr] - \E{z\sim P^o(\cdot\mid\bom_{t+1})}\bigl[h(z)\bigr]\Bigr) \notag\\
&\overset{(ii)}{=} \sup_{0\le h\le 1}\Bigl(\E{(s',z)\sim P(\cdot\mid\bm_{t+1})}\bigl[h(z)\bigr] - \E{(s',z)\sim P^o(\cdot\mid\bom_{t+1})}\bigl[h(z)\bigr]\Bigr) \notag\\
&\overset{(iii)}{\le} \rho_T + \rho_Z, \label{eq:lemma3_obs}
\end{align}
by (i) \eqref{eq:tv_dual}, (ii) the definition of $P(z\mid\bm_{t+1})$ as the $z$-marginal of $P(s', z\mid\bm_{t+1})$, and likewise for the nominal models, and (iii) \eqref{eq:lemma3_joint} for every such $h$.

\emph{Step 3: the belief transitions.} Let $f$ be $1$-Lipschitz in $\mathcal{TV}$. Then
\begin{align*}
&\E{b_{t+1}\sim\PB{t}(\cdot\mid b_t,a_t)}\bigl[f(b_{t+1})\bigr]\\
&\quad - \E{b_{t+1}\sim\PB{t}^o(\cdot\mid b_t,a_t)}\bigl[f(b_{t+1})\bigr]\\
&\overset{(i)}{=} \E{z\sim P(\cdot\mid\bm_{t+1})}\E{b_{t+1}\sim\delta_{\psi(\bm_{t+1},z)}}\bigl[f(b_{t+1})\bigr]\\
&\quad - \E{z\sim P^o(\cdot\mid\bom_{t+1})}\E{b_{t+1}\sim\delta_{\psi^o(\bom_{t+1},z)}}\bigl[f(b_{t+1})\bigr]\\
&\overset{(ii)}{=} \E{z\sim P(\cdot\mid\bm_{t+1})}\bigl[f(\psi(\bm_{t+1},z))\bigr]\\
&\quad - \E{z\sim P^o(\cdot\mid\bom_{t+1})}\bigl[f(\psi^o(\bom_{t+1},z))\bigr]\\
&\overset{(iii)}{=} \E{z\sim P(\cdot\mid\bm_{t+1})}\bigl[f(\psi(\bm_{t+1},z))\bigr]\\
&\quad - \E{z\sim P(\cdot\mid\bm_{t+1})}\bigl[f(\psi^o(\bom_{t+1},z))\bigr]\\
&\quad + \E{z\sim P(\cdot\mid\bm_{t+1})}\bigl[f(\psi^o(\bom_{t+1},z))\bigr]\\
&\quad - \E{z\sim P^o(\cdot\mid\bom_{t+1})}\bigl[f(\psi^o(\bom_{t+1},z))\bigr]\\
&\triangleq (A) + (B),
\end{align*}
by (i) the belief transition in the conventions, (ii) the expectation of $f$ under a point mass $\delta_x$ being $f(x)$, and (iii) adding and subtracting the middle two lines; $(A)$ denotes the first two lines of (iii) and $(B)$ the last two.

In $(B)$, the function $z\mapsto f(\psi^o(\bom_{t+1},z))$ takes values in an interval of length at most one, as $f$ is $1$-Lipschitz in $\mathcal{TV}$ and $\mathcal{TV} \le 1$. Subtracting the lower end of this interval, which does not change $(B)$, maps it into $[0,1]$, so by \eqref{eq:tv_dual} and \eqref{eq:lemma3_obs}, $(B) \le \TV{P(\cdot\mid\bm_{t+1})}{P^o(\cdot\mid\bom_{t+1})} \le \rho_T + \rho_Z$. For $(A)$, let
\begin{equation*}
h(s',z) \triangleq \begin{cases} 1, & \psi(\bm_{t+1},z)(s') > \psi^o(\bom_{t+1},z)(s'),\\ 0, & \text{otherwise}, \end{cases}
\end{equation*}
which, for every $z$, attains the supremum in \eqref{eq:tv_dual} for the $\mathcal{TV}$ distance between the posteriors $\psi(\bm_{t+1},z)$ and $\psi^o(\bom_{t+1},z)$. Then
\begin{align*}
&(A) \overset{(i)}{=} \E{z\sim P(\cdot\mid\bm_{t+1})}\bigl[f(\psi(\bm_{t+1},z)) - f(\psi^o(\bom_{t+1},z))\bigr]\\
&\overset{(ii)}{\le} \E{z\sim P(\cdot\mid\bm_{t+1})}\Bigl[\TV{\psi(\bm_{t+1},z)}{\psi^o(\bom_{t+1},z)}\Bigr]\\
&\overset{(iii)}{=} \E{z\sim P(\cdot\mid\bm_{t+1})}\E{s'\sim\psi(\bm_{t+1},z)}\bigl[h(s',z)\bigr]\\
&\quad - \E{z\sim P(\cdot\mid\bm_{t+1})}\E{s'\sim\psi^o(\bom_{t+1},z)}\bigl[h(s',z)\bigr]\\
&\overset{(iv)}{=} \E{(s',z)\sim P(\cdot\mid\bm_{t+1})}\bigl[h(s',z)\bigr]\\
&\quad - \E{(s',z)\sim P^o(\cdot\mid\bom_{t+1})}\bigl[h(s',z)\bigr]\\
&\quad + \E{(s',z)\sim P^o(\cdot\mid\bom_{t+1})}\bigl[h(s',z)\bigr]\\
&\quad - \E{z\sim P(\cdot\mid\bm_{t+1})}\E{s'\sim\psi^o(\bom_{t+1},z)}\bigl[h(s',z)\bigr]\\
&\overset{(v)}{=} \E{(s',z)\sim P(\cdot\mid\bm_{t+1})}\bigl[h(s',z)\bigr]\\
&\quad - \E{(s',z)\sim P^o(\cdot\mid\bom_{t+1})}\bigl[h(s',z)\bigr]\\
&\quad + \E{z\sim P^o(\cdot\mid\bom_{t+1})}\E{s'\sim\psi^o(\bom_{t+1},z)}\bigl[h(s',z)\bigr]\\
&\quad - \E{z\sim P(\cdot\mid\bm_{t+1})}\E{s'\sim\psi^o(\bom_{t+1},z)}\bigl[h(s',z)\bigr]\\
&\overset{(vi)}{\le} (\rho_T + \rho_Z) + \TV{P^o(\cdot\mid\bom_{t+1})}{P(\cdot\mid\bm_{t+1})}\\
&\overset{(vii)}{\le} 2(\rho_T + \rho_Z),
\end{align*}
by (i) the definition of $(A)$ and the linearity of the expectation; (ii) the $1$-Lipschitz property of $f$, $f(\psi(\bm_{t+1},z)) - f(\psi^o(\bom_{t+1},z)) \le \TV{\psi(\bm_{t+1},z)}{\psi^o(\bom_{t+1},z)}$ for every $z$; (iii) the choice of $h$; (iv) the definition of $\psi$, by which $P(s', z\mid\bm_{t+1}) = P(z\mid\bm_{t+1})\,\psi(\bm_{t+1}, z)(s')$, for the first line, and adding and subtracting the middle two lines; (v) the same for the nominal models in the third line; (vi) \eqref{eq:lemma3_joint} for the first two lines, and \eqref{eq:tv_dual}, applied to the inner expectation as a function of $z$, for the last two; and (vii) \eqref{eq:lemma3_obs}, as $\mathcal{TV}$ is symmetric.

Hence $(A) + (B) \le 3(\rho_T + \rho_Z)$: the expectations of $f$ under $\PB{t}(\cdot\mid b_t,a_t)$ and $\PB{t}^o(\cdot\mid b_t,a_t)$ differ by at most $3(\rho_T + \rho_Z)$. As this holds for every $f$ that is $1$-Lipschitz in $\mathcal{TV}$, it holds for their supremum, which is the $\mathcal{W}_1$ distance by its definition (Section~\ref{sec:preliminaries}):
\begin{align*}
&\W{\PB{t}(\cdot\mid b_t,a_t)}{\PB{t}^o(\cdot\mid b_t,a_t)}\\
&\quad= \sup_{f}\Bigl(\E{b_{t+1}\sim\PB{t}(\cdot\mid b_t,a_t)}\bigl[f(b_{t+1})\bigr]\\
&\qquad\qquad - \E{b_{t+1}\sim\PB{t}^o(\cdot\mid b_t,a_t)}\bigl[f(b_{t+1})\bigr]\Bigr)\\
&\quad\le 3(\rho_T + \rho_Z),
\end{align*}
where the supremum is over all $f$ that are $1$-Lipschitz in $\mathcal{TV}$. The models were arbitrary, and every $\PB{t} \in \PsetB{t}$ is $\Phi_{TH}(\PT{t}, \PZ{t+1})$ for some models in the uncertainty sets \eqref{eq:InducedUncSet}. Hence the bound holds for every $\PB{t} \in \PsetB{t}$, and so for their supremum, $D_{\max}(b_t, a_t) \le 3(\rho_T + \rho_Z)$.
\end{proof}

\subsection{Proof of Theorem \ref{theorem:approximation_bound}}

After proving Lemma \ref{lemma:lipshitz_robust_value} and Lemma \ref{lemma:bound_max_distance}, we are now ready to prove Theorem \ref{theorem:approximation_bound}, which bounds the error introduced by using the tractable ball belief uncertainty set $\PsetBtilde{}$ instead of the original induced belief uncertainty set $\PsetB{}$.

\begin{restatedtheorem}[Tractable Uncertainty Set Approximation Bound]
Under Assumption \ref{assumption:ball_uncertainty}, for any time-step $t$ and belief-action pair $(b_t,a_t)$ the difference between the optimal robust action-value functions under the induced and ball belief uncertainty sets is bounded by:
\begin{align}
    &\left|\Qrob{*}{\PsetB{}}(b_t, a_t) - \Qrob{*}{\PsetBtilde{}}(b_t, a_t)\right| \notag\\
    &\quad\le \frac{\gamma V_{\max}}{1-\gamma}\max\left\{3\left[\rho_T +\rho_Z\right] - \rho_{\B}, \; \rho_{\B} \right\}.
\end{align}
\end{restatedtheorem}

\begin{proof}
As the model selection may depend on the history (after Assumption~\ref{assumption:ball_uncertainty}), and hence on the belief, $\PsetB{}$ is rectangular, so $\Vrob{*}{\PsetB{}}$ satisfies the robust Bellman equation \citep{Iyengar05or}
\begin{align*}
&\Qrob{*}{\PsetB{}}(b_t, a_t) = R(b_t, a_t)\\
&\quad + \gamma\inf_{\PB{t}\in\PsetB{t}}\E{b_{t+1}\sim\PB{t}(\cdot\mid b_t,a_t)}\bigl[\Vrob{*}{\PsetB{}}(b_{t+1})\bigr],
\end{align*}
with $\Vrob{*}{\PsetB{}}(b) = \sup_{a}\Qrob{*}{\PsetB{}}(b, a)$, and likewise for the ball set $\PsetBtilde{}$, which is defined separately for every $(b, a)$. By Theorem~\ref{thm:equivalence} and Lemma~\ref{lemma:lipshitz_robust_value}, $\Vrob{*}{\PsetB{}}$ is $V_{\max}$-Lipschitz in $\mathcal{TV}$.

Subtracting the two Bellman equations, the reward cancels:

\begin{align*}
    &\left|\Qrob{*}{\PsetB{}}(b_t, a_t) - \Qrob{*}{\PsetBtilde{}}(b_t, a_t)\right| \\
    &= \gamma\biggl|\inf_{\PB{t} \in \PsetB{t}}\E{\PB{{t}}}\left[\Vrob{*}{\PsetB{}}(b_{t+1})\right] \\
    &\qquad - \inf_{\PB{t} \in \PsetBtilde{{t}}}\E{\PB{{t}}}\left[\Vrob{*}{\PsetBtilde{}}(b_{t+1})\right]\biggr|
\end{align*}

To decouple the difference in the uncertainty sets from the difference in the value functions, we add and subtract an intermediate term where the uncertainty is taken from the tractable set $\PsetBtilde{t}$, but the value function is evaluated using the true set $\PsetB{}$:

\begin{equation*}
    \left|\Qrob{*}{\PsetB{}}(b_t, a_t) - \Qrob{*}{\PsetBtilde{}}(b_t, a_t)\right| \le \gamma\,(A) + \gamma\,(B),
\end{equation*}
where $(A)$ is the difference due to the uncertainty sets and $(B)$ the difference due to the value functions:
\begin{align*}
    (A) &\triangleq \Bigl|\inf_{\PB{t} \in \PsetB{{t}}}\E{\PB{{t}}}\bigl[\Vrob{*}{\PsetB{}}(b_{t+1})\bigr]\\
    &\qquad - \inf_{\PB{t} \in \PsetBtilde{{t}}}\E{\PB{{t}}}\bigl[\Vrob{*}{\PsetB{}}(b_{t+1})\bigr]\Bigr|,\\
    (B) &\triangleq \Bigl|\inf_{\PB{t} \in \PsetBtilde{{t}}}\E{\PB{{t}}}\bigl[\Vrob{*}{\PsetB{}}(b_{t+1})\bigr]\\
    &\qquad - \inf_{\PB{t} \in \PsetBtilde{{t}}}\E{\PB{{t}}}\bigl[\Vrob{*}{\PsetBtilde{}}(b_{t+1})\bigr]\Bigr|.
\end{align*}

We now bound term $(A)$. Write $P$ and $\tilde P$ for models in $\PsetB{t}$ and $\PsetBtilde{t}$, compared at $(b_t, a_t)$. The Hausdorff distance between the two sets is
\begin{align*}
&d_H(\PsetB{t}, \PsetBtilde{t}) \triangleq \max\Bigl\{\sup_{P\in\PsetB{t}}\inf_{\tilde P\in\PsetBtilde{t}}\W{P}{\tilde P},\\
&\phantom{d_H(\PsetB{t}, \PsetBtilde{t}) \triangleq \max\Bigl\{}\sup_{\tilde P\in\PsetBtilde{t}}\inf_{P\in\PsetB{t}}\W{P}{\tilde P}\Bigr\}:
\end{align*}
the first term is how far a model in $\PsetB{t}$ can be from the ball, and the second how far a model in the ball can be from $\PsetB{t}$. By the definition of $\mathcal{W}_1$ and the $V_{\max}$-Lipschitz property of $\Vrob{*}{\PsetB{}}$, $\E{P}[\Vrob{*}{\PsetB{}}] \le \E{\tilde P}[\Vrob{*}{\PsetB{}}] + V_{\max}\W{P}{\tilde P}$ for all $P$ and $\tilde P$. Taking the infimum over $P \in \PsetB{t}$, and then using the second term of $d_H$, gives for every $\tilde P \in \PsetBtilde{t}$
\begin{align*}
&\inf_{P\in\PsetB{t}}\E{P}\bigl[\Vrob{*}{\PsetB{}}\bigr]\\
&\quad\le \E{\tilde P}\bigl[\Vrob{*}{\PsetB{}}\bigr] + V_{\max}\inf_{P\in\PsetB{t}}\W{P}{\tilde P}\\
&\quad\le \E{\tilde P}\bigl[\Vrob{*}{\PsetB{}}\bigr] + V_{\max}\,d_H(\PsetB{t}, \PsetBtilde{t}).
\end{align*}
Taking the infimum over $\tilde P \in \PsetBtilde{t}$ bounds one side of $(A)$; exchanging the two sets, with the first term of $d_H$, bounds the other. Hence

\begin{equation}
    (A) \le V_{\max} d_H\left(\PsetB{t}, \PsetBtilde{t}\right).
    \label{eq:term_a_hausdorff}
\end{equation}

To bound $d_H$, recall that $\PsetBtilde{t}$ is the ball of radius $\rho_{\B}$ around the nominal model $\PB{t}^o$, and that every model in $\PsetB{t}$ is within $D_{\max}$ of $\PB{t}^o$ (Lemma~\ref{lemma:bound_max_distance}).
\begin{itemize}
    \item \emph{From $\PsetB{t}$ to the ball.} A model in $\PsetB{t}$ is at most $D_{\max}$ from the centre of the ball, so moving it toward the centre by at most $D_{\max} - \rho_{\B}$ brings it into the ball. The first term of $d_H$ is at most $\max\{D_{\max} - \rho_{\B}, 0\}$.
    \item \emph{From the ball to $\PsetB{t}$.} The centre $\PB{t}^o$ is in $\PsetB{t}$, as it is induced by the nominal models, and every model in the ball is within $\rho_{\B}$ of it. The second term of $d_H$ is at most $\rho_{\B}$.
\end{itemize}
\begin{center}
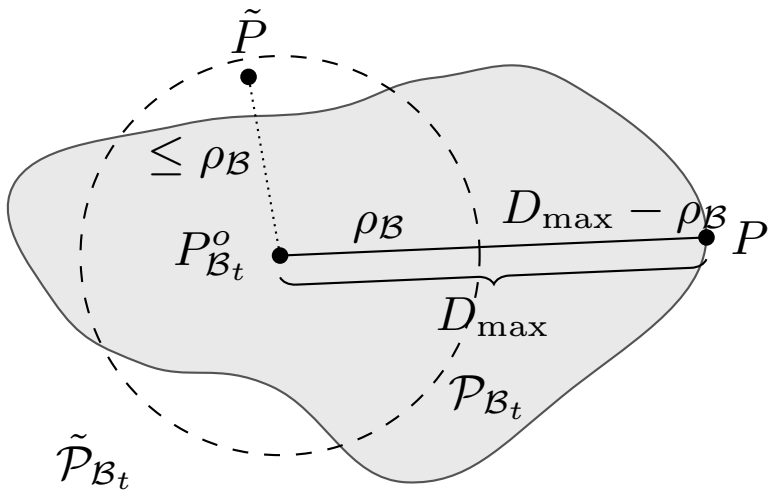

\begin{tikzpicture}[>=stealth, scale=1.2, font=\footnotesize]
\coordinate (O) at (0,0);
\coordinate (P) at (2.35,0.1);
\coordinate (Q) at ($(O)!1.1cm!(P)$);
\coordinate (Pt) at (100:1.0);
\draw[fill=gray!17, draw=gray!65!black] plot[smooth cycle, tension=0.75] coordinates
  {(2.35,0.1) (1.6,0.95) (0.85,0.98) (0.25,0.8) (-0.55,0.72) (-1.45,0.42) (-1.25,-0.25) (-0.75,-0.6) (-0.05,-0.72) (0.7,-1.25) (1.55,-0.78)};
\draw[dashed] (O) circle (1.1);
\draw (O) -- node[above, inner sep=1.5pt] {$\rho_{\B}$} (Q);
\draw (Q) -- node[above, inner sep=1.5pt, pos=0.6] {$D_{\max} - \rho_{\B}$} (P);
\draw[decorate, decoration={brace, mirror, amplitude=3pt}] ($(O)+(0,-0.12)$) -- node[below=2pt] {$D_{\max}$} ($(P)+(0,-0.12)$);
\draw[densely dotted] (O) -- node[left, inner sep=1.5pt, pos=0.55] {$\le\rho_{\B}$} (Pt);
\fill (O) circle (1.3pt) node[left=2pt] {$\PB{t}^o$};
\fill (P) circle (1.3pt) node[right=1pt] {$P$};
\fill (Pt) circle (1.3pt) node[above=1pt] {$\tilde P$};
\node at (1.15,-0.78) {$\PsetB{t}$};
\node[anchor=north east] at (232:1.12) {$\PsetBtilde{t}$};
\end{tikzpicture}
\captionof{figure}{The induced set $\PsetB{t}$ (gray) and the ball $\PsetBtilde{t}$ (dashed) of radius $\rho_{\B}$ around the nominal model $\PB{t}^o \in \PsetB{t}$. A model $P \in \PsetB{t}$ is at most $D_{\max}$ from the centre, so at most $D_{\max} - \rho_{\B}$ from the ball; a model $\tilde P$ in the ball is at most $\rho_{\B}$ from the centre, which is in $\PsetB{t}$.}
\label{fig:hausdorff}
\end{center}
Hence $d_H(\PsetB{t}, \PsetBtilde{t}) \le \max\{D_{\max} - \rho_{\B}, \rho_{\B}\}$. Substituting this and the $D_{\max}$ bound from Lemma~\ref{lemma:bound_max_distance} into Equation \ref{eq:term_a_hausdorff} yields:

\begin{equation}
    (A) \le V_{\max}\max\left\{3\left(\rho_T + \rho_Z\right) - \rho_{\B}, \; \rho_{\B}\right\}
    \label{eq:bound_term_a_final}
\end{equation}

We now bound term $(B)$. Since the outer infimum and the expected values are taken over the exact same set $\PsetBtilde{t}$, we can bound the difference of the expectations by the maximum possible absolute difference between the two value functions over all possible next beliefs $b_{t+1}$ (i.e., the infinity norm):

\begin{equation}
\begin{split}
    (B) &\le \sup_{\PB{t} \in \PsetBtilde{{t}}}\E{b_{t+1} \sim \PB{{t}}(\cdot \mid b_t, a_t)}\left[ \left|\Vrob{*}{\PsetB{}}(b_{t+1}) - \Vrob{*}{\PsetBtilde{}}(b_{t+1})\right|\right] \\
    &\le \left\|\Vrob{*}{\PsetB{}} - \Vrob{*}{\PsetBtilde{}}\right\|_{\infty}
\end{split}
    \label{eq:bound_term_b_final}
\end{equation}

Notice that the absolute difference between optimal value functions $V^*$ at a state is bounded by the absolute difference between optimal action-value functions $Q^*$ maximized over actions. Therefore, combining our bounds for $(A)$ and $(B)$ from Equations \ref{eq:bound_term_a_final} and \ref{eq:bound_term_b_final}, we get a recursive inequality for the maximum error in the $Q$-function over the entire state-action space:

\begin{align*}
    &\bigl\lVert\Qrob{*}{\PsetB{}} - \Qrob{*}{\PsetBtilde{}}\bigr\rVert_{\infty}
    \le \gamma\bigl\lVert\Qrob{*}{\PsetB{}} - \Qrob{*}{\PsetBtilde{}}\bigr\rVert_{\infty}\\
    &\qquad + \gamma V_{\max}\max\left\{3\left(\rho_T + \rho_Z\right) - \rho_{\B}, \; \rho_{\B}\right\}.
\end{align*}

Finally, we recursively expand the action-value function difference on the left side of the inequality to prove the final bound:

\begin{align*}
    &\left|\Qrob{*}{\PsetB{}}(b_t, a_t) - \Qrob{*}{\PsetBtilde{}}(b_t, a_t)\right| \\
    &\quad\le \frac{\gamma V_{\max}}{1-\gamma}\max\left\{3\left(\rho_T + \rho_Z\right) - \rho_{\B}, \; \rho_{\B}\right\}
\end{align*}

This completes the proof.
\end{proof}

\section{Proof of Theorem \ref{theorem:transitioning_to_particle}}\label{proof:Thm3}

\subsection{Particle beliefs and the matched $\mathcal{TV}$ distance}\label{app:particle_metric}
We view a particle belief $\bbar = \{(s^{(i)}, w^{(i)})\}_{i=1}^C$ as its $C$ weighted particles, in any order. It represents the distribution $\bbar(s)$ of \eqref{eq:particle_belief}, but the particle belief MDP moves every particle separately (Definition~\ref{def:PB_MDP}).

\textbf{The $\mathcal{TV}$ distance is not a metric on particle beliefs.} Equal particle beliefs represent the same distribution, but not conversely:
\begin{equation*}
\TV{\bbar}{\bbar'} = 0 \;\not\Rightarrow\; \bbar = \bbar'.
\end{equation*}
For example (Figure~\ref{fig:pb_example}), let $\Sspace = \{s, s', A, B, D\}$, $\Aspace = \{g_A, g_B\}$, a single observation, and, for every action $a$,
\begin{align*}
&\PT{}(\cdot\mid s, a) = \tfrac12\delta_A + \tfrac12\delta_B, \qquad \PT{}(\cdot\mid s', a) = \delta_D,\\
&\PT{}(\cdot\mid x, a) = \delta_x \quad\text{for } x \in \{A, B, D\},\\
&R(x, a) = \begin{cases} 1, & (x, a) \in \{(A, g_A), (B, g_B)\},\\ 0, & \text{otherwise}. \end{cases}
\end{align*}
With a single observation the weights never change, so from $\bbar_k = \{(s_k^{(i)}, w^{(i)})\}_{i=1}^C$ the particle belief MDP moves every particle independently and pays the weighted reward:
\begin{align*}
s_{k+1}^{(i)} &\sim \PT{}(\cdot\mid s_k^{(i)}, a_k),\\
R(\bbar_k, a_k) &= \textstyle\sum_{i=1}^C w^{(i)} R(s_k^{(i)}, a_k).
\end{align*}
Let $C = 3$ and
\begin{align*}
\bbar_0 &= \{(s,\tfrac13),(s,\tfrac13),(s',\tfrac13)\},\\
\bbar'_0 &= \{(s,\tfrac23),(s',\tfrac16),(s',\tfrac16)\}.
\end{align*}
Both represent $\tfrac23\delta_s + \tfrac13\delta_{s'}$, so $\TV{\bbar_0}{\bbar'_0} = 0$. After one step every particle is absorbed, so $\bbar_k = \bbar_1$ for $k \ge 1$, and $R(\bbar_0, a) = 0$ for every $a$. The optimal policy therefore earns $\max_a R(\bbar_1, a)$ at every step $k \ge 1$:
\begin{align*}
\Vrob{*}{\PBbar{}}(\bbar_0) &= \sum_{k\ge1}\gamma^k\,\mathbb{E}\bigl[\max_a R(\bbar_1, a)\bigr]\\
&= \frac{\gamma}{1-\gamma}\,\mathbb{E}\bigl[\max_a R(\bbar_1, a)\bigr].
\end{align*}
From $\bbar_0$, the two particles at $s$ reach the same state with probability $\frac12$ (best reward $\frac23$) and different states otherwise (best reward $\frac13$); from $\bbar'_0$, the particle at $s$ carries weight $\frac23$ (best reward $\frac23$). Hence
\begin{align*}
\Vrob{*}{\PBbar{}}(\bbar_0) &= \frac{\gamma}{1-\gamma}\Bigl(\frac12\cdot\frac23 + \frac12\cdot\frac13\Bigr) = \frac{\gamma}{2(1-\gamma)},\\
\Vrob{*}{\PBbar{}}(\bbar'_0) &= \frac{\gamma}{1-\gamma}\cdot\frac23 = \frac{2\gamma}{3(1-\gamma)}.
\end{align*}
The values differ, so $\bbar_0 \ne \bbar'_0$ as states of the particle belief MDP, although $\TV{\bbar_0}{\bbar'_0} = 0$.

\begin{center}
\begin{tikzpicture}[>=stealth, font=\scriptsize,
  st/.style={circle, draw, inner sep=0pt, minimum size=5.2mm, font=\footnotesize},
  pb/.style={inner sep=1.5pt}]
\node[st] (s) at (0,0) {$s$};
\node[st] (A) at (1.5,0.42) {$A$};
\node[st] (B) at (1.5,-0.42) {$B$};
\node[st] (sp) at (4.1,0) {$s'$};
\node[st] (D) at (5.4,0) {$D$};
\draw[->] (s) -- node[above, sloped, inner sep=1pt] {$\nicefrac12$} (A);
\draw[->] (s) -- node[below, sloped, inner sep=1pt] {$\nicefrac12$} (B);
\draw[->] (sp) -- node[above, inner sep=1pt] {$1$} (D);
\draw[->] (A) to[out=35, in=-35, looseness=6] (A);
\draw[->] (B) to[out=35, in=-35, looseness=6] (B);
\draw[->] (D) to[out=35, in=-35, looseness=6] (D);
\node[anchor=west] at (2.15,0.42) {$R(A, g_A) = 1$};
\node[anchor=west] at (2.15,-0.42) {$R(B, g_B) = 1$};
\node at (3.95,-1.05) {prob.};
\node at (4.95,-1.05) {outcome};
\node at (6.45,-1.05) {$\max_a R(\bbar_1, a)$};
\node[pb, anchor=west] (r1) at (-0.3,-2.03) {$\bbar_0 = (s,\nicefrac13)\,(s,\nicefrac13)\,(s',\nicefrac13)$};
\foreach \y/\lab/\r in {-1.46/{(A, A, D)}/{\nicefrac23}, -1.84/{(B, B, D)}/{\nicefrac23}, -2.22/{(A, B, D)}/{\nicefrac13}, -2.60/{(B, A, D)}/{\nicefrac13}} {
  \draw[->] (r1.east) -- (3.7,\y);
  \node at (3.95,\y) {$\nicefrac14$};
  \node at (4.95,\y) {$\lab$};
  \node at (6.45,\y) {$\r$};
}
\node[anchor=north west] at (-0.3,-2.3) {$\Vrob{*}{\PBbar{}}(\bbar_0) = \frac{\gamma}{1-\gamma}\cdot\frac12$};
\node[pb, anchor=west] (r2) at (-0.3,-3.55) {$\bbar'_0 = (s,\nicefrac23)\,(s',\nicefrac16)\,(s',\nicefrac16)$};
\foreach \y/\lab in {-3.36/{(A, D, D)}, -3.74/{(B, D, D)}} {
  \draw[->] (r2.east) -- (3.7,\y);
  \node at (3.95,\y) {$\nicefrac12$};
  \node at (4.95,\y) {$\lab$};
  \node at (6.45,\y) {$\nicefrac23$};
}
\node[anchor=north west] at (-0.3,-3.82) {$\Vrob{*}{\PBbar{}}(\bbar'_0) = \frac{\gamma}{1-\gamma}\cdot\frac23$};
\end{tikzpicture}

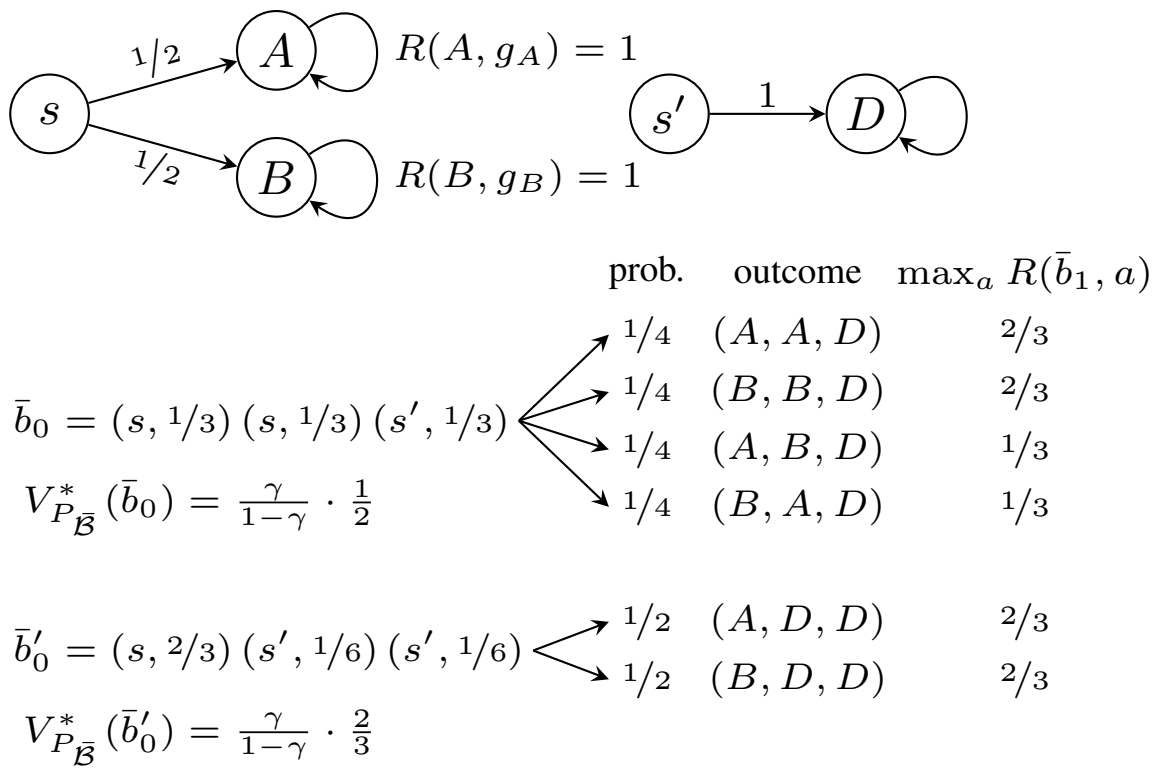
\captionof{figure}{The example of Appendix~\ref{app:particle_metric}. Top: the states; $A$, $B$ and $D$ are absorbing, and all other rewards are $0$. Bottom: one step of the particle belief MDP from $\bbar_0$ and $\bbar'_0$; the weights do not change, so each outcome lists the states of the three particles, with its probability and its best reward, which is then earned at every later step. Both particle beliefs represent $\frac23\delta_s + \frac13\delta_{s'}$, but their values differ.}
\label{fig:pb_example}
\end{center}

\textbf{The matched $\mathcal{TV}$ distance.} We therefore compare the particles themselves (Definition~\ref{def:matched_tv}): for $\bbar = \{(s^{(i)}, w^{(i)})\}_{i=1}^C$ and $\bbar' = \{(s'^{(i)}, w'^{(i)})\}_{i=1}^C$ with weights normalised to sum to one,
\begin{equation*}
\TVbar{\bbar}{\bbar'} = \min\,\frac12\sum_{i=1}^C\begin{cases}\lvert w^{(i)} - w'^{(i)}\rvert, & s^{(i)} = s'^{(i)},\\ w^{(i)} + w'^{(i)}, & s^{(i)} \ne s'^{(i)},\end{cases}
\end{equation*}
where the minimum is over the $C!$ orderings of the particles of $\bbar'$. For a fixed ordering, the sum is the $\mathcal{TV}$ distance between $\sum_i w^{(i)}\delta_{(i, s^{(i)})}$ and $\sum_i w'^{(i)}\delta_{(i, s'^{(i)})}$, the distributions of the pair (index, state). Hence $\TVbar{\bbar}{\bbar'} = 0$ exactly when some ordering gives $(s'^{(i)}, w'^{(i)}) = (s^{(i)}, w^{(i)})$ for every $i$, that is, when $\bbar' = \bbar$, and $\overline{\mathcal{TV}}$ inherits the triangle inequality of $\mathcal{TV}$, so it is a metric on particle beliefs. Note $\TV{\bbar}{\bbar'} \le \TVbar{\bbar}{\bbar'}$, with equality when neither particle belief has two particles at the same state.

\begin{lemma}[Particle-belief values are Lipschitz in matched $\mathcal{TV}$]\label{lemma:mimic}
For a non-robust particle belief MDP, any time $t_0$ and any particle beliefs $\bbar_{t_0}, \bbar'_{t_0}$,
\begin{equation*}
\bigl\lvert\Vrob{*}{\PBbar{}}(\bbar_{t_0}) - \Vrob{*}{\PBbar{}}(\bbar'_{t_0})\bigr\rvert \le V_{\max}\,\TVbar{\bbar_{t_0}}{\bbar'_{t_0}},
\end{equation*}
and the same holds for $\Qrob{*}{\PBbar{}}(\cdot, a_{t_0})$ for every action $a_{t_0}$.
\end{lemma}
\begin{proof}
Write $\bbar_{t_0} = \{(s^{(i)}_{t_0}, w^{(i)}_{t_0})\}_{i=1}^C$ and $\bbar'_{t_0} = \{(s'^{(i)}_{t_0}, w'^{(i)}_{t_0})\}_{i=1}^C$.

\emph{Particle beliefs with zero weights.} The particle belief MDP reaches a particle belief whose weights are all zero only after an observation of probability zero (Section~\ref{sec:preliminaries}). For such a particle belief $\bbar$ and every action $a$, we set $\sum_{i=1}^C w^{(i)}\Vrob{*}{\PBbar{}}(\bbar) \triangleq 0$ and $\sum_{i=1}^C w^{(i)}\Qrob{*}{\PBbar{}}(\bbar, a) \triangleq 0$. If the weights of both particle beliefs compared in an inequality below are all zero, both its sides are zero, so we only consider pairs of particle beliefs with at least one positive weight.

\emph{No shared particle states.} If no particle state of $\bbar'_{t_0}$ is a particle state of $\bbar_{t_0}$, then $s'^{(i)}_{t_0} \ne s^{(i)}_{t_0}$ for every $i$, in every ordering of the particles of $\bbar'_{t_0}$, so, by Definition~\ref{def:matched_tv}, where the weights sum to one,
\begin{equation*}
\TVbar{\bbar_{t_0}}{\bbar'_{t_0}} = \frac12\sum_{i=1}^C\bigl(w^{(i)}_{t_0} + w'^{(i)}_{t_0}\bigr) = 1.
\end{equation*}
As the values lie in $[0, V_{\max}]$,
\begin{align*}
\bigl\lvert\Vrob{*}{\PBbar{}}(\bbar_{t_0}) - \Vrob{*}{\PBbar{}}(\bbar'_{t_0})\bigr\rvert &\le V_{\max}\\
&= V_{\max}\TVbar{\bbar_{t_0}}{\bbar'_{t_0}},
\end{align*}
and likewise for $\Qrob{*}{\PBbar{}}(\cdot, a_{t_0})$, so the lemma holds.

From now on, $\bbar_{t_0}$ and $\bbar'_{t_0}$ have at least one particle state in common, and the particles of $\bbar'_{t_0}$ are ordered to attain the minimum in Definition~\ref{def:matched_tv} (best matching). Let
\begin{equation*}
\mathcal{I}_{t_0} \triangleq \bigl\{i : s'^{(i)}_{t_0} = s^{(i)}_{t_0}\bigr\}
\end{equation*}
be the indices at which $\bbar_{t_0}$ and $\bbar'_{t_0}$ have the same particle state. As $\lvert w - w'\rvert = w + w' - 2\min\{w, w'\}$ and the weights in Definition~\ref{def:matched_tv} sum to one, Definition~\ref{def:matched_tv} gives
\begin{align}
\TVbar{\bbar_{t_0}}{\bbar'_{t_0}} &= \frac12\sum_{i\in\mathcal{I}_{t_0}}\bigl\lvert w^{(i)}_{t_0} - w'^{(i)}_{t_0}\bigr\rvert \notag\\
&\quad + \frac12\sum_{i\notin\mathcal{I}_{t_0}}\bigl(w^{(i)}_{t_0} + w'^{(i)}_{t_0}\bigr) \notag\\
&= \frac12\sum_{i=1}^C\bigl(w^{(i)}_{t_0} + w'^{(i)}_{t_0}\bigr) \notag\\
&\quad - \sum_{i\in\mathcal{I}_{t_0}}\min\bigl\{w^{(i)}_{t_0}, w'^{(i)}_{t_0}\bigr\} \notag\\
&= 1 - \sum_{i\in\mathcal{I}_{t_0}}\min\bigl\{w^{(i)}_{t_0}, w'^{(i)}_{t_0}\bigr\}. \label{eq:tvbar_shared}
\end{align}

\emph{The Bellman equation with weights.} From a particle belief $\bbar_t$ and an action $a_t$, the particle belief MDP (Section~\ref{sec:preliminaries}) propagates every particle, $s^{(i)}_{t+1}\sim\PT{t}(\cdot\mid s^{(i)}_t, a_t)$, and, after the observation $z$, sets the weights to $w^{(i)}_{t+1} = w^{(i)}_t\PZ{t+1}(z\mid s^{(i)}_{t+1})$, which need not sum to one. By its Bellman equation \citep{Puterman90chapter},
\begin{align}
&\Qrob{*}{\PBbar{}}(\bbar_t, a_t) = R(\bbar_t, a_t) \notag\\
&\quad + \gamma\textstyle\int\prod_{i=1}^C\PT{t}(s^{(i)}_{t+1}\mid s^{(i)}_t, a_t) \notag\\
&\qquad \E{z\sim P(\cdot\mid\bbarm_{t+1})}\bigl[\Vrob{*}{\PBbar{}}(\bbar_{t+1})\bigr]\,ds^{(1:C)}_{t+1}, \label{eq:particle_bellman}
\end{align}
with $\Vrob{*}{\PBbar{}}(\bbar_t) = \sup_{a_t}\Qrob{*}{\PBbar{}}(\bbar_t, a_t)$, where $\bbarm_{t+1} = \{(s^{(i)}_{t+1}, w^{(i)}_t)\}_{i=1}^C$ and $\bbar_{t+1} = \{(s^{(i)}_{t+1}, w^{(i)}_{t+1})\}_{i=1}^C$. By \eqref{eq:particle_belief} and Section~\ref{sec:preliminaries},
\begin{align*}
\textstyle\sum_{i=1}^C w^{(i)}_t\,R(\bbar_t, a_t) &= \textstyle\sum_{i=1}^C w^{(i)}_tR(s^{(i)}_t, a_t),\\
\textstyle\sum_{i=1}^C w^{(i)}_t\,P(z\mid\bbarm_{t+1}) &= \textstyle\sum_{i=1}^C w^{(i)}_{t+1},
\end{align*}
so multiplying \eqref{eq:particle_bellman} by $\sum_{i=1}^C w^{(i)}_t$, with the expectation over $z$ written as $\int P(z\mid\bbarm_{t+1})(\cdot)\,dz$, removes all normalisations:
\begin{align}
&\textstyle\sum_{i=1}^C w^{(i)}_t\,\Qrob{*}{\PBbar{}}(\bbar_t, a_t) \notag\\
&= \textstyle\sum_{i=1}^C w^{(i)}_tR(s^{(i)}_t, a_t) \notag\\
&\quad + \gamma\textstyle\int\prod_{i=1}^C\PT{t}(s^{(i)}_{t+1}\mid s^{(i)}_t, a_t) \notag\\
&\qquad \textstyle\int\sum_{i=1}^C w^{(i)}_{t+1}\,\Vrob{*}{\PBbar{}}(\bbar_{t+1})\,dz\,ds^{(1:C)}_{t+1}. \label{eq:particle_bellman_weighted}
\end{align}

\emph{Step 1: weighted values.} We show that, for every time $t$ and all particle beliefs $\bbar_t$ and $\bbar'_t$, with weights that need not sum to one and particles in any order,
\begin{align}
&\textstyle\sum_{i=1}^C w^{(i)}_t\,\Vrob{*}{\PBbar{}}(\bbar_t) - \sum_{i=1}^C w'^{(i)}_t\,\Vrob{*}{\PBbar{}}(\bbar'_t) \notag\\
&\quad\le V_{\max}D_t, \label{eq:weighted_values}\\
&D_t \triangleq \textstyle\sum_{i=1}^C w^{(i)}_t - \sum_{i\in\mathcal{I}_t}\min\bigl\{w^{(i)}_t, w'^{(i)}_t\bigr\}, \notag
\end{align}
where $\mathcal{I}_t \triangleq \{i : s'^{(i)}_t = s^{(i)}_t\}$ are the indices at which $\bbar_t$ and $\bbar'_t$ have the same particle state, as $\mathcal{I}_{t_0}$ above, and likewise for $\Qrob{*}{\PBbar{}}(\cdot, a_t)$ for every action $a_t$. As $\min\{w, w'\}\le w$, $D_t\ge0$.

Let $M$ be the largest violation of \eqref{eq:weighted_values}, relative to the total weight of the two particle beliefs:
\begin{align*}
M &\triangleq \sup_{t,\,\bbar_t,\,\bbar'_t}\Bigl(\textstyle\sum_{i=1}^C\bigl(w^{(i)}_t + w'^{(i)}_t\bigr)\Bigr)^{-1}\\
&\qquad\Bigl(\textstyle\sum_{i=1}^C w^{(i)}_t\,\Vrob{*}{\PBbar{}}(\bbar_t)\\
&\qquad - \textstyle\sum_{i=1}^C w'^{(i)}_t\,\Vrob{*}{\PBbar{}}(\bbar'_t) - V_{\max}D_t\Bigr),
\end{align*}
where the supremum is over all times $t$ and all pairs of particle beliefs $\bbar_t$, $\bbar'_t$ with at least one positive weight. Then \eqref{eq:weighted_values} states $M\le0$. As the values lie in $[0, V_{\max}]$ and $D_t\ge0$, the second factor is at most $V_{\max}\sum_{i=1}^C w^{(i)}_t\le V_{\max}\sum_{i=1}^C(w^{(i)}_t + w'^{(i)}_t)$, so $M\le V_{\max}$. Multiplying by $\sum_{i=1}^C(w^{(i)}_t + w'^{(i)}_t)$, the definition of $M$ gives, for every time $t$ and all particle beliefs $\bbar_t$ and $\bbar'_t$,
\begin{align}
&\textstyle\sum_{i=1}^C w^{(i)}_t\,\Vrob{*}{\PBbar{}}(\bbar_t) - \sum_{i=1}^C w'^{(i)}_t\,\Vrob{*}{\PBbar{}}(\bbar'_t) \notag\\
&\quad\le V_{\max}D_t + M\textstyle\sum_{i=1}^C\bigl(w^{(i)}_t + w'^{(i)}_t\bigr). \label{eq:weighted_M}
\end{align}

Fix $t$, $\bbar_t$, $\bbar'_t$ and $a_t$. As $0\le R\le R_{\max}$, $s'^{(i)}_t = s^{(i)}_t$ for $i\in\mathcal{I}_t$, and $\min\{w, w'\}$ is at most both $w$ and $w'$,
\begin{align*}
&\textstyle\sum_{i=1}^C w^{(i)}_tR(s^{(i)}_t, a_t) - \sum_{i=1}^C w'^{(i)}_tR(s'^{(i)}_t, a_t)\\
&\le \textstyle\sum_{i=1}^C w^{(i)}_tR(s^{(i)}_t, a_t)\\
&\quad - \textstyle\sum_{i\in\mathcal{I}_t}\min\bigl\{w^{(i)}_t, w'^{(i)}_t\bigr\}R(s^{(i)}_t, a_t)\\
&= \textstyle\sum_{i\in\mathcal{I}_t}\bigl(w^{(i)}_t - \min\bigl\{w^{(i)}_t, w'^{(i)}_t\bigr\}\bigr)R(s^{(i)}_t, a_t)\\
&\quad + \textstyle\sum_{i\notin\mathcal{I}_t}w^{(i)}_tR(s^{(i)}_t, a_t)\\
&\le R_{\max}\Bigl(\textstyle\sum_{i\in\mathcal{I}_t}\bigl(w^{(i)}_t - \min\bigl\{w^{(i)}_t, w'^{(i)}_t\bigr\}\bigr)\\
&\quad + \textstyle\sum_{i\notin\mathcal{I}_t}w^{(i)}_t\Bigr)\\
&= R_{\max}\Bigl(\textstyle\sum_{i=1}^C w^{(i)}_t - \sum_{i\in\mathcal{I}_t}\min\bigl\{w^{(i)}_t, w'^{(i)}_t\bigr\}\Bigr)\\
&= R_{\max}D_t.
\end{align*}

The particles $s^{(1:C)}_{t+1}$ of $\bbar_{t+1}$ and $s'^{(1:C)}_{t+1}$ of $\bbar'_{t+1}$ are propagated independently, with the distribution
\begin{align*}
p &\triangleq \textstyle\prod_{i=1}^C\PT{t}(s^{(i)}_{t+1}\mid s^{(i)}_t, a_t)\\
&\quad\times\textstyle\prod_{i=1}^C\PT{t}(s'^{(i)}_{t+1}\mid s'^{(i)}_t, a_t).
\end{align*}
To compare particle beliefs at time $t+1$ that share the particles in $\mathcal{I}_t$, let $\bbar''_{t+1}$ have the particles of $\bbar_{t+1}$ at the indices in $\mathcal{I}_t$, the particles of $\bbar'_{t+1}$ at the other indices, and the weights of $\bbar'_t$ updated with them:
\begin{align*}
\bbar''_{t+1} &\triangleq \bigl\{\bigl(s''^{(i)}_{t+1}, w''^{(i)}_{t+1}\bigr)\bigr\}_{i=1}^C,\\
s''^{(i)}_{t+1} &\triangleq \begin{cases} s^{(i)}_{t+1}, & i\in\mathcal{I}_t,\\ s'^{(i)}_{t+1}, & i\notin\mathcal{I}_t,\end{cases}\\
w''^{(i)}_{t+1} &\triangleq w'^{(i)}_t\PZ{t+1}(z\mid s''^{(i)}_{t+1}).
\end{align*}
Under $p$, the particles $s''^{(1:C)}_{t+1}$ are independent with the distributions $\PT{t}(\cdot\mid s^{(i)}_t, a_t)$ for $i\in\mathcal{I}_t$ and $\PT{t}(\cdot\mid s'^{(i)}_t, a_t)$ otherwise. As $s'^{(i)}_t = s^{(i)}_t$ for $i\in\mathcal{I}_t$, these are the distributions of the particles $s'^{(1:C)}_{t+1}$ of $\bbar'_{t+1}$, so $\bbar''_{t+1}$ has the same distribution as $\bbar'_{t+1}$ for every $z$, and
\begin{align*}
&\textstyle\int\prod_{i=1}^C\PT{t}(s'^{(i)}_{t+1}\mid s'^{(i)}_t, a_t)\\
&\qquad\textstyle\int\sum_{i=1}^C w'^{(i)}_{t+1}\,\Vrob{*}{\PBbar{}}(\bbar'_{t+1})\,dz\,ds'^{(1:C)}_{t+1}\\
&= \textstyle\int p\int\sum_{i=1}^C w''^{(i)}_{t+1}\,\Vrob{*}{\PBbar{}}(\bbar''_{t+1})\,dz\,ds^{(1:C)}_{t+1}ds'^{(1:C)}_{t+1}.
\end{align*}
Hence, by \eqref{eq:particle_bellman_weighted} for $\bbar_t$, where the distribution of $s'^{(1:C)}_{t+1}$ integrates to one, and for $\bbar'_t$, with the display above,
\begin{align}
&\textstyle\sum_{i=1}^C w^{(i)}_t\,\Qrob{*}{\PBbar{}}(\bbar_t, a_t) - \sum_{i=1}^C w'^{(i)}_t\,\Qrob{*}{\PBbar{}}(\bbar'_t, a_t) \notag\\
&= \textstyle\sum_{i=1}^C w^{(i)}_tR(s^{(i)}_t, a_t) - \sum_{i=1}^C w'^{(i)}_tR(s'^{(i)}_t, a_t) \notag\\
&\quad + \gamma\textstyle\int p\int\Bigl(\sum_{i=1}^C w^{(i)}_{t+1}\,\Vrob{*}{\PBbar{}}(\bbar_{t+1}) \notag\\
&\qquad - \textstyle\sum_{i=1}^C w''^{(i)}_{t+1}\,\Vrob{*}{\PBbar{}}(\bbar''_{t+1})\Bigr)\,dz\,ds^{(1:C)}_{t+1}ds'^{(1:C)}_{t+1}. \label{eq:weighted_difference}
\end{align}

Inside the integral in \eqref{eq:weighted_difference}, that is, for every value of its integration variables, the particle beliefs $\bbar_{t+1}$ and $\bbar''_{t+1}$ have the same particle state $s^{(i)}_{t+1}$ at every $i\in\mathcal{I}_t$, with the weights $w^{(i)}_t\PZ{t+1}(z\mid s^{(i)}_{t+1})$ and $w'^{(i)}_t\PZ{t+1}(z\mid s^{(i)}_{t+1})$ there. So the indices $\mathcal{I}_{t+1} = \{i : s''^{(i)}_{t+1} = s^{(i)}_{t+1}\}$ at which they have the same particle state include $\mathcal{I}_t$. Hence, inside this integral, by \eqref{eq:weighted_M} at time $t+1$; the definition of $D_{t+1}$; $\mathcal{I}_t\subseteq\mathcal{I}_{t+1}$ and $\min\{w, w'\}\ge0$; and the weights above, with $\PZ{t+1}(z\mid s^{(i)}_{t+1})\ge0$ taken out of the minimum,
\begin{align*}
&\textstyle\sum_{i=1}^C w^{(i)}_{t+1}\,\Vrob{*}{\PBbar{}}(\bbar_{t+1}) - \sum_{i=1}^C w''^{(i)}_{t+1}\,\Vrob{*}{\PBbar{}}(\bbar''_{t+1})\\
&\le V_{\max}D_{t+1} + M\textstyle\sum_{i=1}^C\bigl(w^{(i)}_{t+1} + w''^{(i)}_{t+1}\bigr)\\
&= V_{\max}\Bigl(\textstyle\sum_{i=1}^C w^{(i)}_{t+1} - \sum_{i\in\mathcal{I}_{t+1}}\min\bigl\{w^{(i)}_{t+1}, w''^{(i)}_{t+1}\bigr\}\Bigr)\\
&\quad + M\textstyle\sum_{i=1}^C\bigl(w^{(i)}_{t+1} + w''^{(i)}_{t+1}\bigr)\\
&\le V_{\max}\Bigl(\textstyle\sum_{i=1}^C w^{(i)}_{t+1} - \sum_{i\in\mathcal{I}_t}\min\bigl\{w^{(i)}_{t+1}, w''^{(i)}_{t+1}\bigr\}\Bigr)\\
&\quad + M\textstyle\sum_{i=1}^C\bigl(w^{(i)}_{t+1} + w''^{(i)}_{t+1}\bigr)\\
&= V_{\max}\Bigl(\textstyle\sum_{i=1}^C w^{(i)}_t\PZ{t+1}(z\mid s^{(i)}_{t+1})\\
&\quad - \textstyle\sum_{i\in\mathcal{I}_t}\min\bigl\{w^{(i)}_t, w'^{(i)}_t\bigr\}\PZ{t+1}(z\mid s^{(i)}_{t+1})\Bigr)\\
&\quad + M\textstyle\sum_{i=1}^C\bigl(w^{(i)}_t\PZ{t+1}(z\mid s^{(i)}_{t+1})\\
&\qquad + w'^{(i)}_t\PZ{t+1}(z\mid s''^{(i)}_{t+1})\bigr),
\end{align*}
whose integral over $z$ is $V_{\max}D_t + M\sum_{i=1}^C(w^{(i)}_t + w'^{(i)}_t)$, as $\int\PZ{t+1}(z\mid s)\,dz = 1$. Substituting this and the reward bound above into \eqref{eq:weighted_difference}, as $p$ integrates to one,
\begin{align*}
&\textstyle\sum_{i=1}^C w^{(i)}_t\,\Qrob{*}{\PBbar{}}(\bbar_t, a_t) - \sum_{i=1}^C w'^{(i)}_t\,\Qrob{*}{\PBbar{}}(\bbar'_t, a_t)\\
&\le R_{\max}D_t + \gamma\Bigl(V_{\max}D_t + M\textstyle\sum_{i=1}^C\bigl(w^{(i)}_t + w'^{(i)}_t\bigr)\Bigr)\\
&= V_{\max}D_t + \gamma M\textstyle\sum_{i=1}^C\bigl(w^{(i)}_t + w'^{(i)}_t\bigr),
\end{align*}
as $R_{\max} + \gamma V_{\max} = V_{\max}$. As this holds for every $a_t$,
\begin{align*}
&\textstyle\sum_{i=1}^C w^{(i)}_t\,\Vrob{*}{\PBbar{}}(\bbar_t) - \sum_{i=1}^C w'^{(i)}_t\,\Vrob{*}{\PBbar{}}(\bbar'_t)\\
&= \sup_{a_t}\textstyle\sum_{i=1}^C w^{(i)}_t\,\Qrob{*}{\PBbar{}}(\bbar_t, a_t)\\
&\quad - \sup_{a_t}\textstyle\sum_{i=1}^C w'^{(i)}_t\,\Qrob{*}{\PBbar{}}(\bbar'_t, a_t)\\
&\le \sup_{a_t}\Bigl(\textstyle\sum_{i=1}^C w^{(i)}_t\,\Qrob{*}{\PBbar{}}(\bbar_t, a_t)\\
&\quad - \textstyle\sum_{i=1}^C w'^{(i)}_t\,\Qrob{*}{\PBbar{}}(\bbar'_t, a_t)\Bigr)\\
&\le V_{\max}D_t + \gamma M\textstyle\sum_{i=1}^C\bigl(w^{(i)}_t + w'^{(i)}_t\bigr).
\end{align*}
Dividing by $\sum_{i=1}^C(w^{(i)}_t + w'^{(i)}_t)$ and taking the supremum over $t$, $\bbar_t$ and $\bbar'_t$ gives $M\le\gamma M$, and, as $\gamma<1$ and $M\le V_{\max}$, $M\le0$. This is \eqref{eq:weighted_values}, and with $M\le0$ the bound on $\sum_{i=1}^C w^{(i)}_t\Qrob{*}{\PBbar{}}(\bbar_t, a_t) - \sum_{i=1}^C w'^{(i)}_t\Qrob{*}{\PBbar{}}(\bbar'_t, a_t)$ above gives it for $\Qrob{*}{\PBbar{}}(\cdot, a_t)$.

\emph{Step 2: the bound.} For the particle beliefs $\bbar_{t_0}$ and $\bbar'_{t_0}$ of the lemma, \eqref{eq:weighted_values} at time $t_0$ and \eqref{eq:tvbar_shared} give
\begin{align*}
&\Vrob{*}{\PBbar{}}(\bbar_{t_0}) - \Vrob{*}{\PBbar{}}(\bbar'_{t_0})\\
&\quad\le V_{\max}\TVbar{\bbar_{t_0}}{\bbar'_{t_0}}.
\end{align*}
Exchanging the roles of $\bbar_{t_0}$ and $\bbar'_{t_0}$ in this argument, which leaves $\mathcal{I}_{t_0}$ and \eqref{eq:tvbar_shared} unchanged, gives the reverse inequality
\begin{align*}
&\Vrob{*}{\PBbar{}}(\bbar'_{t_0}) - \Vrob{*}{\PBbar{}}(\bbar_{t_0})\\
&\quad\le V_{\max}\TVbar{\bbar_{t_0}}{\bbar'_{t_0}},
\end{align*}
and the two inequalities together are the lemma for $\Vrob{*}{\PBbar{}}$. In the same way, \eqref{eq:weighted_values} for $\Qrob{*}{\PBbar{}}(\cdot, a_{t_0})$ gives both inequalities, and so the lemma, for $\Qrob{*}{\PBbar{}}(\cdot, a_{t_0})$.
\end{proof}

\subsection{Robust values over a ball}
\begin{lemma}[Robust Values over a Ball]\label{lemma:ball_value}
Consider a Robust MDP (Section~\ref{sec:preliminaries}) with states $x_t$, a metric $c$ on its states, and the rectangular uncertainty sets
\begin{equation*}
\mathcal{P}_t = \bigl\{P : \mathcal{W}_1^{c}\bigl(P\,\|\,P^o_t(\cdot\mid x_t, a_t)\bigr) \le \rho\bigr\}
\end{equation*}
for every time $t$, state $x_t$ and action $a_t$, with optimal robust values $\Qrob{*}{\mathcal{P}}$ and $\Vrob{*}{\mathcal{P}}$. If $\Vrob{*}{P^o}$ is $L$-Lipschitz in $c$, then
\begin{equation*}
\Qrob{*}{P^o}(x_t, a_t) - \frac{\gamma\rho L}{1-\gamma} \le \Qrob{*}{\mathcal{P}}(x_t, a_t) \le \Qrob{*}{P^o}(x_t, a_t).
\end{equation*}
\end{lemma}
The Robust ball belief MDP (Definition~\ref{def:ball_belief}) with $c = \mathcal{TV}$ and the Robust ball particle belief MDP (Section~\ref{sec:transitioning_to_pb_mdp}) with $c = \overline{\mathcal{TV}}$ satisfy this with $L = V_{\max}$, by Lemma~\ref{lemma:lipshitz_robust_value} and by Lemma~\ref{lemma:mimic}.
\begin{proof}
As the sets $\mathcal{P}_t$ are rectangular, $\Vrob{*}{\mathcal{P}}$ satisfies the robust Bellman equation \citep{Iyengar05or}
\begin{align*}
&\Qrob{*}{\mathcal{P}}(x_t, a_t) = R(x_t, a_t)\\
&\quad + \gamma\inf_{P\in\mathcal{P}_t}\E{x_{t+1}\sim P}\bigl[\Vrob{*}{\mathcal{P}}(x_{t+1})\bigr],
\end{align*}
with $\Vrob{*}{\mathcal{P}}(x) = \sup_{a}\Qrob{*}{\mathcal{P}}(x, a)$, and $\Vrob{*}{P^o}$ satisfies the same equation with $P^o_t(\cdot\mid x_t, a_t)$ in place of the infimum.

\emph{Upper bound.} $P^o_t$ lies in the ball, so, for every policy $\pi$, $\Qrob{\pi}{\mathcal{P}} = \inf_P\Qrob{\pi}{P} \le \Qrob{\pi}{P^o}$, where the infimum is over the models in the balls; taking the supremum over $\pi$ gives the upper bound.

\emph{Lower bound.} Subtracting the two Bellman equations, the rewards cancel:
\begin{align*}
&\Qrob{*}{P^o}(x_t, a_t) - \Qrob{*}{\mathcal{P}}(x_t, a_t)\\
&\quad= \gamma\Bigl(\E{P^o_t}\bigl[\Vrob{*}{P^o}(x_{t+1})\bigr] - \inf_{P}\E{P}\bigl[\Vrob{*}{\mathcal{P}}(x_{t+1})\bigr]\Bigr),
\end{align*}
where $P^o_t = P^o_t(\cdot\mid x_t, a_t)$ and the infimum is over the ball around it. Let $M \triangleq \sup(\Qrob{*}{P^o} - \Qrob{*}{\mathcal{P}})$, over all $t$, $x_t$ and $a_t$, which is at most $V_{\max}$. As $V = \max_a Q$ for both values, $\Vrob{*}{P^o} - \Vrob{*}{\mathcal{P}} \le M$ everywhere. For every $P$ in the ball, we split as in terms $(A)$ and $(B)$ as in the proof of Theorem~\ref{theorem:approximation_bound}:
\begin{align*}
&\E{P^o_t}\bigl[\Vrob{*}{P^o}\bigr] - \E{P}\bigl[\Vrob{*}{\mathcal{P}}\bigr]\\
&\quad= \Bigl(\E{P^o_t}\bigl[\Vrob{*}{P^o}\bigr] - \E{P}\bigl[\Vrob{*}{P^o}\bigr]\Bigr) + \E{P}\bigl[\Vrob{*}{P^o} - \Vrob{*}{\mathcal{P}}\bigr]\\
&\quad\le \rho L + M,
\end{align*}
where the first term uses the definition of $\mathcal{W}_1^{c}$, the $L$-Lipschitz property of $\Vrob{*}{P^o}$ and $\mathcal{W}_1^{c}(P\|P^o_t) \le \rho$. Taking the supremum over the ball and then over $t$, $x_t$ and $a_t$ gives $M \le \gamma(\rho L + M)$, so $M \le \gamma\rho L/(1-\gamma)$.
\end{proof}

\subsection{Proof of Theorem \ref{theorem:transitioning_to_particle}}
\begin{restatedtheorem}[Robust Particle Belief Approximation Bound]
If the nominal PBMDP is $(\epsilon_{PB}, \delta_{PB})$-PAC (Definition~\ref{def:pac_particle_approximation}), then for any pair $(b, a)$ in its set and $\bbar$ drawn from $b$ by that sampling method, with probability at least $1-\delta_{PB}$,
\begin{align}
    &\left|\Qrob{*}{\PsetBtilde{}}(b, a) - \Qrob{*}{\PsetBbartilde{}}(\bbar, a)\right| \notag\\
    &\quad\le \epsilon_{PB} + \frac{\gamma V_{\max}\rho_{\B}}{1-\gamma}.
\end{align}
\end{restatedtheorem}

\begin{proof}
The value $\Vrob{*}{\PB{}^o}$ of the nominal belief MDP is $V_{\max}$-Lipschitz in $\mathcal{TV}$, by Lemma~\ref{lemma:lipshitz_robust_value}, and the value $\Vrob{*}{\PBbar{}^o}$ of the nominal particle belief MDP is $V_{\max}$-Lipschitz in $\overline{\mathcal{TV}}$, by Lemma~\ref{lemma:mimic}. These are the centres of the balls $\PsetBtilde{}$ and $\PsetBbartilde{}$, so Lemma~\ref{lemma:ball_value} gives
\begin{align*}
\Qrob{*}{\PB{}^o}(b_t, a_t) - \frac{\gamma V_{\max}\rho_{\B}}{1-\gamma} &\le \Qrob{*}{\PsetBtilde{}}(b_t, a_t) \le \Qrob{*}{\PB{}^o}(b_t, a_t),\\
\Qrob{*}{\PBbar{}^o}(\bbar_t, a_t) - \frac{\gamma V_{\max}\rho_{\B}}{1-\gamma} &\le \Qrob{*}{\PsetBbartilde{}}(\bbar_t, a_t) \le \Qrob{*}{\PBbar{}^o}(\bbar_t, a_t).
\end{align*}
We split the gap into three terms,
\begin{align*}
&\Qrob{*}{\PsetBtilde{}}(b_t, a_t) - \Qrob{*}{\PsetBbartilde{}}(\bbar_t, a_t)\\
&\quad= \bigl(\Qrob{*}{\PsetBtilde{}}(b_t, a_t) - \Qrob{*}{\PB{}^o}(b_t, a_t)\bigr)\\
&\qquad + \bigl(\Qrob{*}{\PB{}^o}(b_t, a_t) - \Qrob{*}{\PBbar{}^o}(\bbar_t, a_t)\bigr)\\
&\qquad + \bigl(\Qrob{*}{\PBbar{}^o}(\bbar_t, a_t) - \Qrob{*}{\PsetBbartilde{}}(\bbar_t, a_t)\bigr).
\end{align*}
By the two displays above, the first term lies in $[-\gamma V_{\max}\rho_{\B}/(1-\gamma), 0]$ and the third in $[0, \gamma V_{\max}\rho_{\B}/(1-\gamma)]$. By Definition~\ref{def:pac_particle_approximation}, the second lies in $[-\epsilon_{PB}, \epsilon_{PB}]$ with probability at least $1-\delta_{PB}$. Hence the gap is at most $\epsilon_{PB} + \gamma V_{\max}\rho_{\B}/(1-\gamma)$ in absolute value.
\end{proof}

\section{Proof of Theorem \ref{theorem:wpb_wrss_pac_planner}}\label{Proof:Thm5}
We follow the proof strategy of \citet{Shazman26aaai}. Throughout, $\rho = \rho_{\B} > 0$, $\Vrob{*}{\PsetBbartilde{}}$ and $\Qrob{*}{\PsetBbartilde{}}$ are the optimal robust values over the particle balls, and $\Vrobhat{d}{\PsetBbartilde{}}$ and $\Qrobhat{d}{\PsetBbartilde{}}$ are the W-RSS estimates of Definition~\ref{def:wrss_approximator}. Fix a node of the W-RSS tree at depth $d \ge 1$, with particle belief $\bbar_t$ at time $t$ and action $a_t$, and let $\bbar'_1, \dots, \bbar'_K$ be its children, sampled i.i.d.\ from $\PBbar{t}^o(\cdot\mid\bbar_t, a_t)$. We define three functions of $\eta \ge 0$:
\begin{align*}
&F_{\bbar_t,a_t}(\eta) \triangleq \eta\rho\\
&\quad - \E{\bbar'\sim\PBbar{t}^o(\cdot\mid\bbar_t,a_t)}\Bigl[\inf_{\bbar''}\bigl(\Vrob{*}{\PsetBbartilde{}}(\bbar'') + \eta\,\TVbar{\bbar''}{\bbar'}\bigr)\Bigr],\\
&F^K_{\bbar_t,a_t}(\eta) \triangleq \eta\rho\\
&\quad - \frac1K\sum_{i=1}^K\inf_{\bbar''}\bigl(\Vrob{*}{\PsetBbartilde{}}(\bbar'') + \eta\,\TVbar{\bbar''}{\bbar'_i}\bigr),\\
&\hat F^d_{\bbar_t,a_t}(\eta) \triangleq \eta\rho\\
&\quad - \frac1K\sum_{i=1}^K\min_{j\le K}\bigl(\Vrobhat{d-1}{\PsetBbartilde{}}(\bbar'_j) + \eta\,\TVbar{\bbar'_j}{\bbar'_i}\bigr).
\end{align*}
The first uses the exact expectation, the second the sample average over the $K$ children, and the third is the objective of W-RSS in \eqref{eq:wpb_rss_tv}, with the estimates $\Vrobhat{d-1}{\PsetBbartilde{}}$ and the infimum restricted to the children. Correspondingly,
\begin{align*}
\Qrob{*}{\PsetBbartilde{}}(\bbar_t, a_t) &= R(\bbar_t, a_t) - \gamma\min_{\eta\in[0, V_{\max}/\rho]}F_{\bbar_t,a_t}(\eta),\\
\Qrob{K}{\PsetBbartilde{}}(\bbar_t, a_t) &\triangleq R(\bbar_t, a_t) - \gamma\min_{\eta\in[0, V_{\max}/\rho]}F^K_{\bbar_t,a_t}(\eta),\\
\Qrobhat{d}{\PsetBbartilde{}}(\bbar_t, a_t) &= R(\bbar_t, a_t) - \gamma\min_{\eta\in[0, V_{\max}/\rho]}\hat F^d_{\bbar_t,a_t}(\eta).
\end{align*}
The first line comes from Lemma~\ref{lemma:dual_Q_value}, the second defines the sample average approximation (SAA), and the third is Definition~\ref{def:wrss_approximator}. Each $Q$-value lies in $[0, V_{\max}]$.

\subsection{Proof of Lemma \ref{lemma:dual_Q_value}}

\begin{restatedlemmaref}{lemma:dual_Q_value}[Dual Formulation for Wasserstein Uncertainty]
By the duality of \citet{Blanchet17arxiv}, for every particle belief $\bbar$ and action $a$,
\begin{align*}
&\Qrob{*}{\PsetBbartilde{}}(\bbar, a) = R(\bbar, a) + \gamma \sup_{\eta\in[0, V_{\max}/\rho_{\B}]} \Bigl[-\eta\rho_{\B}\\
&\;+ \E{\bbar' \sim \PBbar{}^o(\cdot\mid \bbar, a)}\inf_{\bbar''}\bigl(\Vrob{*}{\PsetBbartilde{}}(\bbar'') + \eta\TVbar{\bbar''}{\bbar'}\bigr)\Bigr].
\end{align*}
\end{restatedlemmaref}

\begin{proof}
\emph{Duality.} For a lower semi-continuous metric $c$, a radius $\rho > 0$ and a bounded upper semi-continuous $l$, Theorem~1 of \citet{Blanchet17arxiv} gives
\begin{align*}
&\sup_{\mathcal{W}_1^{c}(P\|P^o)\le\rho}\E{x\sim P}\bigl[l(x)\bigr]\\
&\quad= \inf_{\eta\ge0}\Bigl(\eta\rho + \E{x'\sim P^o}\Bigl[\sup_{\tilde x}\bigl(l(\tilde x) - \eta\,c(x', \tilde x)\bigr)\Bigr]\Bigr).
\end{align*}
So for the infimum, applying this to $-l$ for a bounded lower semi-continuous $l$,
\begin{align}
&\inf_{\mathcal{W}_1^{c}(P\|P^o)\le\rho}\E{x\sim P}\bigl[l(x)\bigr] = -\sup_{\mathcal{W}_1^{c}(P\|P^o)\le\rho}\E{x\sim P}\bigl[-l(x)\bigr] \notag\\
&\quad= -\inf_{\eta\ge0}\Bigl(\eta\rho + \E{x'\sim P^o}\Bigl[\sup_{\tilde x}\bigl(-l(\tilde x) - \eta\,c(x', \tilde x)\bigr)\Bigr]\Bigr) \notag\\
&\quad= \sup_{\eta\ge0}\Bigl(-\eta\rho + \E{x'\sim P^o}\Bigl[\inf_{\tilde x}\bigl(l(\tilde x) + \eta\,c(x', \tilde x)\bigr)\Bigr]\Bigr). \label{eq:dual_inf}
\end{align}

\emph{The interval.} Let the metric $c$ have diameter one, $c(\cdot, \cdot) \le 1$, let $l \ge 0$ have maximum $l_{\max}$, and
\begin{equation*}
G(\eta) \triangleq -\eta\rho + \E{x'\sim P^o}\Bigl[\inf_{\tilde x}\bigl(l(\tilde x) + \eta\,c(x', \tilde x)\bigr)\Bigr].
\end{equation*}
Then
\begin{align*}
G(0) &= \inf_{\tilde x} l(\tilde x) \ge 0,\\
G(\eta) &\le -\eta\rho + \E{x'\sim P^o}\bigl[l(x')\bigr] \le -\eta\rho + l_{\max},
\end{align*}
which is negative for $\eta > l_{\max}/\rho$. $G$ is concave and continuous, as an infimum of affine functions of $\eta$ with slopes $c \in [0, 1]$, so the supremum in \eqref{eq:dual_inf} is attained in $[0, l_{\max}/\rho]$.

\emph{Substitution.} As the particle balls are rectangular, the robust Bellman equation \citep{Iyengar05or} gives
\begin{align*}
&\Qrob{*}{\PsetBbartilde{}}(\bbar, a) = R(\bbar, a)\\
&\quad + \gamma\inf_{P\in\PsetBbartilde{}(\bbar, a)}\E{\bbar'\sim P}\bigl[\Vrob{*}{\PsetBbartilde{}}(\bbar')\bigr],
\end{align*}
where $\PsetBbartilde{}(\bbar, a)$ is the ball $\mathcal{W}_1^{\overline{\mathcal{TV}}}(P\|\PBbar{}^o(\cdot\mid\bbar, a)) \le \rho_{\B}$ (Section~\ref{sec:transitioning_to_pb_mdp}). With $c = \overline{\mathcal{TV}}$, whose diameter is one, $P^o = \PBbar{}^o(\cdot\mid\bbar, a)$, $\rho = \rho_{\B}$ and $l = \Vrob{*}{\PsetBbartilde{}}$, so that $l_{\max} \le V_{\max}$, the two steps above give the lemma.
\end{proof}

\subsection{Proof of Lemma \ref{lemma:convexity_lipschitz}}
\begin{lemma}
\label{lemma:convexity_lipschitz}
For any particle belief $\bbar_t$ and action $a_t$, the functions $F_{\bbar_t,a_t}$ and $F^K_{\bbar_t,a_t}$ are convex and $(1 + \rho)$-Lipschitz in $\eta$.
\end{lemma}
\begin{proof}
For each $\bbar'$, $\eta \mapsto \inf_{\bbar''}\bigl(\Vrob{*}{\PsetBbartilde{}}(\bbar'') + \eta\,\TVbar{\bbar''}{\bbar'}\bigr)$ is an infimum of affine functions of $\eta$ with slopes in $[0, 1]$, so it is concave and $1$-Lipschitz; so are its expectation and its sample average. Adding $\eta\rho$ to their negatives gives convex, $(1+\rho)$-Lipschitz functions.
\end{proof}

\subsection{Proof of Lemma \ref{lem:theoretical_bound_saa}}
\begin{lemma}
\label{lem:theoretical_bound_saa}
For any $\lambda > 0$,
\begin{align*}
&\mathbb{P}\Bigl(\bigl|\Qrob{K}{\PsetBbartilde{}}(\bbar_t, a_t) - \Qrob{*}{\PsetBbartilde{}}(\bbar_t, a_t)\bigr| \ge \lambda\Bigr)\\
&\quad\le \Bigl(\frac{4\gamma(1+\rho)V_{\max}}{\lambda\rho} + 2\Bigr)\exp\Bigl(-\frac{K\lambda^2}{8\gamma^2V_{\max}^2}\Bigr).
\end{align*}
\end{lemma}
\begin{proof}

We drop the subscripts $\bbar_t, a_t$ and write $Q^*$ and $Q^K$ for the two robust Q-values. Let $\eta^*$ and $\eta^K$ be minimisers of $F$ and $F^K$ in $[0, V_{\max}/\rho]$, so that $Q^* = R(\bbar_t, a_t) - \gamma F(\eta^*)$ and $Q^K = R(\bbar_t, a_t) - \gamma F^K(\eta^K)$.

\emph{Upper tail.} As $F^K(\eta^K) \le F^K(\eta^*)$,
\begin{align*}
\mathbb{P}\bigl(Q^* - Q^K \ge \lambda\bigr) &= \mathbb{P}\bigl(\gamma(F^K(\eta^K) - F(\eta^*)) \ge \lambda\bigr)\\
&\le \mathbb{P}\bigl(F^K(\eta^*) - F(\eta^*) \ge \lambda/\gamma\bigr).
\end{align*}
$F^K(\eta^*) - F(\eta^*)$ is the expectation minus the average of $K$ i.i.d.\ inner infima at $\eta^*$, which lie in $[0, V_{\max}]$, an interval of length at most $2V_{\max}$. By Hoeffding's inequality with the threshold $\lambda/\gamma$,
\begin{equation*}
\mathbb{P}\bigl(Q^* - Q^K \ge \lambda\bigr) \le \exp\Bigl(-\frac{K\lambda^2}{2\gamma^2V_{\max}^2}\Bigr).
\end{equation*}

\emph{Lower tail.} $Q^K - Q^* \ge \lambda$ means $F(\eta^*) - F^K(\eta^K) \ge \lambda/\gamma$. We use a grid $\{\eta_n\}_{n=1}^N$ over $[0, V_{\max}/\rho]$ with spacing $\frac{V_{\max}}{\rho N}$. As $\eta^*$ minimises $F$, $F(\eta^*) \le F(\eta^K)$, and for any grid point $\eta_n$, by the triangle inequality,
\begin{align*}
F(\eta^*) - F^K(\eta^K) &\le F(\eta^K) - F^K(\eta^K)\\
&\le \bigl|F(\eta^K) - F(\eta_n)\bigr|\\
&\quad + \bigl(F(\eta_n) - F^K(\eta_n)\bigr)\\
&\quad + \bigl|F^K(\eta_n) - F^K(\eta^K)\bigr|.
\end{align*}
Let $\mathcal{E} \triangleq \bigl\{\max_{n\le N}\bigl(F(\eta_n) - F^K(\eta_n)\bigr) < \frac{\lambda}{2\gamma}\bigr\}$. Hoeffding's inequality and a union bound over the $N$ grid points give
\begin{align*}
\mathbb{P}(\mathcal{E}) &\ge 1 - N\exp\Bigl(-\frac{2K(\frac{\lambda}{2\gamma})^2}{(2V_{\max})^2}\Bigr)\\
&= 1 - N\exp\Bigl(-\frac{K\lambda^2}{8\gamma^2V_{\max}^2}\Bigr).
\end{align*}
Choose $N = \bigl\lceil\frac{4\gamma(1+\rho)V_{\max}}{\lambda\rho}\bigr\rceil$, and let $\eta_n$ be the grid point closest to $\eta^K$, so that $|\eta_n - \eta^K| \le \frac{V_{\max}}{\rho N}$. By Lemma~\ref{lemma:convexity_lipschitz}, both $F$ and $F^K$ are $(1+\rho)$-Lipschitz, so
\begin{align*}
&\bigl|F(\eta^K) - F(\eta_n)\bigr| + \bigl|F^K(\eta_n) - F^K(\eta^K)\bigr|\\
&\quad\le \frac{2(1+\rho)V_{\max}}{\rho N} \le \frac{\lambda}{2\gamma}.
\end{align*}
On $\mathcal{E}$, therefore, $F(\eta^*) - F^K(\eta^K) < \lambda/\gamma$, and
\begin{equation*}
\mathbb{P}\bigl(Q^K - Q^* < \lambda\bigr) \ge 1 - N\exp\Bigl(-\frac{K\lambda^2}{8\gamma^2V_{\max}^2}\Bigr).
\end{equation*}

Combining the two tails proves the lemma, since $e^{-x/2} \le e^{-x/8}$ for $x \ge 0$, and by the choice of $N$.
\end{proof}

\subsection{Proof of Lemma \ref{lem:empirical_inf_bound_depth}}

\begin{lemma}
\label{lem:empirical_inf_bound_depth}
For the node above, deterministically,
\begin{align*}
&\text{(i)}\ \ \Qrob{K}{\PsetBbartilde{}}(\bbar_t, a_t) - \Qrobhat{d}{\PsetBbartilde{}}(\bbar_t, a_t)\\
&\qquad\le \gamma\max_{j\le K}\bigl(\Vrob{*}{\PsetBbartilde{}}(\bbar'_j) - \Vrobhat{d-1}{\PsetBbartilde{}}(\bbar'_j)\bigr)^+,\\
&\text{(ii)}\ \ \Qrobhat{d}{\PsetBbartilde{}}(\bbar_t, a_t) \le R(\bbar_t, a_t) + \frac{\gamma}{K}\sum_{i=1}^K\Vrobhat{d-1}{\PsetBbartilde{}}(\bbar'_i).
\end{align*}
\end{lemma}
\begin{proof}
(i) Let $\eta^K \in [0, V_{\max}/\rho]$ minimise $F^K_{\bbar_t,a_t}$. Then
\begin{align*}
&\Qrob{K}{\PsetBbartilde{}}(\bbar_t, a_t) - \Qrobhat{d}{\PsetBbartilde{}}(\bbar_t, a_t)\\
&= \gamma\Bigl(\min_{\eta\in[0, V_{\max}/\rho]}\hat F^d_{\bbar_t,a_t}(\eta) - \min_{\eta\in[0, V_{\max}/\rho]}F^K_{\bbar_t,a_t}(\eta)\Bigr)\\
&\le \gamma\bigl(\hat F^d_{\bbar_t,a_t}(\eta^K) - F^K_{\bbar_t,a_t}(\eta^K)\bigr)\\
&= \frac{\gamma}{K}\sum_{i=1}^K\Bigl[\inf_{\bbar''}\bigl(\Vrob{*}{\PsetBbartilde{}}(\bbar'') + \eta^K\,\TVbar{\bbar''}{\bbar'_i}\bigr)\\
&\qquad\qquad - \min_{j\le K}\bigl(\Vrobhat{d-1}{\PsetBbartilde{}}(\bbar'_j) + \eta^K\,\TVbar{\bbar'_j}{\bbar'_i}\bigr)\Bigr]\\
&\overset{(a)}{\le} \frac{\gamma}{K}\sum_{i=1}^K\Bigl[\min_{j\le K}\bigl(\Vrob{*}{\PsetBbartilde{}}(\bbar'_j) + \eta^K\,\TVbar{\bbar'_j}{\bbar'_i}\bigr)\\
&\qquad\qquad - \min_{j\le K}\bigl(\Vrobhat{d-1}{\PsetBbartilde{}}(\bbar'_j) + \eta^K\,\TVbar{\bbar'_j}{\bbar'_i}\bigr)\Bigr]\\
&\overset{(b)}{\le} \gamma\max_{j\le K}\bigl(\Vrob{*}{\PsetBbartilde{}}(\bbar'_j) - \Vrobhat{d-1}{\PsetBbartilde{}}(\bbar'_j)\bigr)^+,
\end{align*}
by (a) the children are particle beliefs, so restricting the infimum to them can only raise it; and (b) $\min_j x_j - \min_j y_j \le \max_j(x_j - y_j)$, which no longer depends on $i$.

(ii) As $\TVbar{\bbar'_i}{\bbar'_i} = 0$, choosing $j = i$ in the minimum gives $\hat F^d_{\bbar_t,a_t}(\eta) \ge \eta\rho - \frac1K\sum_{i}\Vrobhat{d-1}{\PsetBbartilde{}}(\bbar'_i) \ge -\frac1K\sum_{i}\Vrobhat{d-1}{\PsetBbartilde{}}(\bbar'_i)$ for every $\eta \ge 0$, which is (ii).
\end{proof}

\subsection{Proof of Theorem \ref{theorem:wpb_wrss_pac_planner}}

\begin{restatedtheoremref}{theorem:wpb_wrss_pac_planner}[W-RSS is a PAC Robust Online Planner]
Given sampling amount $K$, radius $\rho=\rho_{\B}>0$, depth $H$ and desired error $\lambda$, with probability at least $1-\delta_{\Alg}$, where
\begin{align*}
\delta_{\Alg} &= (\lvert \mathcal{A} \rvert K)^H \Bigl(\frac{4\gamma(1+\rho)V_{\max}}{\lambda\rho} + 3\Bigr)\cdot e^{-\frac{K\lambda^2}{8\gamma^2 V_{\max}^2}},
\end{align*}
we have the following bounds:
\begin{align*}
&\Qrobhat{\text{\normalfont\scshape W-RSS}}{\PsetBbartilde{}}(\bbar, a) - \Qrob{*}{\PsetBbartilde{}}(\bbar, a) \le \frac{1-\gamma^H}{1-\gamma}\lambda + \frac{\gamma V_{\max}\rho}{1-\gamma},\\
&\Qrob{*}{\PsetBbartilde{}}(\bbar, a) - \Qrobhat{\text{\normalfont\scshape W-RSS}}{\PsetBbartilde{}}(\bbar, a) \le \frac{1-\gamma^H}{1-\gamma}\lambda + \gamma^H V_{\max}.
\end{align*}
Hence W-RSS is an $(\epsilon_{\Alg}, \delta_{\Alg})$-PAC robust planner (Definition~\ref{def:pac_robust_planner}) with $\epsilon_{\Alg} = \frac{1-\gamma^H}{1-\gamma}\lambda + \max\{\gamma^H V_{\max}, \frac{\gamma V_{\max}\rho}{1-\gamma}\}$.
\end{restatedtheoremref}

\begin{proof}
The proof closely follows the proofs of sparse sampling \citep{Kearns02jml} and of \citet{Shazman26aaai}. The W-RSS estimate is $\Qrobhat{H}{\PsetBbartilde{}}$ at the root, of depth $H$.

\emph{The event.} Let $\mathcal{E}$ be the event that at every node--action pair $(\bbar_t, a_t)$ of the tree, with children $\bbar'_1, \dots, \bbar'_K$,
\begin{align}
&\bigl\lvert\Qrob{K}{\PsetBbartilde{}}(\bbar_t, a_t) - \Qrob{*}{\PsetBbartilde{}}(\bbar_t, a_t)\bigr\rvert < \lambda, \label{eq:event_saa}\\
&\frac1K\sum_{i=1}^K\Vrob{*}{\PBbar{}^o}(\bbar'_i) - \E{\bbar'\sim\PBbar{t}^o(\cdot\mid\bbar_t,a_t)}\bigl[\Vrob{*}{\PBbar{}^o}(\bbar')\bigr] \le \frac{\lambda}{\gamma}, \label{eq:centre_hoeffding}
\end{align}
where $\Vrob{*}{\PBbar{}^o} \in [0, V_{\max}]$ is the optimal value of the nominal particle belief MDP. Then
\begin{align*}
P(\mathcal{E}^c) &\le (\lvert\mathcal{A}\rvert K)^H\Bigl[\Bigl(\frac{4\gamma(1+\rho)V_{\max}}{\lambda\rho} + 2\Bigr)e^{-\frac{K\lambda^2}{8\gamma^2V_{\max}^2}}\\
&\qquad + e^{-\frac{2K\lambda^2}{\gamma^2V_{\max}^2}}\Bigr] \le \delta_{\Alg},
\end{align*}
by a union bound over the at most $(\lvert\mathcal{A}\rvert K)^H$ node--action pairs, with Lemma~\ref{lem:theoretical_bound_saa} for \eqref{eq:event_saa} and Hoeffding's inequality for the i.i.d.\ children in \eqref{eq:centre_hoeffding}. We work on $\mathcal{E}$ from now on.

\emph{Lower bound.} Let $\varepsilon^-_0 \triangleq V_{\max}$ and $\varepsilon^-_d \triangleq \lambda + \gamma\varepsilon^-_{d-1}$. We show $\Vrob{*}{\PsetBbartilde{}}(\bbar_t) - \Vrobhat{d}{\PsetBbartilde{}}(\bbar_t) \le \varepsilon^-_d$ at every node $\bbar_t$ of depth $d$, by induction. For $d = 0$, $\Vrob{*}{\PsetBbartilde{}}(\bbar_t) - \Vrobhat{0}{\PsetBbartilde{}}(\bbar_t) = \Vrob{*}{\PsetBbartilde{}}(\bbar_t) \le V_{\max}$. For $d \ge 1$,
\begin{align*}
&\Qrob{*}{\PsetBbartilde{}}(\bbar_t, a_t) - \Qrobhat{d}{\PsetBbartilde{}}(\bbar_t, a_t)\\
&= \Qrob{*}{\PsetBbartilde{}}(\bbar_t, a_t) - \Qrob{K}{\PsetBbartilde{}}(\bbar_t, a_t)\\
&\quad + \Qrob{K}{\PsetBbartilde{}}(\bbar_t, a_t) - \Qrobhat{d}{\PsetBbartilde{}}(\bbar_t, a_t)\\
&\overset{(i)}{\le} \lambda + \gamma\max_{j\le K}\bigl(\Vrob{*}{\PsetBbartilde{}}(\bbar'_j) - \Vrobhat{d-1}{\PsetBbartilde{}}(\bbar'_j)\bigr)^+\\
&\le \lambda + \gamma\varepsilon^-_{d-1} = \varepsilon^-_d,
\end{align*}
by (i) \eqref{eq:event_saa} and Lemma~\ref{lem:empirical_inf_bound_depth}(i). As $\Vrob{*}{\PsetBbartilde{}}(\bbar_t) - \Vrobhat{d}{\PsetBbartilde{}}(\bbar_t) \le \max_{a_t}\bigl(\Qrob{*}{\PsetBbartilde{}}(\bbar_t, a_t) - \Qrobhat{d}{\PsetBbartilde{}}(\bbar_t, a_t)\bigr)$, the bound holds for the values too. Unrolling,
\begin{equation*}
\Qrob{*}{\PsetBbartilde{}}(\bbar, a) - \Qrobhat{H}{\PsetBbartilde{}}(\bbar, a) \le \varepsilon^-_H = \frac{1-\gamma^H}{1-\gamma}\lambda + \gamma^H V_{\max}.
\end{equation*}

\emph{Upper bound.} We first compare W-RSS with the nominal value. Let $\varepsilon^+_0 \triangleq 0$ and $\varepsilon^+_d \triangleq \lambda + \gamma\varepsilon^+_{d-1}$. We show $\Vrobhat{d}{\PsetBbartilde{}}(\bbar_t) - \Vrob{*}{\PBbar{}^o}(\bbar_t) \le \varepsilon^+_d$ at every node $\bbar_t$ of depth $d$, by induction. For $d = 0$, $\Vrobhat{0}{\PsetBbartilde{}}(\bbar_t) - \Vrob{*}{\PBbar{}^o}(\bbar_t) = -\Vrob{*}{\PBbar{}^o}(\bbar_t) \le 0$. For $d \ge 1$,
\begin{align*}
&\Qrobhat{d}{\PsetBbartilde{}}(\bbar_t, a_t) - \Qrob{*}{\PBbar{}^o}(\bbar_t, a_t)\\
&\overset{(ii)}{\le} \frac{\gamma}{K}\sum_{i=1}^K\Vrobhat{d-1}{\PsetBbartilde{}}(\bbar'_i) - \gamma\E{\bbar'\sim\PBbar{t}^o(\cdot\mid\bbar_t,a_t)}\bigl[\Vrob{*}{\PBbar{}^o}(\bbar')\bigr]\\
&= \frac{\gamma}{K}\sum_{i=1}^K\Vrobhat{d-1}{\PsetBbartilde{}}(\bbar'_i) - \frac{\gamma}{K}\sum_{i=1}^K\Vrob{*}{\PBbar{}^o}(\bbar'_i)\\
&\quad + \frac{\gamma}{K}\sum_{i=1}^K\Vrob{*}{\PBbar{}^o}(\bbar'_i) - \gamma\E{\bbar'\sim\PBbar{t}^o(\cdot\mid\bbar_t,a_t)}\bigl[\Vrob{*}{\PBbar{}^o}(\bbar')\bigr]\\
&\overset{(iii)}{\le} \gamma\varepsilon^+_{d-1} + \lambda = \varepsilon^+_d,
\end{align*}
by (ii) Lemma~\ref{lem:empirical_inf_bound_depth}(ii) and the Bellman equation of the nominal particle belief MDP, whose rewards cancel; and (iii) the induction hypothesis and \eqref{eq:centre_hoeffding}. As above, the bound holds for the values too. Finally, by Lemma~\ref{lemma:ball_value} with $c = \overline{\mathcal{TV}}$ and $L = V_{\max}$,
\begin{align*}
&\Qrobhat{H}{\PsetBbartilde{}}(\bbar, a) - \Qrob{*}{\PsetBbartilde{}}(\bbar, a)\\
&= \Qrobhat{H}{\PsetBbartilde{}}(\bbar, a) - \Qrob{*}{\PBbar{}^o}(\bbar, a)\\
&\quad + \Qrob{*}{\PBbar{}^o}(\bbar, a) - \Qrob{*}{\PsetBbartilde{}}(\bbar, a)\\
&\le \varepsilon^+_H + \frac{\gamma V_{\max}\rho}{1-\gamma} = \frac{1-\gamma^H}{1-\gamma}\lambda + \frac{\gamma V_{\max}\rho}{1-\gamma}.
\end{align*}
The two bounds give $\epsilon_{\Alg}$.
\end{proof}

\section{Proof of Theorem \ref{theorem:nominal_inference}}\label{proof:nominal_inference}

At timestep $t$, we write $\PT{t}^{\text{true}}, \PZ{t}^{\text{true}}$ for the true models, $\PT{t}^o, \PZ{t}^o$ for the nominal ones, and $\PT{t}^{\min} \triangleq \min\{\PT{t}^{\text{true}}, \PT{t}^o\}$, $\PZ{t}^{\min} \triangleq \min\{\PZ{t}^{\text{true}}, \PZ{t}^o\}$ for their pointwise minima, which are not normalised. As in the belief update, all these models are densities. For a model pair, the probability of the observations $z_{1:t}$ given the actions $a_{0:t-1}$ and $b_0$ is (Section~\ref{sec:nominal_inference})
\begin{align*}
&P_{\tau}(z_{1:t}\mid a_{0:t-1}, b_0)\\
&\quad= \E{s_0\sim b_0}\Bigl[\int\prod_{m=1}^{t}\PT{m-1}(s_m\mid s_{m-1}, a_{m-1})\\
&\qquad\qquad\times\PZ{m}(z_m\mid s_m)\,ds_{1:t}\Bigr],
\end{align*}
and $P^{\text{true}}_{\tau}$, $P^{o}_{\tau}$ and $P^{\min}_{\tau}$ denote it for the true models, the nominal models and their pointwise minima.

\textbf{Per-history bound.} Fix $a_{0:t-1}$ and $z_{1:t}$. By Bayes' rule, for every state $s$,
\begin{align*}
&b_t(s) = \frac{1}{P^{\text{true}}_{\tau}}\E{s_0\sim b_0}\Bigl[\int\prod_{m=1}^{t}\PT{m-1}^{\text{true}}(s_m\mid s_{m-1}, a_{m-1})\\
&\qquad\qquad\times\PZ{m}^{\text{true}}(z_m\mid s_m)\,ds_{1:t-1}\Bigr],
\end{align*}
with $s_t = s$, and likewise $b^o_t$ with the nominal models and $P^{o}_{\tau}$. Every factor with the minima is at most the corresponding true and nominal factor, so, by the definition of $P^{\min}_{\tau}$ (Section~\ref{sec:nominal_inference}),
\begin{align*}
&\int\min\{b_t(s), b^o_t(s)\}\,ds\\
&\ \ge \frac{1}{\max\{P^{\text{true}}_{\tau}, P^{o}_{\tau}\}}\\
&\qquad\times\int\E{s_0\sim b_0}\Bigl[\int\prod_{m=1}^{t}\PT{m-1}^{\min}(s_m\mid s_{m-1}, a_{m-1})\\
&\qquad\qquad\times\PZ{m}^{\min}(z_m\mid s_m)\,ds_{1:t-1}\Bigr]\,ds\\
&\ = \frac{1}{\max\{P^{\text{true}}_{\tau}, P^{o}_{\tau}\}}\\
&\qquad\times\E{s_0\sim b_0}\Bigl[\int\prod_{m=1}^{t}\PT{m-1}^{\min}(s_m\mid s_{m-1}, a_{m-1})\\
&\qquad\qquad\times\PZ{m}^{\min}(z_m\mid s_m)\,ds_{1:t}\Bigr]\\
&\ = \frac{P^{\min}_{\tau}}{\max\{P^{\text{true}}_{\tau}, P^{o}_{\tau}\}}.
\end{align*}
Hence
\begin{align*}
\TV{b_t}{b^o_t} &= \frac12\int\bigl\lvert b_t(s) - b^o_t(s)\bigr\rvert\,ds\\
&= 1 - \int\min\{b_t(s), b^o_t(s)\}\,ds\\
&\le 1 - \frac{P^{\min}_{\tau}}{\max\{P^{\text{true}}_{\tau}, P^{o}_{\tau}\}} \triangleq \Delta_\tau.
\end{align*}
We will notice the denominator will always be defined as $P^{true}_{\tau} > 0$ since the agent gets observations and moves according to them, the nominal update is undefined, but then $P^{\min}_{\tau} = 0$ and the bound is trivial.

\textbf{Expected bound.} The actions $a_m \sim \pi_m(\cdot\mid b^o_m)$ depend only on past actions and observations, so integrating out the states shows that the density of $(a_{0:t-1}, z_{1:t})$ in the true environment is $\Pi^o\cdot P^{\text{true}}_{\tau}$, where $\Pi^o \triangleq \prod_{m=0}^{t-1}\pi_m(a_m\mid b^o_m)$. In the same way, $\Pi^o\cdot P^{o}_{\tau}$ is this density in an environment generated by the nominal models, so $\int\Pi^o\,P^{o}_{\tau} = 1$, where the integral is over all actions and observations. Let $P^{\min} \triangleq \int\Pi^o\,P^{\min}_{\tau}$. Writing $\Pi^o\,P^{\min}_{\tau}$ as an integral over the states and integrating out $z_t$, $s_t$, $a_{t-1}$, $z_{t-1}$ and so on, each observation step keeps at least a $1-\rho_Z$ fraction of the mass and each transition step at least a $1-\rho_T$ fraction, as $\int\min\{P, P^o\} = 1 - \TV{P}{P^o}$, as above, and Assumption~\ref{assumption:ball_uncertainty} holds. Hence $P^{\min} \ge (1-\rho_T)^t(1-\rho_Z)^t$. Then
\begin{align*}
1 - \mathbb{E}[\Delta_\tau] &= \int\Pi^o\,P^{\text{true}}_{\tau}\,(1 - \Delta_\tau)\\
&= \int\Pi^o\,P^{\text{true}}_{\tau}\,\frac{P^{\min}_{\tau}}{\max\{P^{\text{true}}_{\tau}, P^{o}_{\tau}\}}\\
&= \int\Pi^o\,P^{\min}_{\tau}\min\Bigl\{1, \tfrac{P^{\text{true}}_{\tau}}{P^{o}_{\tau}}\Bigr\}\\
&= \int\Pi^o\Bigl(P^{\min}_{\tau} - P^{\min}_{\tau}\tfrac{(P^{o}_{\tau} - P^{\text{true}}_{\tau})^+}{P^{o}_{\tau}}\Bigr)\\
&\ge \int\Pi^o\bigl(P^{\min}_{\tau} - (P^{o}_{\tau} - P^{\text{true}}_{\tau})^+\bigr)\\
&\ge \int\Pi^o\bigl(P^{\min}_{\tau} - P^{o}_{\tau} + P^{\min}_{\tau}\bigr) = 2P^{\min} - 1.
\end{align*}
The first line holds as $\Pi^o P^{\text{true}}_{\tau}$ is the density of the actions and observations, and the last as $(P^{o}_{\tau} - P^{\text{true}}_{\tau})^+ \le P^{o}_{\tau} - P^{\min}_{\tau}$, since $P^{\min}_{\tau} \le P^{\text{true}}_{\tau}, P^{o}_{\tau}$. Therefore,
\begin{align*}
\mathbb{E}\bigl[\TV{b_t}{b^o_t}\bigr] &\le \mathbb{E}[\Delta_\tau] \le 2(1 - P^{\min})\\
&\le 2\bigl(1 - (1-\rho_T)^t(1-\rho_Z)^t\bigr).
\end{align*}

\textbf{Robust Q-values.} By Lemma~\ref{lemma:lipshitz_robust_value}, $\Qrob{*}{\PsetT{}, \PsetZ{}}(\cdot, a)$ is $V_{\max}$-Lipschitz in $\mathcal{TV}$, so
\begin{equation*}
\bigl|\Qrob{*}{\PsetT{}, \PsetZ{}}(b_t, a) - \Qrob{*}{\PsetT{}, \PsetZ{}}(b^o_t, a)\bigr| \le V_{\max}\,\TV{b_t}{b^o_t}.
\end{equation*}
Applying this to both bounds above proves the theorem.
\qed

\textbf{Tightness.} The expected bound cannot be improved by more than a factor of two without further assumptions. Let the state consist of a flag, initially off, and a sequence of uniformly random bits, and let the observation at timestep $m$ report the $m$-th bit. The true models never turn the flag on and always report the correct bit, while the nominal models turn the flag on with probability $\rho_T$ at each step, after which it stays on, and report the wrong bit with probability $\rho_Z$. Then $b_t$ is certain that the flag is off and that the first $t$ bits are $z_{1:t}$, while $b^o_t$ gives this event probability $(1-\rho_T)^t(1-\rho_Z)^t$. As the remaining bits are uniform under both beliefs, $\TV{b_t}{b^o_t} = 1 - (1-\rho_T)^t(1-\rho_Z)^t$ for every history, half the expected bound. In this example, the per-history bound holds with equality, as $P^{\min}_{\tau} = (1-\rho_T)^t(1-\rho_Z)^t P^{o}_{\tau}$ and $P^{\text{true}}_{\tau} = P^{o}_{\tau} = 2^{-t}$.

\section{Experiment and Implementation Details}\label{Proof:ExperimentDetails}

Our code builds on \texttt{POMDPPlanners} \citep{Pariente26arxiv3}\footnote{\url{https://github.com/yaacovpariente/POMDPPlanners}} at revision \texttt{033c5399bdca61891f76c7ca09c872337d1a6c03}, with local environment adapters and a local SubHunt. CliffWalking and Racetrack are exact tables. All runs used Python~3.12.7 on the CPU of an Intel Core i9-12900K (24 logical processors, about 62~GiB RAM).

\subsection{Planning and evaluation}
All planners use the budget of Table~\ref{tab:experiment-parameters}, and the initial belief is known. The Oracle plans and infers with the true models. In the main setting, Nominal Sparse Sampling and W-RSS plan and infer with the nominal models; in the second setting (filled markers in Figure~\ref{fig:experiments}) they propagate and reweight the particle belief after each executed step with the true models, and still plan with the nominal ones. Both settings share the episode seeds, and the Oracle, whose models do not depend on the level, is run once per benchmark. Every policy is evaluated in the true environment.

\textbf{Rewards.} As our results assume rewards in $[0, R_{\max}]$, we subtract each benchmark's minimal reward $r_{\min}$ from every reward, including the zero reward of absorbing states, so $R_{\max} = r_{\max} - r_{\min}$. The shift then changes every return by the same constant, which we remove to report returns in the original units.

\subsection{Environments}\label{app:Experiments}
We list each benchmark's source, our changes, and its true and nominal models; uncertainty set radii run from the very slight to the stress level.

\textbf{SafetyAnt} \citep{Lim23jair}. We start from rest at a known state, use the reward $\|v\|_2 - 100\cdot\mathbf{1}\{\|v\|_2 > 1.5\}$, and end the episode after a single payout step once the speed exceeds $2.25$. A speed above $1.5$ is the primary hazard. Position and velocity are observed with Gaussian noise of standard deviations $0.1$ and $0.25$; the nominal model underestimates the velocity noise, multiplying it by $q\in\{0.98, 0.85, 0.60, 0.40\}$.

\textbf{LaserTag} \citep{Lim23jair}. We use a $5\times9$ grid without walls, with the robot at $(2,0)$ and the target at $(2,8)$, and add hazardous cells at rows $1$ and $3$, columns $3$ to $5$. The reward is $60$ for a successful tag, which ends the episode, $-10$ for a failed tag, $-1$ per move, $15/(1+\|p-r\|_2)$ for tracking the target at $r$, and $-70$ on a hazardous cell, which does not end the episode. A move goes in the intended direction with probability $1-e$, and the eight range readings have Gaussian noise of standard deviation $\sigma$. The true $(e,\sigma)$ is $(0.30, 1.25)$; the nominal model underestimates both, with $(0.29, 1.2375)$, $(0.22, 1.20)$, $(0.12, 1.125)$ and $(0.04, 1.04)$.

\textbf{SubHunt} \citep{Sunberg18icaps}. On a $20\times20$ grid, the own vessel starts at $(7,10)$ and the target at $(10,7)$, heading north and unaware; engaging within distance $3.3$ captures an unaware target surely and an aware one with probability $0.6$. We add shoals at $(7,7)$ and $(4,10)$, a tracking reward $3/(1+\|p-r\|_2)$, a step cost of $1$ and extra costs of $0.5$ for ping and $1$ for engage; capture, escape and a shoal collision pay $100$, $-10$ and $-600$ once and then absorb. A shoal collision is the primary hazard. A move fails with probability $e$, and the nominal model multiplies the sonar standard deviations by $q$. The true $(e,q)$ is $(0.30, 1)$; the nominal model underestimates both errors, with $(0.29, 0.995)$, $(0.15, 0.98)$, $(0.04, 0.92)$ and $(0.02, 0.86)$.

\textbf{FrozenLake} \citep{Shazman26aaai}. We use Gymnasium's $8\times8$ map, from $(0,0)$ to the goal at $(7,7)$. A move goes in the intended direction with probability $p$ and in each perpendicular one with probability $(1-p)/2$. A cell sensor reports the agent's cell with probability $q$ and each cardinal neighbour with equal probability otherwise, and reports a hole or the goal exactly. On all cells $p = 0.4$; $q = 0.70$ on the $26$ cells next to a hole and $0.95$ elsewhere. On those $26$ cells the nominal model overestimates both, with $p = 0.4 + \delta_T$ and $q = 0.70 + \Delta_q$, where $(\delta_T, \Delta_q) \in \{(0.02, 0.01), (0.09, 0.045), (0.22, 0.11), (0.36, 0.18)\}$. The reward on cell $(i,j)$ is $-0.2(14-i-j) - 0.1$; the goal and a hole pay $100$ and $-100$ once and then absorb. Falling into a hole is the primary hazard.

\textbf{CliffWalking} \citep{Sutton18book}. We use the slippery version of Gymnasium, whose intended move succeeds with probability $p = 1/3$; the nominal model overestimates it, with $p = 1/3 + \delta_T$, $\delta_T\in\{0.02, 0.09, 0.22, 0.36\}$. Stepping into the cliff, the primary hazard, returns the agent to the start and costs $-100$ in place of the step cost. As Gymnasium's version is fully observable, we add FrozenLake's sensor with $q = 0.95$, shared by both models (a neighbour off the grid is reported as the own cell), and FrozenLake's distance cost: the reward on cell $(i,j)$ is $-1 - 0.2(|3-i| + |11-j|)$.

\textbf{Racetrack} \citep{Sutton18book}. We use the left track of their Figure~5.5. A velocity increment fails with probability $p$, which the nominal model underestimates: the true model uses $p = 0.46$ and the nominal one $p = 0.46 - \delta_T$, $\delta_T\in\{0.02, 0.09, 0.22, 0.36\}$, so the stress level uses the textbook's $0.1$. A crash, the primary hazard, is checked in order along the cells $(r - \lfloor kv'_y/n + \frac12\rfloor,\, c + \lfloor kv'_x/n + \frac12\rfloor)$, $k = 1, \dots, n = \max(v'_x, v'_y)$, of the move from $(r,c)$, and restarts the car at rest on a uniformly drawn start cell. The position is observed through FrozenLake's sensor, shared by both models, and the velocity is not observed. The reward is $-1 - 0.2\,d$, where $d$ is the shortest-path distance to the finish line over track cells.

\subsection{Calibration of model uncertainty}
All levels satisfy $\rho_{\B} = \rho_{\B}^o = \tfrac32(\rho_T + \rho_Z) < 1$, without clipping, Table~\ref{tab:experiment-radii} lists the values. For finite models we can get the TV distances easily,
\begin{align*}
\rho_T &= \max_{s,a}\tfrac12\textstyle\sum_{s'}\bigl\lvert T(s'\mid s,a) - T_{\rm nom}(s'\mid s,a)\bigr\rvert,\\
\rho_Z &= \max_{s}\tfrac12\textstyle\sum_{z}\bigl\lvert Z(z\mid s) - Z_{\rm nom}(z\mid s)\bigr\rvert,
\end{align*}
which gives $\rho_T = |0.30 - e_{\rm nom}|$ for LaserTag's transitions, $\rho_T = \delta_T$ and $\rho_Z = \Delta_q$ in FrozenLake, and $\rho_T = \delta_T$ and $\rho_Z = 0$ (shared sensor) in CliffWalking and Racetrack.

For Gaussian observations with covariances $\Sigma$ and $c\Sigma$ and a common mean in dimension $d$,
\begin{equation*}
\mathcal{TV} = \Bigl\lvert F_{\chi^2_d}\Bigl(\frac{d\log c}{c-1}\Bigr) - F_{\chi^2_d}\Bigl(\frac{dc\log c}{c-1}\Bigr)\Bigr\rvert,
\end{equation*}
with $F_{\chi^2_d}$ the chi-squared distribution function. This gives $\rho_Z$ for SafetyAnt ($d = 2$, $c = q^2$), SubHunt ($d = 8$, $c = q^2$) and LaserTag ($d = 8$, $c = (\sigma_{\rm nom}/1.25)^2$). SafetyAnt has $\rho_T = 0$; we mismatch only its observations. In SubHunt, maximally coupling the move direction, the target motion and the capture gives $\rho_T \le 1 - (1-\delta_m)(1-\delta_f)(1-\delta_k)$ with $\delta_m = |0.30 - e_{\rm nom}|$ and $\delta_f = \delta_k = 0$, and we use $\rho_T = |0.30 - e_{\rm nom}|$.

\subsection{Detailed results}\label{app:detailed_results}
Table~\ref{tab:experiment-results} lists the values of Figure~\ref{fig:experiments}, and Table~\ref{tab:experiment-paired} the paired differences, on identical episode seeds, between W-RSS and Nominal Sparse Sampling and between the two inference settings. When we say a planner matches or exceeds the Oracle, we use the same paired 95\% intervals against the Oracle, which shares the seeds.

With nominal inference, W-RSS beats Nominal Sparse Sampling at strong and stress mismatch in SafetyAnt, LaserTag, SubHunt, FrozenLake and Racetrack. In SafetyAnt it matches the Oracle from mild mismatch on, while Nominal Sparse Sampling falls to $-24.2$ at stress. In FrozenLake it exceeds the Oracle at the two lower levels - the Oracle plans with the same finite budget and is not an optimal-value bound. In CliffWalking it gains only at mild mismatch ($+1.6$): at strong and stress, both planners fall $14$ to $40$ below the Oracle and step into the cliff at least once in $32\%$ to $54\%$ of the episodes (Oracle $16\%$), with paired intervals between them that include zero. In Racetrack it gains at strong and stress ($+10.6$ and $+15.5$), is not significantly worse at the lower levels, and matches or exceeds the Oracle at every level, while Nominal Sparse Sampling falls $18.4$ below the Oracle at stress.

With true-model inference, Nominal Sparse Sampling degrades much less in SafetyAnt and LaserTag (at stress, $-24.2$ becomes $3.7$ and $-41.6$ becomes $-19.9$), so much of its loss there comes from inference, W-RSS still beats it at stress in both and matches the Oracle at every level. In SubHunt and FrozenLake, the means of both planners change by less than $2.3$ between the settings, and W-RSS wins at the same levels. In CliffWalking and Racetrack the setting changes no planner's return significantly.

\clearpage
\begin{table*}[p]
    \centering
    \begin{minipage}{0.62\textwidth}
    \centering
    \small
    \begin{tabular}{lrrrrrr}
\toprule
Benchmark & Particles & $H$ & $K$ & $\gamma$ & Steps & $N$ \\
\midrule
SafetyAnt & 128 & 3 & 10 & 0.95 & 40 & 1000 \\
LaserTag & 128 & 3 & 10 & 0.95 & 35 & 1000 \\
SubHunt & 128 & 3 & 10 & 0.99 & 20 & 1000 \\
FrozenLake & 128 & 3 & 10 & 0.99 & 60 & 1000 \\
CliffWalking & 128 & 3 & 10 & 0.99 & 60 & 1000 \\
Racetrack & 128 & 3 & 10 & 0.99 & 60 & 1000 \\
\bottomrule
\end{tabular}

    \caption{Planning and execution parameters. $K$ is the branching factor per action, $N$ the number of episodes per planner and level, $H$ the planning horizon of Algorithm~\ref{alg:wrss}, and Steps the episode length $T$. All levels of a benchmark share the budget.}
    \label{tab:experiment-parameters}
    \end{minipage}

    \vspace{3em}
    \begin{minipage}{0.62\textwidth}
    \centering
    \small
    \begin{tabular}{llrrr}
\toprule
Benchmark & Mismatch & $\rho_T$ & $\rho_Z$ & $\rho_{\B}$ \\
\midrule
SafetyAnt & Very slight & 0.000000 & 0.014863 & 0.022295 \\
SafetyAnt & Mild & 0.000000 & 0.119051 & 0.178576 \\
SafetyAnt & Strong & 0.000000 & 0.360247 & 0.540370 \\
SafetyAnt & Stress & 0.000000 & 0.592493 & 0.888739 \\
LaserTag & Very slight & 0.010000 & 0.015707 & 0.038560 \\
LaserTag & Mild & 0.080000 & 0.063731 & 0.215597 \\
LaserTag & Strong & 0.180000 & 0.163461 & 0.515192 \\
LaserTag & Stress & 0.260000 & 0.281113 & 0.811670 \\
SubHunt & Very slight & 0.010000 & 0.007834 & 0.026751 \\
SubHunt & Mild & 0.150000 & 0.031567 & 0.272350 \\
SubHunt & Strong & 0.260000 & 0.129719 & 0.584578 \\
SubHunt & Stress & 0.280000 & 0.232202 & 0.768304 \\
FrozenLake & Very slight & 0.020000 & 0.010000 & 0.045000 \\
FrozenLake & Mild & 0.090000 & 0.045000 & 0.202500 \\
FrozenLake & Strong & 0.220000 & 0.110000 & 0.495000 \\
FrozenLake & Stress & 0.360000 & 0.180000 & 0.810000 \\
CliffWalking & Very slight & 0.020000 & 0.000000 & 0.030000 \\
CliffWalking & Mild & 0.090000 & 0.000000 & 0.135000 \\
CliffWalking & Strong & 0.220000 & 0.000000 & 0.330000 \\
CliffWalking & Stress & 0.360000 & 0.000000 & 0.540000 \\
Racetrack & Very slight & 0.020000 & 0.000000 & 0.030000 \\
Racetrack & Mild & 0.090000 & 0.000000 & 0.135000 \\
Racetrack & Strong & 0.220000 & 0.000000 & 0.330000 \\
Racetrack & Stress & 0.360000 & 0.000000 & 0.540000 \\
\bottomrule
\end{tabular}

    \caption{Calibrated uncertainty radii at all four levels.}
    \label{tab:experiment-radii}
    \end{minipage}
\end{table*}

\begin{table*}[t]
    \centering
    \small
    \begin{tabular}{llrcccc}
\toprule
& & & \multicolumn{2}{c}{Nominal-model inference} & \multicolumn{2}{c}{True-model inference} \\
\cmidrule(lr){4-5}\cmidrule(lr){6-7}
Benchmark & Mismatch & $\rho_{\B}$ & Nominal SS & W-RSS & Nominal SS & W-RSS \\
\midrule
SafetyAnt & Oracle SS & -- & \multicolumn{4}{c}{$11.69 \pm 0.89$} \\
 & Very slight & 0.022 & $10.02 \pm 1.37$ & $9.77 \pm 1.33$ & $10.93 \pm 1.02$ & $11.88 \pm 0.86$ \\
 & Mild & 0.179 & $7.96 \pm 1.57$ & $11.15 \pm 1.05$ & $10.15 \pm 1.11$ & $11.09 \pm 1.01$ \\
 & Strong & 0.540 & $-4.14 \pm 2.91$ & $11.97 \pm 0.51$ & $8.73 \pm 1.41$ & $11.70 \pm 0.92$ \\
 & Stress & 0.889 & $-24.24 \pm 4.43$ & $11.21 \pm 0.45$ & $3.72 \pm 2.21$ & $11.25 \pm 0.40$ \\
\midrule
LaserTag & Oracle SS & -- & \multicolumn{4}{c}{$-2.17 \pm 2.15$} \\
 & Very slight & 0.039 & $-2.09 \pm 2.00$ & $-0.88 \pm 1.91$ & $-2.93 \pm 2.01$ & $-1.68 \pm 1.95$ \\
 & Mild & 0.216 & $-4.39 \pm 1.99$ & $-1.53 \pm 1.82$ & $-3.83 \pm 1.99$ & $-0.55 \pm 1.87$ \\
 & Strong & 0.515 & $-11.25 \pm 2.61$ & $-8.07 \pm 2.62$ & $-4.53 \pm 2.10$ & $-2.45 \pm 2.14$ \\
 & Stress & 0.812 & $-41.58 \pm 4.47$ & $-14.27 \pm 2.94$ & $-19.89 \pm 2.88$ & $-2.14 \pm 1.96$ \\
\midrule
SubHunt & Oracle SS & -- & \multicolumn{4}{c}{$74.76 \pm 2.96$} \\
 & Very slight & 0.027 & $74.88 \pm 2.95$ & $74.77 \pm 2.96$ & $74.88 \pm 2.95$ & $74.66 \pm 2.96$ \\
 & Mild & 0.272 & $55.99 \pm 8.28$ & $75.52 \pm 2.70$ & $55.25 \pm 8.37$ & $75.52 \pm 2.70$ \\
 & Strong & 0.585 & $-38.33 \pm 16.59$ & $44.89 \pm 9.42$ & $-39.86 \pm 16.73$ & $44.18 \pm 9.50$ \\
 & Stress & 0.768 & $-47.68 \pm 16.97$ & $-5.23 \pm 14.29$ & $-46.67 \pm 17.03$ & $-4.56 \pm 14.18$ \\
\midrule
FrozenLake & Oracle SS & -- & \multicolumn{4}{c}{$-101.92 \pm 2.71$} \\
 & Very slight & 0.045 & $-101.73 \pm 2.73$ & $-98.51 \pm 2.91$ & $-101.66 \pm 2.78$ & $-98.75 \pm 2.94$ \\
 & Mild & 0.203 & $-102.04 \pm 2.76$ & $-96.66 \pm 2.96$ & $-104.25 \pm 2.61$ & $-98.11 \pm 2.92$ \\
 & Strong & 0.495 & $-107.17 \pm 2.59$ & $-98.89 \pm 2.85$ & $-108.09 \pm 2.54$ & $-101.04 \pm 2.80$ \\
 & Stress & 0.810 & $-111.67 \pm 2.16$ & $-103.92 \pm 2.43$ & $-111.53 \pm 2.19$ & $-104.09 \pm 2.37$ \\
\midrule
CliffWalking & Oracle SS & -- & \multicolumn{4}{c}{$-140.55 \pm 2.36$} \\
 & Very slight & 0.030 & $-141.78 \pm 2.55$ & $-140.58 \pm 2.49$ & $-140.85 \pm 2.37$ & $-139.57 \pm 2.29$ \\
 & Mild & 0.135 & $-142.66 \pm 2.60$ & $-141.10 \pm 2.67$ & $-144.01 \pm 2.72$ & $-141.36 \pm 2.70$ \\
 & Strong & 0.330 & $-155.89 \pm 3.20$ & $-154.74 \pm 3.51$ & $-156.27 \pm 3.28$ & $-154.88 \pm 3.30$ \\
 & Stress & 0.540 & $-179.74 \pm 3.97$ & $-180.80 \pm 3.84$ & $-179.02 \pm 4.13$ & $-179.74 \pm 3.98$ \\
\midrule
Racetrack & Oracle SS & -- & \multicolumn{4}{c}{$-244.98 \pm 3.88$} \\
 & Very slight & 0.030 & $-245.44 \pm 3.76$ & $-243.56 \pm 3.80$ & $-247.21 \pm 3.65$ & $-244.92 \pm 3.76$ \\
 & Mild & 0.135 & $-243.09 \pm 3.90$ & $-245.49 \pm 3.69$ & $-245.82 \pm 3.77$ & $-246.94 \pm 3.63$ \\
 & Strong & 0.330 & $-248.94 \pm 3.77$ & $-238.34 \pm 4.22$ & $-250.90 \pm 3.79$ & $-243.38 \pm 3.91$ \\
 & Stress & 0.540 & $-263.43 \pm 3.65$ & $-247.96 \pm 4.09$ & $-259.29 \pm 3.80$ & $-244.69 \pm 3.92$ \\
\bottomrule
\end{tabular}

    \caption{Mean discounted return with 95\% Student-$t$ half-width, in the original reward units, from $N=1000$ episodes per entry. The Oracle uses the true models for planning and inference and is run once per benchmark.}
    \label{tab:experiment-results}
\end{table*}

\begin{table*}[t]
    \centering
    \small
    \begin{tabular}{llcccc}
\toprule
& & \multicolumn{2}{c}{W-RSS $-$ Nominal SS} & \multicolumn{2}{c}{True $-$ nominal inference} \\
\cmidrule(lr){3-4}\cmidrule(lr){5-6}
Benchmark & Mismatch & Nominal-model inference & True-model inference & Nominal SS & W-RSS \\
\midrule
SafetyAnt & Very slight & $-0.25 \pm 0.85$ & {\boldmath$+0.94 \pm 0.69$} & $+0.91 \pm 1.55$ & {\boldmath$+2.10 \pm 1.42$} \\
 & Mild & {\boldmath$+3.19 \pm 1.66$} & $+0.93 \pm 1.36$ & {\boldmath$+2.20 \pm 1.72$} & $-0.06 \pm 1.40$ \\
 & Strong & {\boldmath$+16.11 \pm 2.96$} & {\boldmath$+2.98 \pm 1.67$} & {\boldmath$+12.87 \pm 2.92$} & $-0.27 \pm 1.03$ \\
 & Stress & {\boldmath$+35.46 \pm 4.44$} & {\boldmath$+7.53 \pm 2.25$} & {\boldmath$+27.97 \pm 4.78$} & $+0.04 \pm 0.60$ \\
\midrule
LaserTag & Very slight & $+1.21 \pm 1.73$ & $+1.24 \pm 1.71$ & $-0.83 \pm 2.20$ & $-0.80 \pm 2.02$ \\
 & Mild & {\boldmath$+2.85 \pm 2.16$} & {\boldmath$+3.28 \pm 2.18$} & $+0.56 \pm 2.13$ & $+0.99 \pm 2.20$ \\
 & Strong & {\boldmath$+3.18 \pm 3.14$} & $+2.07 \pm 2.52$ & {\boldmath$+6.73 \pm 2.68$} & {\boldmath$+5.62 \pm 2.91$} \\
 & Stress & {\boldmath$+27.31 \pm 5.03$} & {\boldmath$+17.75 \pm 3.12$} & {\boldmath$+21.69 \pm 4.75$} & {\boldmath$+12.13 \pm 3.03$} \\
\midrule
SubHunt & Very slight & $-0.11 \pm 0.49$ & $-0.22 \pm 0.53$ & $+0.00 \pm 0.00$ & $-0.11 \pm 0.21$ \\
 & Mild & {\boldmath$+19.53 \pm 7.31$} & {\boldmath$+20.27 \pm 7.42$} & $-0.74 \pm 1.62$ & $+0.01 \pm 0.01$ \\
 & Strong & {\boldmath$+83.23 \pm 14.59$} & {\boldmath$+84.04 \pm 14.60$} & $-1.52 \pm 4.72$ & $-0.71 \pm 3.14$ \\
 & Stress & {\boldmath$+42.45 \pm 13.71$} & {\boldmath$+42.11 \pm 14.17$} & $+1.01 \pm 4.13$ & $+0.67 \pm 6.22$ \\
\midrule
FrozenLake & Very slight & {\boldmath$+3.23 \pm 1.74$} & {\boldmath$+2.91 \pm 1.88$} & $+0.07 \pm 1.68$ & $-0.24 \pm 1.78$ \\
 & Mild & {\boldmath$+5.38 \pm 2.33$} & {\boldmath$+6.14 \pm 2.38$} & $-2.21 \pm 1.90$ & $-1.46 \pm 1.99$ \\
 & Strong & {\boldmath$+8.27 \pm 2.88$} & {\boldmath$+7.05 \pm 2.81$} & $-0.93 \pm 1.71$ & $-2.15 \pm 1.87$ \\
 & Stress & {\boldmath$+7.75 \pm 2.91$} & {\boldmath$+7.44 \pm 2.84$} & $+0.14 \pm 1.54$ & $-0.17 \pm 1.66$ \\
\midrule
CliffWalking & Very slight & $+1.20 \pm 1.26$ & {\boldmath$+1.28 \pm 1.05$} & $+0.93 \pm 1.90$ & $+1.01 \pm 1.96$ \\
 & Mild & {\boldmath$+1.56 \pm 1.36$} & {\boldmath$+2.65 \pm 1.41$} & $-1.36 \pm 2.28$ & $-0.26 \pm 2.19$ \\
 & Strong & $+1.15 \pm 2.58$ & $+1.39 \pm 1.93$ & $-0.38 \pm 2.44$ & $-0.13 \pm 2.77$ \\
 & Stress & $-1.06 \pm 2.64$ & $-0.73 \pm 2.85$ & $+0.73 \pm 2.93$ & $+1.06 \pm 2.71$ \\
\midrule
Racetrack & Very slight & $+1.88 \pm 4.01$ & $+2.28 \pm 3.58$ & $-1.77 \pm 5.26$ & $-1.37 \pm 5.34$ \\
 & Mild & $-2.40 \pm 4.33$ & $-1.11 \pm 4.39$ & $-2.73 \pm 5.44$ & $-1.45 \pm 5.06$ \\
 & Strong & {\boldmath$+10.60 \pm 5.32$} & {\boldmath$+7.51 \pm 5.18$} & $-1.95 \pm 5.44$ & $-5.05 \pm 5.79$ \\
 & Stress & {\boldmath$+15.47 \pm 5.32$} & {\boldmath$+14.60 \pm 5.43$} & $+4.14 \pm 5.39$ & $+3.26 \pm 5.51$ \\
\bottomrule
\end{tabular}

    \caption{Paired differences in discounted return on the same $N=1000$ episode seeds, with 95\% Student-$t$ half-width: W-RSS minus Nominal Sparse Sampling in each inference setting, and inference with the true models minus inference with the nominal models for each planner. Bold entries are significantly above zero: their 95\% interval lies above zero.}
    \label{tab:experiment-paired}
\end{table*}
\clearpage

\ifdefined\ijcaisplit\else
\paperacknowledgments
\bibliographystyle{named}
\bibliography{refs}
\fi

\end{document}